\documentclass{article}
\usepackage{iclr2027_conference,times}

\usepackage{amsmath,amsfonts,bm}

\def\eqref#1{equation~\ref{#1}}

\def\1{\bm{1}}

\DeclareMathAlphabet{\mathsfit}{\encodingdefault}{\sfdefault}{m}{sl}
\SetMathAlphabet{\mathsfit}{bold}{\encodingdefault}{\sfdefault}{bx}{n}

\usepackage{hyperref}
\usepackage{url}
\usepackage{booktabs}
\usepackage{longtable,array}
\usepackage{capt-of}
\usepackage{graphicx}
\usepackage{microtype}
\usepackage{multirow}
\usepackage[table]{xcolor}
\usepackage{amsmath}
\usepackage{amssymb}

\usepackage{placeins}
\hypersetup{hypertexnames=false,hidelinks}

\title{HiFiNVS: High-Fidelity Novel View Synthesis\\from Unposed Images}
\hypersetup{pdftitle={HiFiNVS: High-Fidelity Novel View Synthesis from Unposed Images},
  pdfauthor={Xin Zhang, Anpei Chen, Jincheng Xiong, Pinxuan Dai, Zhanhua Zhang, Shuaiying Hou, Weiwei Xu}}

\author{%
\makebox[\textwidth][c]{\large\bfseries
Xin Zhang\textsuperscript{1} \quad Anpei Chen\textsuperscript{2} \quad
Jincheng Xiong\textsuperscript{1} \quad Pinxuan Dai\textsuperscript{1}}\\[3pt]
\makebox[\textwidth][c]{\large\bfseries
Zhanhua Zhang\textsuperscript{3} \quad Shuaiying Hou\textsuperscript{1} \quad
Weiwei Xu\textsuperscript{1}}\\[5pt]
\makebox[\textwidth][c]{\normalsize
\textsuperscript{1}\,Zhejiang University \quad
\textsuperscript{2}\,Westlake University \quad
\textsuperscript{3}\,Geely}\\[4pt]
\makebox[\textwidth][c]{\small\url{https://zhangxin-cg.github.io/hifinvs/}}%
}

\newcommand{\method}{HiFiNVS}

\definecolor{Fst}{rgb}{1,0.7,0.7}
\definecolor{Snd}{rgb}{1,0.85,0.7}
\definecolor{Trd}{rgb}{0.95,0.95,0.65}

\iclrfinalcopy
\makeatletter
\renewcommand{\@maketitle}{%
  \vbox{%
    \hsize\textwidth
    {\LARGE\scshape\@title\par}%
    \vskip 12pt
    {\centering\normalfont\@author\par}%
    \vskip 3.75pt
  }%
}
\makeatother
\begin{document}
\maketitle
\fancyhead{}
\renewcommand{\headrulewidth}{0pt}

\fussy
\raggedbottom
\makeatletter
\let\HiFiOriginalSection\section
\let\HiFiOriginalSubsection\subsection
\let\HiFiOriginalParagraph\paragraph
\def\section{\@startsection{section}{1}{\z@}
  {-1.2ex}{0.8ex}{\large\sc\raggedright}}
\def\subsection{\@startsection{subsection}{2}{\z@}
  {-1.0ex}{0.4ex}{\normalsize\sc\raggedright}}
\def\paragraph{\@startsection{paragraph}{4}{\z@}
  {0.5ex}{-1em}{\normalsize\bf}}
\makeatother
\setlength{\parskip}{.5pc}

\par\noindent
\begin{minipage}{\textwidth}
  \centering
  \includegraphics[width=\linewidth]{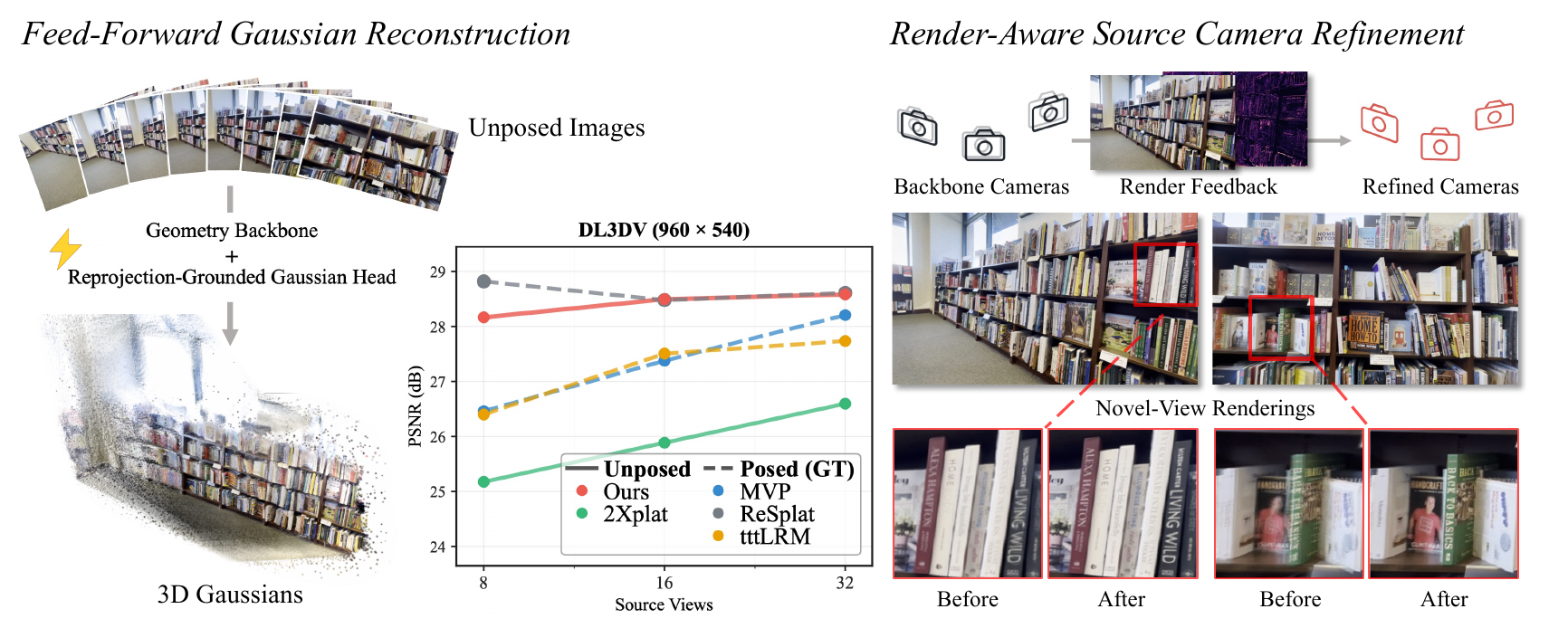}
  \captionof{figure}{\textbf{High-fidelity feed-forward novel view synthesis
from unposed images.} \method{} builds on a frozen visual geometry backbone,
using explicit 3D correspondences derived from predicted depth and cameras
to adapt features across views for Gaussian reconstruction. Rendering
feedback from the initial scene then guides feed-forward refinement of
the predicted cameras. Reconstructing the scene once with the refined
cameras suppresses rendering artifacts, as shown on the right. The center
plot shows that \method{} achieves competitive rendering quality compared
with methods supplied with ground truth poses on the DL3DV dataset.}
  \label{fig:teaser}
\end{minipage}
\par\medskip

\begin{abstract}
Feed-Forward Novel View Synthesis from unposed images has recently
benefited from pretrained visual geometry models, which provide strong
camera and dense geometry priors for Gaussian reconstruction.
Nevertheless, the resulting Gaussian predictions can remain inconsistent
across views, while errors in the estimated cameras often lead to
ghosting and blurred details.
We introduce \method{}, a backbone-agnostic NVS framework that exploits
predicted geometry not only for reconstruction, but also to establish
explicit cross-view constraints for feature adaptation and camera
refinement. Specifically, our Reprojection-Grounded Graph Attention constructs
a patch graph by reprojecting 3D points across images and propagates
information along geometrically grounded correspondence edges, thereby
improving the cross-view consistency of Gaussian predictions.
We further introduce a feed-forward camera refiner that updates the predicted cameras using rendering feedback from the initial Gaussian scene.
Rerunning 
our reconstruction once with the refined cameras
effectively suppresses rendering artifacts.
\method{} keeps the visual geometry backbone frozen and can be
instantiated with DA3, $\pi^3$, and VGGT.
Across all three backbones, camera refinement improves both camera accuracy
and rendering quality. Experiments on unposed-view benchmarks show that
\method{} achieves state-of-the-art NVS performance.
\end{abstract}

\section{Introduction}
\label{sec:introduction}

\begingroup
\emergencystretch=1em
Feed-forward Gaussian reconstruction predicts 3D Gaussian parameters directly
from images \citep{charatan2024pixelsplat,chen2024mvsplat,zhang2024gslrm},
replacing costly per-scene optimization in NeRF and 3D Gaussian Splatting
\citep{mildenhall2020nerf,kerbl2023gaussians}. Recent advances have enabled
high-fidelity novel view synthesis (NVS) at higher resolutions and with more
input views
\citep{xu2025depthsplat,xu2025resplat,kang2025mvp,ziwen2024longlrm}.
Despite this progress, reconstruction quality still depends on the
accuracy of input camera poses, making high-fidelity reconstruction
from unposed images challenging \citep{kang2025mvp}.
\par
\endgroup

Recent visual geometry models predict depth and cameras directly
from images \citep{wang2025vggt,wang2025pi3,lin2025da3}, enabling a new paradigm that builds on these pretrained models for feed-forward Gaussian reconstruction from unposed images \citep{jiang2025anysplat,ye2026yonosplat}.
To improve rendering quality, Selfi learns geometrically aligned
features from a frozen backbone \citep{deng2026selfi}, while 2Xplat
jointly trains separate geometry and appearance models
\citep{jeong2026twoxplat}.
Nevertheless, these methods largely draw on the architectures of
visual geometry models, which are designed with minimal 3D inductive biases. 
We therefore investigate whether explicit 3D correspondences can guide networks to aggregate backbone features more effectively across views.

\method{} uses Reprojection-Grounded Graph Attention (RGGA) to adapt
features across views. RGGA simply derives coarse correspondences
across views from predicted depth and cameras.
Unlike ReSplat \citep{xu2025resplat}, which aggregates features over
kNN neighborhoods of Gaussian centers, we use 3D reprojection to
construct a correspondence graph at the patch level for feature
aggregation.
This design avoids costly attention over dense Gaussian points while
retaining the native patch structure of the backbone features.
RGGA thus promotes more consistent Gaussian predictions across views,
leading to higher-fidelity novel-view renderings.

Errors in source camera predictions from visual geometry models can
misalign observations across views, leading to inconsistent geometry
and rendering artifacts. Existing methods address this challenge differently. YoNoSplat mixes ground-truth and predicted
poses during training, while 2Xplat jointly trains camera estimation
and Gaussian reconstruction \citep{ye2026yonosplat,jeong2026twoxplat}.
These strategies account for camera errors during training, but neither introduces a dedicated stage
to explicitly refine the predicted source cameras. Selfi instead
refines cameras through bundle adjustment using learned correspondences,
but requires per-scene optimization \citep{deng2026selfi}.

To explicitly refine predicted source cameras without per-scene optimization, we learn a feed-forward camera refiner that uses rendering feedback
from the initial Gaussian scene. As the scene integrates observations
from multiple views, discrepancies between the scene renderings and
source images can provide cues about camera misalignment.
Following the design of RGGA, the refiner uses 3D reprojection to align
rendering feedback from multiple views with each source image patch, then 
combines the source patches with this feedback to predict camera updates.
The refinement improves camera estimates from the backbone, and
scenes rebuilt with the refined cameras show fewer rendering artifacts.

Experiments on DL3DV, Tanks \& Temples, and ScanNet++ show that \method{}
synthesizes high-fidelity novel views from unposed images, surpassing several
baselines supplied with ground-truth poses. The framework supports DA3, $\pi^3$,
and VGGT, with camera refinement improving both source camera accuracy and NVS
quality across all three backbones. Our frozen camera refiner further improves
unposed NVS quality for other reconstruction methods without fine-tuning.

\par\addvspace{6pt}
\begingroup
\setlength{\parskip}{0pt}
\noindent\textbf{Contributions.}
\begin{itemize}
  \setlength{\topsep}{2pt}
  \setlength{\partopsep}{0pt}
  \setlength{\itemsep}{1pt}
  \setlength{\parsep}{0pt}
  \item We introduce \method{}, a feed-forward Gaussian reconstruction
framework for high-fidelity NVS from unposed images, instantiated with
frozen DA3, $\pi^3$, and VGGT backbones.
    
  \item We propose RGGA, which constructs a patch correspondence
    graph through 3D reprojection and aggregates features along its edges,
    promoting more consistent Gaussian predictions across views.

  \item We develop a feed-forward camera refiner that uses rendering feedback to
correct predicted source cameras, improving both source camera accuracy and NVS
quality.

\item Across three unposed-view benchmarks, \method{} achieves state-of-the-art rendering quality, surpassing most strong methods supplied with ground-truth poses.
\end{itemize}
\endgroup
\vspace{-0.4\baselineskip}

\section{Related Work}
\label{sec:related}

\paragraph{Feed-forward visual geometry.}

Visual geometry models learn to recover scene geometry from unposed images.
DUSt3R formulates pairwise reconstruction as point-map prediction, and MASt3R
adds learned matching features \citep{wang2024dust3r,leroy2024mast3r}.
MV-DUSt3R+ and Fast3R extend point-map prediction to multiple views, while
Spann3R and CUT3R support incremental reconstruction through spatial memory
or persistent state
\citep{tang2025mvdust3r,yang2025fast3r,wang2025spann3r,wang2025cut3r}.
Models such as VGGT, $\pi^3$, DA3, and MapAnything jointly recover scene
geometry and cameras from multi-view inputs
\citep{wang2025vggt,wang2025pi3,lin2025da3,keetha2026mapanything}.
\method{} provides a general framework for high-fidelity NVS from unposed images using frozen visual geometry backbones. We instantiate
it with DA3, $\pi^3$, and VGGT.

\paragraph{Feed-forward Gaussian reconstruction.}
Feed-forward methods reconstruct Gaussian scenes from calibrated images
\citep{charatan2024pixelsplat,chen2024mvsplat,zhang2024gslrm,
ziwen2024longlrm,kang2025mvp} or unposed inputs
\citep{ye2025noposplat,xu2025freesplatter,kang2025selfsplat,
huang2025spfsplat,zhang2025flare}.
Pretrained models provide geometric priors for reconstruction: DepthSplat and
MonoSplat incorporate monocular depth features, while PF3plat combines
pretrained depth and correspondence models for Gaussian alignment
\citep{xu2025depthsplat,liu2025monosplat,hong2025pf3plat}.
Splatt3R adds Gaussian heads to a frozen stereo backbone, whereas AnySplat and
YoNoSplat fine-tune visual geometry networks for rendering
\citep{smart2024splatt3r,jiang2025anysplat,ye2026yonosplat}.
Selfi instead learns feature adaptation through reprojection-based consistency
supervision \citep{deng2026selfi}.
Other approaches emphasize compact representations, using point fusion or
learned query-based decoding \citep{smart2026splatt3rfusion,an2026c3g}.
2Xplat conditions a separate Gaussian reconstruction model on cameras
predicted by a pretrained visual geometry model
\citep{jeong2026twoxplat}.
In contrast, \method{} uses explicit 3D correspondences to guide the
aggregation of pretrained backbone features across views, promoting
more consistent Gaussian predictions.

\paragraph{Camera refinement and rendering feedback.}
Accurate camera estimates support alignment across views and high-quality
novel view synthesis. Optimization-based approaches jointly refine cameras
and scene representations through per-scene gradient optimization
\citep{lin2021barf}. With a fixed scene representation, iNeRF
optimizes camera poses by comparing rendered and observed images
\citep{lin2021inerf}.
Generalizable NVS methods learn camera updates from feature reprojection
costs \citep{chen2023dbarf,li2024ggrt}.
For reconstruction with visual geometry models, Selfi matches its learned,
geometrically aligned features across views to establish correspondences,
then refines predicted cameras through bundle adjustment
\citep{deng2026selfi}.
\method{} instead uses a feed-forward camera
refiner driven by rendering feedback to update source cameras predicted
by visual geometry models. Our frozen refiner further improves unposed
NVS quality in other reconstruction pipelines without fine-tuning.

\section{Method}
\label{sec:method}

\subsection{Problem Formulation and Overview}
\label{sec:method_overview}

Given unposed source images, \method{} reconstructs a 3D Gaussian
scene for novel view synthesis (Figure~\ref{fig:architecture}).
A frozen visual geometry backbone extracts patch features and predicts
cameras, while a trainable depth head initialized from the backbone
predicts dense depth. The predicted cameras and depth define a
reprojection graph connecting patches across views. Within the Gaussian
head, alternating graph attention and frame attention adapt the patch
features, and the Gaussian decoder predicts per-view Gaussian parameters
to form the initial scene. A feed-forward camera refiner then uses
feedback from source-view renderings of this scene to refine the
predicted cameras. We rebuild the graph and rerun the Gaussian head
once with the refined cameras, reusing the backbone features and
depth predictions.

\begingroup
\begin{figure}[ht]
  \centering
  \includegraphics[width=\linewidth]{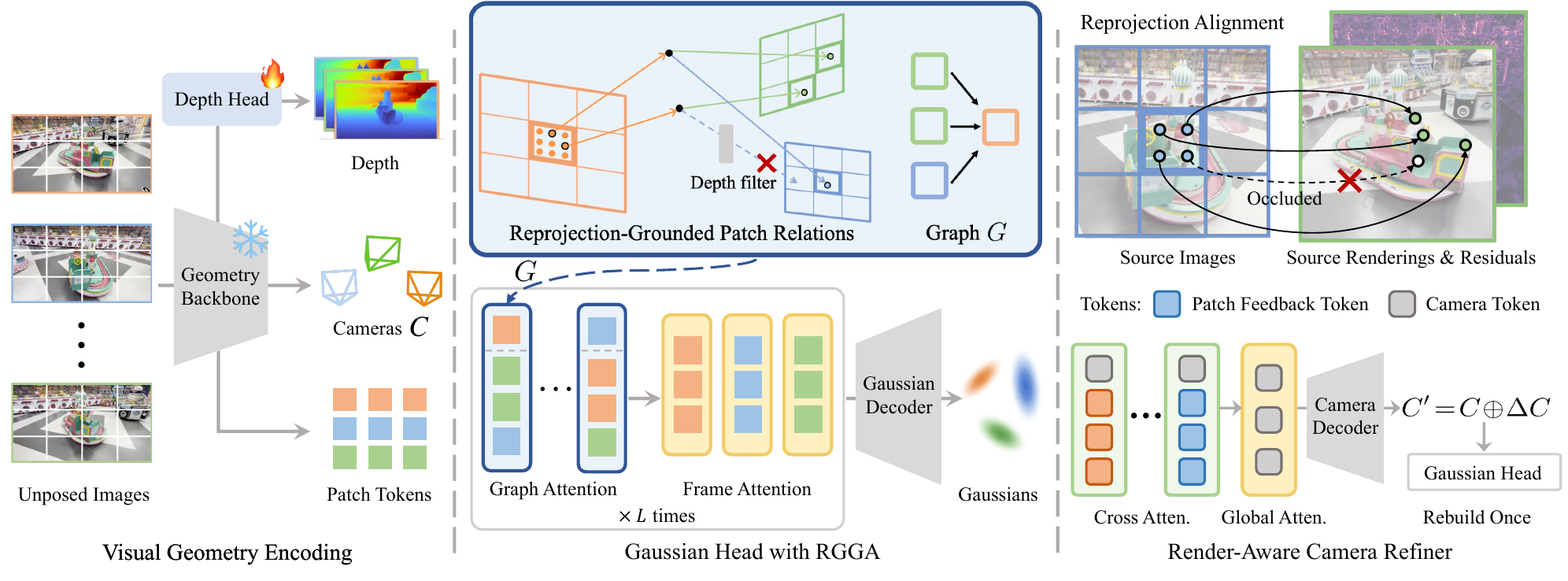}
\caption{\textbf{Overview of \method{}.}
Given unposed source images, a frozen visual geometry backbone extracts
patch features and predicts cameras $C$, while a trainable depth head
predicts dense depth.
RGGA aggregates features across views using a patch graph $G$
constructed from predicted cameras and depth, alternating graph
and frame attention to adapt patch features for Gaussian decoding.
With the initial Gaussian scene built, the camera refiner uses
Gaussian reprojection to align source-view rendering feedback
with source patch features and combines both into patch feedback tokens.
Camera tokens conditioned on embeddings of $C$ aggregate patch feedback
tokens within each view through cross-attention, followed by global
attention across all camera tokens.
The camera decoder predicts residuals $\Delta C$
to obtain refined cameras $C'$.
We then rebuild the graph and Gaussian scene with $C'$.}
\label{fig:architecture}
\end{figure}
\endgroup

\subsection{Reprojection-Grounded Graph Attention}
\label{sec:reprojection_graph}
\label{sec:rgga}

RGGA uses correspondences derived from predicted cameras and depth to guide feature aggregation across views at the patch level.
More specifically, we construct a directed graph $G$ through 3D reprojection using the predicted camera $C_v$ and depth map $D_v$ of each source view $v$. Each graph node represents an image patch. An edge \(j\!\rightarrow\!i\) identifies patch \(j\) as a geometrically corresponding cross-view neighbor of query patch \(i\), from which \(i\) aggregates features.

A patch may span a depth discontinuity, so for each patch $i$ in view $v$, we sample $M=49$ pixels on a regular $7\times7$ grid with coordinates $\{\bm u_i^m\}_{m=1}^{M}$.
We unproject each sampled pixel into world space and project the 3D point into every other source view $v'$:
\begin{equation}
  \bm x_i^m
  =\Pi_v^{-1}\!\left(\bm u_i^m,D_v(\bm u_i^m)\right),
  \qquad
  \widehat{\bm u}_{v'\leftarrow i}^{m}
  =\Pi_{v'}\!\left(\bm x_i^m\right),
  \quad v'\neq v.
\label{eq:patch_reprojection}
\end{equation}
Here, $\Pi_v$ and $\Pi_v^{-1}$ denote projection and depth-based unprojection
under camera $C_v$. Each in-bounds projection identifies a candidate patch $j$
in view $v'$. A sample is valid if the depth of $\bm x_i^m$ in view $v'$
agrees with $D_{v'}$ at the projected location and its surface normal is
consistent with the normal estimated there. For each query patch $i$, we retain
up to $k$ candidate patches with the highest valid-projection counts and add a
directed edge $j\!\rightarrow\!i$ for each retained candidate.

Graph attention aggregates cross-view features through local self-attention
on $G$, computing the query from patch token $i$ and the keys and values
from the tokens of its graph neighbors $j$. Frame attention aggregates
features among patches within each source view. We repeat graph attention
followed by frame attention $L$ times to obtain the adapted features for
Gaussian decoding.

\subsection{Gaussian Decoding}
\label{sec:gaussian_decoder}

For each source view $v$, a DPT decoder \citep{ranftl2021vision} decodes the
adapted features into a dense feature map, which is fused with image and depth features to predict
one Gaussian per pixel.

The Gaussian decoder predicts a bounded per-pixel log-depth residual
$\delta_v$ and places each Gaussian center along its pixel ray under camera
$C_v$ at depth
$\widetilde D_v=D_v\exp(\delta_v)$. Although the frozen backbone provides a strong depth prior, its estimates can
remain inaccurate, making it difficult to obtain suitable Gaussian center
locations using only $\delta_v$.
We therefore retain the backbone depth-head architecture, initialize the depth
head with the pretrained weights, and fine-tune it under
rendering supervision. This allows the base depth $D_v$ to adapt to Gaussian
reconstruction, while $\delta_v$ provides a local correction.

For the remaining attributes, the Gaussian head predicts scales, rotations,
and spherical-harmonic coefficients for view-dependent color and opacity,
following prior work \citep{imtiaz2025lvt,kang2025mvp}. The per-view Gaussians
are concatenated to form the initial Gaussian scene.

\subsection{Render-Aware Camera Refinement}
\label{sec:camera_refinement}
\label{sec:camera_updater}

We refine the predicted source cameras using rendering feedback from the
initial Gaussian scene. As this scene integrates observations from multiple
views, discrepancies between its source-view renderings and the source
images can provide cues about camera misalignment. For each source view $v$,
we render RGB $I_v^{\mathrm{rend}}$ and depth $D_v^{\mathrm{rend}}$ under $C_v$.
A frozen ResNet-18 encoder $\Phi$ \citep{he2016resnet} extracts multiscale
features from source and rendered images. Feedback comprises rendered RGB
and features, RGB residuals $I_v-I_v^{\mathrm{rend}}$, and feature residuals
$\Phi(I_v)-\Phi(I_v^{\mathrm{rend}})$.

Gaussian reprojection pairs each source patch with rendering
feedback from corresponding locations across views, which connects observed
patch appearance to local rendering discrepancies under the current cameras.
For each source patch $i$, we sample $M$ pixels on a regular grid as in
Section~\ref{sec:reprojection_graph} and encode their source RGB,
ResNet features, and ray geometry into a patch query.

To gather the corresponding rendering feedback, we project the Gaussian
center $\bm\mu_i^m$ predicted for each sampled pixel $\bm u_i^m$ into source view
$v'$ and encode the sampled feedback as an evidence token $\bm e_{i,v'}$:
\begin{equation}
\begin{aligned}
\bm p_{i,v'}^m
&= \Pi_{v'}(\bm\mu_i^m), \\
\bm e_{i,v'}
&= \operatorname{Enc}\!\left(
[\bm h_{v'}(\bm p_{i,v'}^m)]_{m=1}^{M},
\bm b_{i,v'}
\right).
\end{aligned}
\label{eq:render_feedback_token}
\end{equation}
Here, $\bm h_{v'}$ combines rendered appearance, residuals, and ray geometry.
The mask $\bm b_{i,v'}$ marks in-bounds projections whose Gaussian center
depths in view $v'$ agree with the rendered depth at the projected locations.
The encoder $\operatorname{Enc}$ masks invalid samples and maps their
ordered representations and validity indicators to an evidence token
with an MLP. Views are selected by valid-sample coverage, yielding one
evidence token per retained view for each source patch.

Each patch query aggregates its evidence tokens from multiple views
through cross-attention. Alternating this operation with frame
self-attention within each source view produces one feedback token per
patch. For each view, a camera token conditioned on the current camera parameters
aggregates patch feedback tokens within this view through cross-attention and then interacts with camera tokens from other views through
global self-attention.

The camera decoder predicts bounded residuals $\Delta C$ from the camera tokens,
comprising per-view rotation and translation updates and a shared intrinsics
update, yielding refined cameras $C'$.
We rebuild $G$ and the Gaussian scene once using $C'$, reusing backbone
features and depth predictions.

\begin{figure}[!t]
  \centering
  \def\HiFiNVSPairedFloat{}
  \ifdefined\HiFiNVSPairedFloat
  \begin{minipage}{\linewidth}
\else
  \begin{table}[!t]
\fi
  \centering
  \captionof{table}{Novel view synthesis at $960\!\times\!540$ on DL3DV and
  ScanNet++ with 8, 16, and 32 input views. Entries report
  PSNR$\uparrow$/SSIM$\uparrow$/LPIPS$\downarrow$.
  Methods marked with $^{*}$ use DA3 camera predictions directly.
  Ours in the unposed setting includes camera refinement.
  Unposed methods share the same EPA settings.
  ReSplat$_{\mathrm{init}}$ denotes the initial prediction, while
  ReSplat$_{\mathrm{re}}$ recurrently updates Gaussians using rendering errors.}
  \label{tab:high_resolution_nvs}
  \setlength{\tabcolsep}{1.5pt}
  \renewcommand{\arraystretch}{1.12}
  \resizebox{\linewidth}{!}{%
  \begin{tabular}{@{}lccc@{\hspace{4pt}}ccc@{}}
    \toprule
      \multirow{2}{*}{Method}
      & \multicolumn{3}{c}{DL3DV}
      & \multicolumn{3}{c}{ScanNet++} \\
    \cmidrule(lr){2-4}\cmidrule(l){5-7}
      & 8V & 16V & 32V & 8V & 16V & 32V \\
    \midrule
    \rowcolor{gray!8}
    \multicolumn{7}{@{}l}{\textbf{Posed (GT poses)}} \\
      3DGS$_{\mathrm{7k}}$ & 22.79/0.783/0.272 & 26.04/0.850/0.216 & 28.62/0.904/0.180 & 21.99/0.804/0.302 & 25.83/0.875/0.249 & 29.05/0.918/0.202 \\
      ReSplat$_{\mathrm{init}}$ & 27.31/0.894/0.169 & 27.08/0.877/0.207 & 26.88/0.883/0.205 & 26.47/0.931/0.192 & 27.03/0.935/0.208 & 26.97/0.930/0.204 \\
      ReSplat$_{\mathrm{re}}$   & \textbf{28.82}/\textbf{0.916}/0.144 & 28.48/\textbf{0.901}/0.177 & 28.61/0.909/0.173 & \textbf{28.09}/\textbf{0.944}/0.176 & \textbf{28.65}/\textbf{0.950}/0.191 & 28.88/\textbf{0.947}/0.187 \\
      Long-LRM       & 15.98/0.676/0.339 & 22.99/0.788/0.249 & 26.33/0.836/0.219 & 16.56/0.729/0.345 & 23.78/0.841/0.241 & 26.78/0.875/0.208 \\
      tttLRM         & 26.40/0.854/0.177 & 27.51/0.867/0.166 & 27.74/0.879/0.158 & 26.06/0.883/0.192 & 28.14/0.911/0.171 & 28.75/0.916/0.161 \\
      iLRM-wide      & 24.83/0.817/0.239 & 26.53/0.842/0.214 & 26.71/0.854/0.206 & 23.37/0.816/0.284 & 25.64/0.866/0.243 & 26.29/0.876/0.228 \\
      AdaptSplat     & 26.92/0.870/0.161 & 28.39/0.888/0.145 & \textbf{29.40}/0.909/0.130 & 24.18/0.831/0.232 & 27.59/0.893/0.184 & 28.42/0.910/0.165 \\
      MVP            & 26.46/0.869/0.169 & 27.38/0.883/0.157 & 28.21/0.904/0.142 & 25.46/0.859/0.213 & 28.50/0.909/0.172 & \textbf{29.44}/0.922/0.157 \\
      Ours$_{\mathrm{DA3}}$ & 28.28/0.897/\textbf{0.136} & \textbf{28.79}/0.900/\textbf{0.132} & 29.21/\textbf{0.913}/\textbf{0.124} & 26.87/0.911/\textbf{0.172} & 28.64/0.928/\textbf{0.157} & 29.35/0.931/\textbf{0.149} \\
    \midrule
    \rowcolor{gray!8}
    \multicolumn{7}{@{}l}{\textbf{Unposed}} \\
      2Xplat         & 25.18/0.830/0.194 & 25.89/0.840/0.186 & 26.60/0.861/0.175 & 24.50/0.839/0.223 & 26.95/0.884/0.189 & 27.11/0.888/0.182 \\
      ReSplat$_{\mathrm{re}}^{*}$ & 26.54/0.840/0.187 & 25.96/0.832/0.236 & 25.37/0.814/0.256 & 25.61/0.894/0.216 & 25.87/0.891/0.243 & 25.59/0.877/0.250 \\
      tttLRM$^{*}$ & 25.96/0.857/0.192 & 26.76/0.859/0.186 & 26.52/0.860/0.191 & 25.25/0.892/0.212 & 26.87/\textbf{0.916}/0.195 & 27.01/\textbf{0.912}/0.192 \\
      AdaptSplat$^{*}$ & 26.11/0.841/0.181 & 26.84/0.846/0.175 & 26.87/0.842/0.181 & 24.02/0.869/0.228 & 25.89/0.897/0.207 & 25.96/0.893/0.204 \\
      Ours$_{\mathrm{DA3}}$ & \textbf{28.17}/\textbf{0.891}/\textbf{0.141} & \textbf{28.50}/\textbf{0.890}/\textbf{0.140} & \textbf{28.58}/\textbf{0.895}/\textbf{0.138} & \textbf{26.54}/\textbf{0.896}/\textbf{0.180} & \textbf{27.76}/0.909/\textbf{0.170} & \textbf{28.16}/0.908/\textbf{0.165} \\
    \bottomrule
  \end{tabular}%
  }
\ifdefined\HiFiNVSPairedFloat
  \end{minipage}
\else
  \end{table}
\fi

  \par\vspace{\floatsep}
  \includegraphics[width=\linewidth]{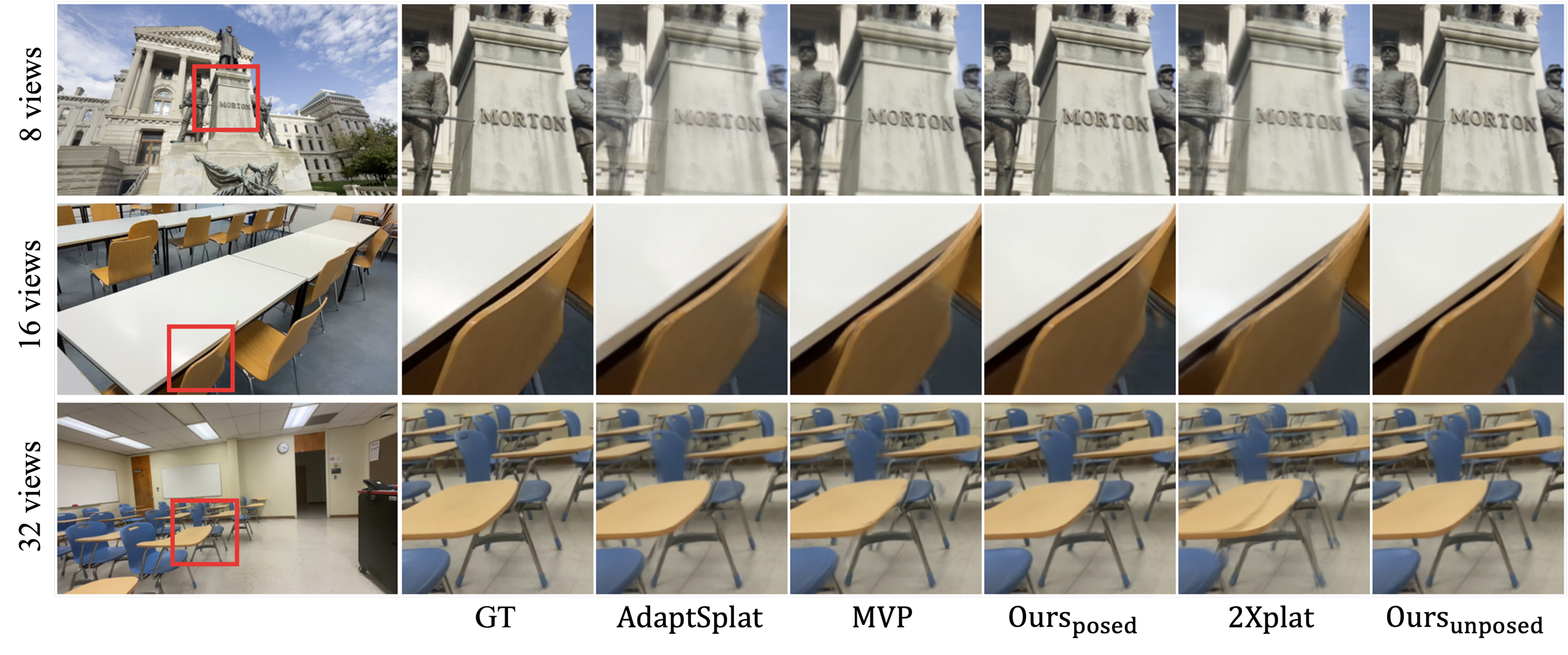}
  \vspace{-9pt}
  \setlength{\abovecaptionskip}{0pt}
  \captionof{figure}{Qualitative NVS comparison at $960\!\times\!540$. AdaptSplat,
  MVP, and Ours$_{\mathrm{posed}}$ use ground truth poses. 2Xplat fine tunes
  DA3 for camera prediction; Ours$_{\mathrm{unposed}}$ refines predictions
  from frozen DA3. Full images are provided in
\hyperref[anchor:app_full_nvs_960p]{Figure~\ref*{fig:app_full_nvs_960p}}.}
  \label{fig:qualitative_960p}
\end{figure}

\subsection{Training Objectives}
\label{sec:training}

We first train the Gaussian head and fine-tune the depth head while keeping
the visual geometry backbone frozen. Following the mix-forcing strategy of YoNoSplat \citep{ye2026yonosplat},
we initially train reconstruction with GT poses, then mix posed and
unposed settings to adapt the model to predicted source poses.
The reconstruction objective is
\begin{equation}
  \mathcal L_{\mathrm{NVS}}
  = \mathcal L_{\mathrm{rgb}}
  + \lambda_d\mathcal L_{\mathrm{depth}}
  + \lambda_{\delta}\mathcal R_{\delta}
  + \lambda_{\alpha}\mathcal R_{\alpha},
  \qquad
  \mathcal L_{\mathrm{depth}}
= \rho\!\left(\log D-\log D^{\mathrm{geo}}\right).
\label{eq:reconstruction_loss}
\end{equation}
Here, $\mathcal L_{\mathrm{rgb}}$ combines MSE and
LPIPS~\citep{zhang2018lpips} on novel views.
$D$ denotes the predicted source depth maps, $D^{\mathrm{geo}}$ denotes
the frozen backbone depth prior, and $\rho$ is the Huber loss.
$\mathcal R_{\delta}$ regularizes log-depth residuals,
while $\mathcal R_{\alpha}$ regularizes opacity SH coefficients.
Rendering supervision adapts $D$ for Gaussian placement, while
$\mathcal L_{\mathrm{depth}}$ constrains deviations from the pretrained
geometry.

We then freeze the reconstruction model and train the camera refiner,
supervising the refined cameras $C'$ with GT cameras.
The camera objective is
\begin{equation}
  \mathcal L_{\mathrm{cam}}
  = \mathcal L_{\mathrm{pose}}+\lambda_K\mathcal L_K.
  \label{eq:camera_loss}
\end{equation}
The pose loss $\mathcal L_{\mathrm{pose}}$ combines geodesic rotation error
with a Huber penalty on camera center errors.
The intrinsics loss $\mathcal L_K$ supervises focal lengths and principal points.
Loss details and training settings are provided in Appendix~\ref{app:implementation_details}.

\setlength{\textfloatsep}{24pt plus 2pt minus 2pt}
\setlength{\floatsep}{20pt plus 2pt minus 2pt}
\section{Experiments}
\label{sec:experiments}

\subsection{Experimental Setup}
\label{sec:exp_setup}

\paragraph{Implementation.}
Our main experiments use Depth Anything 3 (DA3) \citep{lin2025da3}
as the frozen visual geometry backbone.
We jointly train the depth and Gaussian heads at $448\!\times\!256$
for 70k iterations on 16 A800 GPUs, then fine-tune both heads at
$960\!\times\!540$ for 30k iterations.
The batch sizes are 8/4/2 for 8/16/32 source views during training
and 2/1 for 8/16 source views during fine-tuning.
Following the mix-forcing strategy in \citet{ye2026yonosplat}, we use ground-truth poses for the first 80\% of each
NVS training stage and sample pose-free batches with probability $0.1$ during the
remaining 20\%. For posed inputs, we align GT poses to the backbone predictions
via Sim(3), fitted using corresponding source camera poses.
The reprojection graph retains at most 48 neighboring patches from other
views and uses a relative depth threshold of $0.1$. After NVS training, we freeze both heads and train the
camera refiner at 480p and 960p on 8 GPUs for 20k iterations. The DA3-Giant
backbone contains 1.10B parameters, and the depth and Gaussian heads contain
44.1M and 145.8M parameters, respectively. The camera refiner contains 18.3M
parameters, including 11.7M in its frozen ResNet-18 encoder \citep{he2016resnet}.

\paragraph{Datasets.}
We train \method{} on DL3DV-10K \citep{ling2024dl3dv}.
Following prior work \citep{kang2025mvp,ye2026yonosplat},
we uniformly sample 8, 16, and 32 source images with maximum frame intervals
of 50, 100, and 150, respectively, and randomly select 8 target images from
the same interval, excluding the source images. We evaluate on the official
140-scene DL3DV benchmark using the same sampling protocol.

We evaluate generalization without additional training on Tanks \& Temples
and ScanNet++
\citep{riegler2020fvs,yeshwanth2023scannetpp}. For Tanks \& Temples, we follow
the FVS evaluation protocol on Truck, M60, Playground, and Train. For each
group of 8 official target images, we select 8, 16, or 32 source images
according to view overlap. For ScanNet++, we use the 20-scene validation
subset released with DA3-BENCH \citep{lin2025da3} and sample 8, 16, or 32
source images together with 8 target images from local iPhone trajectories.

\begin{table}[!t]
  \centering
  \caption{Novel view synthesis at $448\!\times\!256$ on DL3DV and
  Tanks \& Temples with 8, 16, and 32 input views.
  Metrics, camera settings, and method notation follow
  Table~\ref{tab:high_resolution_nvs}. LagerNVS follows its official target-query protocol without EPA.}
  \label{tab:dl3dv_448_nvs}
  \setlength{\tabcolsep}{1.5pt}
  \renewcommand{\arraystretch}{1.12}
  \resizebox{\linewidth}{!}{%
  \begin{tabular}{@{}lccc@{\hspace{4pt}}ccc@{}}
    \toprule
      \multirow{2}{*}{Method}
      & \multicolumn{3}{c}{DL3DV}
      & \multicolumn{3}{c}{Tanks \& Temples} \\
    \cmidrule(lr){2-4}\cmidrule(l){5-7}
      & 8V & 16V & 32V & 8V & 16V & 32V \\
    \midrule
    \rowcolor{gray!8}
    \multicolumn{7}{@{}l}{\textbf{Posed (GT poses)}} \\
      3DGS$_{\mathrm{7k}}$ & 22.53/0.750/0.238 & 25.94/0.837/0.168 & 28.61/0.907/0.121 & 14.93/0.457/0.447 & 17.12/0.611/0.335 & 20.02/0.746/\textbf{0.240} \\
      DepthSplat       & 22.11/0.728/0.173 & 21.01/0.695/0.213 & 19.17/0.638/0.283 & 18.10/0.606/0.307 & 17.68/0.572/0.347 & 16.92/0.536/0.390 \\
      IDESplat         & 23.95/0.824/0.154 & 21.51/0.753/0.221 & 19.26/0.669/0.306 & 18.11/0.602/0.327 & 17.13/0.542/0.382 & 16.37/0.498/0.441 \\
      ReSplat$_{\mathrm{init}}$ & 25.67/0.858/0.159 & 26.15/0.867/0.147 & 26.65/0.886/0.133 & 18.36/0.625/0.338 & 18.80/0.656/0.312 & 20.11/0.704/0.275 \\
      ReSplat$_{\mathrm{re}}$   & \textbf{27.36}/\textbf{0.889}/0.131 & \textbf{28.10}/\textbf{0.901}/0.117 & \textbf{28.84}/\textbf{0.920}/\textbf{0.102} & 19.12/0.667/0.309 & \textbf{19.66}/\textbf{0.699}/0.285 & \textbf{21.14}/\textbf{0.755}/\textbf{0.240} \\
      TokenGS          & 24.38/0.776/0.286 & 23.33/0.729/0.334 & 22.23/0.693/0.377 & 18.64/0.594/0.441 & 18.40/0.570/0.467 & 18.34/0.552/0.499 \\
      Ours$_{\mathrm{DA3}}$ & 26.93/0.880/\textbf{0.117} & 27.47/0.887/\textbf{0.112} & 27.99/0.903/\textbf{0.102} & \textbf{19.36}/\textbf{0.693}/\textbf{0.259} & 18.97/0.684/\textbf{0.278} & 20.25/0.727/0.253 \\
    \midrule
    \rowcolor{gray!8}
    \multicolumn{7}{@{}l}{\textbf{Unposed}} \\
      AnySplat         & 21.15/0.682/0.237 & 21.04/0.665/0.251 & 20.80/0.662/0.259 & 15.44/0.465/0.377 & 16.26/0.484/0.374 & 17.09/0.492/0.375 \\
      LagerNVS         & 23.72/0.722/0.182 & 22.99/0.688/0.197 & 22.88/0.691/0.195 & 18.38/0.524/0.302 & 17.96/0.499/0.318 & 18.00/0.488/0.326 \\
      DA3$_{\mathrm{GS}}$ & 20.20/0.597/0.254 & 20.85/0.627/0.241 & 20.73/0.630/0.242 & 16.96/0.456/0.372 & 17.32/0.478/0.358 & 17.68/0.474/0.358 \\
      ReSplat$_{\mathrm{re}}^{*}$ & 25.64/0.843/0.160 & 25.72/0.838/0.158 & 25.85/0.845/0.155 & 18.47/0.591/0.357 & 18.66/0.596/0.350 & 19.16/0.596/0.351 \\
      Ours$_{\mathrm{DA3}}$ & \textbf{26.85}/\textbf{0.874}/\textbf{0.121} & \textbf{27.17}/\textbf{0.875}/\textbf{0.119} & \textbf{27.48}/\textbf{0.887}/\textbf{0.113} & \textbf{19.31}/\textbf{0.671}/\textbf{0.269} & \textbf{18.89}/\textbf{0.664}/\textbf{0.288} & \textbf{19.91}/\textbf{0.689}/\textbf{0.273} \\
    \bottomrule
  \end{tabular}%
  }
\end{table}

\begin{figure}[!t]
  \centering
  \includegraphics[width=\linewidth]{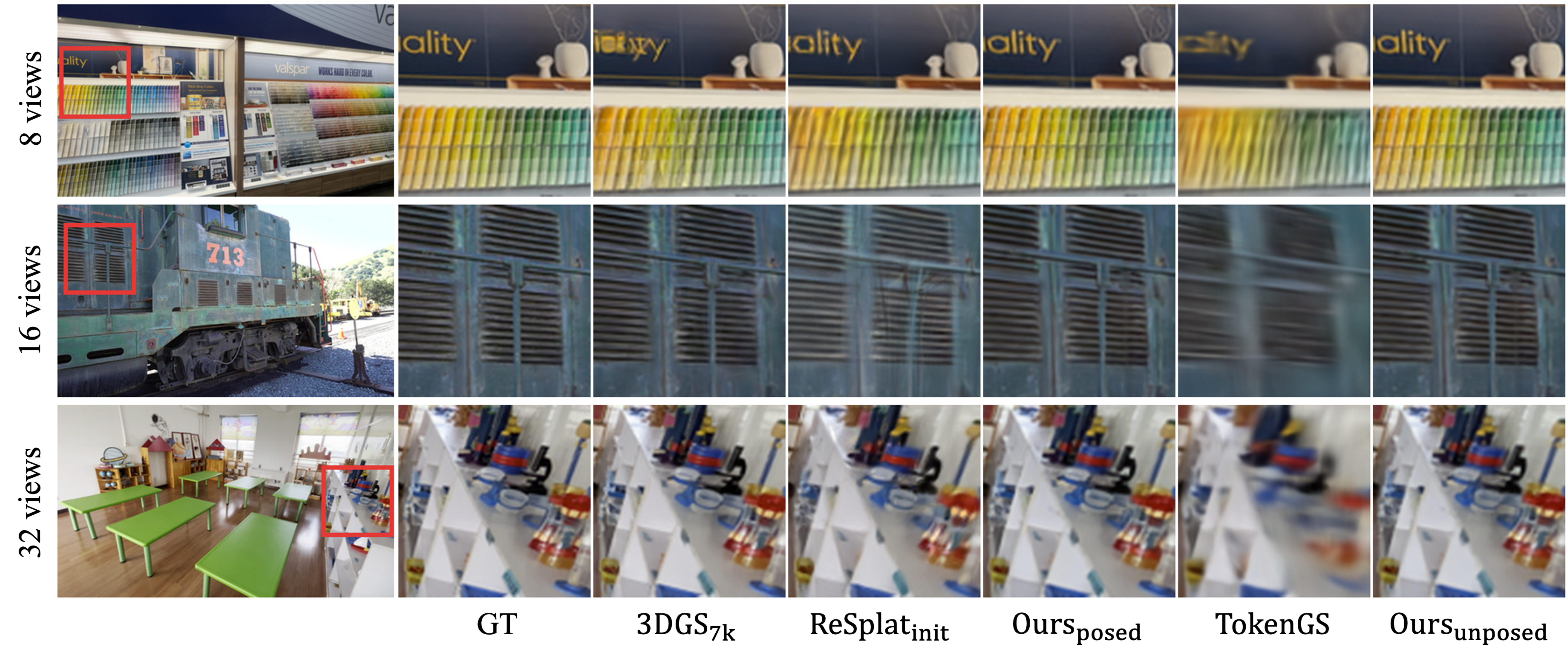}
  \vspace{-9pt}
  \setlength{\abovecaptionskip}{0pt}
  \caption{Qualitative NVS comparison at $448\!\times\!256$. All
  reconstruction methods use ground truth poses except
  Ours$_{\mathrm{unposed}}$. Full images are provided in
  Figure~\ref{fig:app_full_nvs_448p}.}
  \label{fig:qualitative_448p}
\end{figure}

\paragraph{Baselines.}
We benchmark \method{} at $960\!\times\!540$ and $448\!\times\!256$ and
include both posed and unposed methods. At
$960\!\times\!540$, posed baselines include ReSplat \citep{xu2025resplat},
Long-LRM \citep{ziwen2024longlrm}, tttLRM \citep{wang2026tttlrm},
iLRM-wide \citep{kang2026ilrm}, AdaptSplat \citep{xing2026adaptsplat}, and
MVP \citep{kang2025mvp}; 2Xplat \citep{jeong2026twoxplat} is the unposed
baseline. At $448\!\times\!256$, posed baselines include DepthSplat
\citep{xu2025depthsplat}, IDESplat \citep{long2026idesplat}, ReSplat, and
TokenGS \citep{ren2026tokengs}; unposed baselines include AnySplat
\citep{jiang2025anysplat}, LagerNVS \citep{szymanowicz2026lagernvs}, and
DA3$_{\mathrm{GS}}$ \citep{lin2025da3}. We also evaluate posed methods with
DA3 camera predictions: ReSplat$_{\mathrm{re}}$, tttLRM, and AdaptSplat at
$960\!\times\!540$, and ReSplat$_{\mathrm{re}}$ at $448\!\times\!256$.
These variants are marked with $^{*}$.
We evaluate the baselines using their released checkpoints.
ReSplat$_{\mathrm{init}}$ and ReSplat$_{\mathrm{re}}$ denote its initial and
recurrent predictions. 

For posed evaluation, we replace the predicted source cameras with GT
cameras for graph construction and Gaussian reconstruction, without
camera refinement. In the unposed setting, we rebuild the graph and Gaussian scene
with refined cameras.
Following \citet{ye2026yonosplat} and \citet{jeong2026twoxplat},
we apply evaluation-time pose alignment (EPA) to target cameras
for unposed evaluation, with the reconstructed scene fixed.
LagerNVS follows its official target-query protocol without EPA.
Evaluation details are provided in Appendix~\ref{app:unposed_evaluation}.

\begin{figure}[t]
  \centering
  \begin{minipage}[t]{0.650\linewidth}
    \vspace{0pt}
    \centering
    \includegraphics[width=\linewidth]{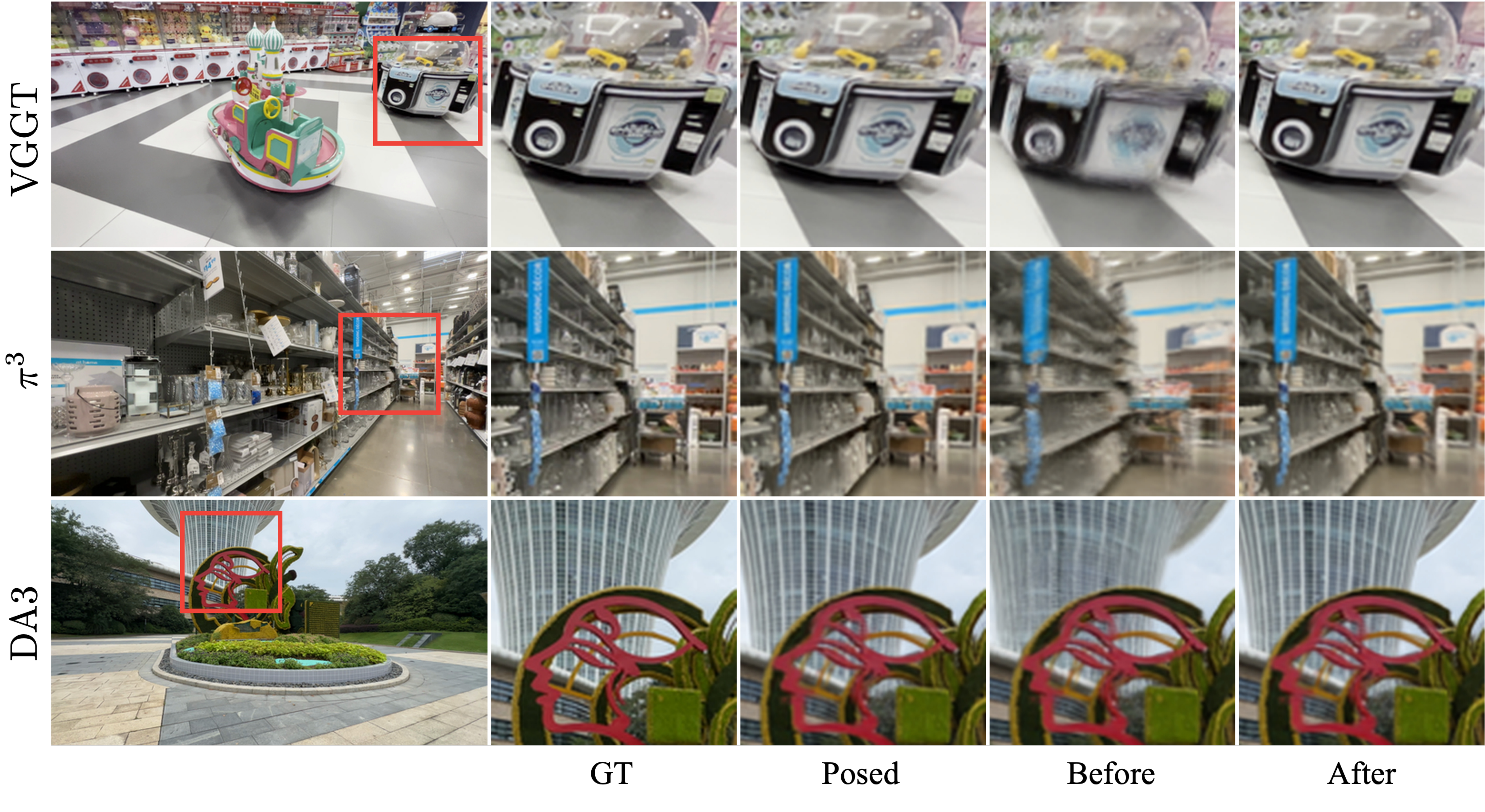}
    \vspace{-10pt}
    \setlength{\abovecaptionskip}{0pt}
    \setlength{\belowcaptionskip}{0pt}
    \captionof{figure}{Camera refinement in \method{} with VGGT,
$\pi^3$, and DA3 using 16 input views. Posed, Before, and After
use ground truth, predicted, and refined source cameras, respectively.}
    \label{fig:camera_refiner_16v}
  \end{minipage}\hfill
  \begin{minipage}[t]{0.330\linewidth}
    \vspace{0pt}
    \centering
    \setlength{\abovecaptionskip}{0pt}
    \setlength{\belowcaptionskip}{0pt}
    \captionof{table}{Quantitative results of camera refinement across backbones on DL3DV with 16 views.}
    \label{tab:camera_refiner_16v}
    \vspace{4pt}
    \footnotesize
    \begin{minipage}{0.96\linewidth}
    \centering
    \textbf{NVS quality (PSNR $\uparrow$)}\\[3pt]
    \setlength{\tabcolsep}{2.2pt}
    \renewcommand{\arraystretch}{1.15}
    \resizebox{\linewidth}{!}{%
    \begin{tabular}{@{}lccc@{}}
      \toprule
      \textbf{Backbone} & \textbf{Posed} & \textbf{Before} & \textbf{After} \\
      \midrule
      VGGT     & 26.669 & 24.090 & 25.914 \\
      $\pi^3$ & 26.902 & 26.055 & 26.702 \\
      DA3      & 27.550 & 26.401 & 27.299 \\
      \bottomrule
    \end{tabular}
    }
    \end{minipage}

    \vspace{5pt}
    \textbf{Source-camera accuracy (AUC $\uparrow$)}\\[2pt]
    \scriptsize
    \setlength{\tabcolsep}{1.0pt}
    \renewcommand{\arraystretch}{1.15}
    \resizebox{\linewidth}{!}{%
    \begin{tabular}{@{}lccc@{}}
      \toprule
      \textbf{Backbone} & \textbf{AUC@3} & \textbf{AUC@5} & \textbf{AUC@15} \\
      \midrule
      VGGT     & 0.55$\rightarrow$0.60 & 0.70$\rightarrow$0.73 & 0.90$\rightarrow$0.91 \\
      $\pi^3$ & 0.80$\rightarrow$0.89 & 0.87$\rightarrow$0.93 & 0.95$\rightarrow$0.98 \\
      DA3      & 0.59$\rightarrow$0.63 & 0.70$\rightarrow$0.72 & 0.89$\rightarrow$0.90 \\
      \bottomrule
    \end{tabular}
    }
  \end{minipage}
\end{figure}

\subsection{Feed-Forward Novel View Synthesis}
\label{sec:nvs_results}

\paragraph{Results at $960\!\times\!540$.}
Our method produces detailed reconstructions with fewer ghosting artifacts
and cleaner object boundaries (Figure~\ref{fig:qualitative_960p}),
consistent with the low LPIPS reported in
Table~\ref{tab:high_resolution_nvs}.
With GT source cameras, our method also achieves strong reconstruction
quality. Among the compared feed-forward baselines, only
ReSplat$_{\mathrm{re}}$ directly updates Gaussian parameters using
rendering errors.
In the unposed setting, our camera refiner mitigates the effect of
source camera errors, enabling the complete pipeline to surpass several
baselines supplied with GT poses.
\mbox{\emph{See more results in the demo video.}}

\paragraph{Results at $448\!\times\!256$.}
At $448\!\times\!256$, our method also delivers strong unposed reconstruction
on DL3DV and Tanks \& Temples (Table~\ref{tab:dl3dv_448_nvs} and
Figure~\ref{fig:qualitative_448p}). On DL3DV, reconstruction quality improves
with additional input views, while the gap between posed and unposed results
remains small. The Tanks \& Temples results further support generalization
beyond the training dataset.

\subsection{Cross-Backbone Reconstruction and Camera Refinement}
\label{sec:camera_results}

To evaluate our framework with different geometry backbones, we adapt
\method{} to VGGT and $\pi^3$. We initialize the Gaussian
head and camera refiner from our DA3 model, then fine-tune the depth and
Gaussian heads for 50K iterations and the camera refiner for 20K iterations.
Table~\ref{tab:camera_refiner_16v}
reports NVS quality and source camera pose AUC on DL3DV at
$480\!\times\!270$ with 16 input views. The results demonstrate that the
same reconstruction design supports NVS with all three backbones.
Camera refinement further improves pose accuracy and NVS quality in each
instance, narrowing the gap to reconstruction with GT poses.
Figure~\ref{fig:camera_refiner_16v} shows corresponding reductions in
blur and ghosting. Full results are provided in Appendix
Table~\ref{tab:backbone_camera_refine_compact}.

\subsection{Generalizability of Camera Refinement}
\label{sec:camera_refinement_generalization}

To evaluate generalization across NVS methods, we apply the same frozen
camera refiner to MVP, AdaptSplat, ReSplat$_{\mathrm{re}}$, and tttLRM without
fine-tuning. We evaluate on DL3DV at $960\!\times\!540$ with 16 input views,
initializing all pipelines with DA3 camera predictions. Each method provides
source RGB and depth renderings for camera refinement. We backproject the
rendered depths to obtain the 3D anchors used in Eq.~(\ref{eq:render_feedback_token}).
By operating on these renderings rather than internal reconstruction
features, the refiner can be coupled to different NVS architectures.
Each method then reconstructs the scene using the refined cameras.
ReSplat$_{\mathrm{re}}$ uses two recurrent
iterations before and after camera refinement. Refinement improves PSNR and
narrows the gap to posed reconstruction across all evaluated methods
(Table~\ref{tab:cross_decoder_refinement}), showing that the camera refiner
generalizes to rendering feedback from different NVS models.
See Table~\ref{tab:app_cross_method_metrics} and
Figure~\ref{fig:app_camera_transfer} for additional results.

\setlength{\intextsep}{12pt plus 2pt minus 2pt}
\subsection{Runtime Breakdown}
\label{sec:runtime_analysis}

Table~\ref{tab:runtime_breakdown} reports runtime on DL3DV with 16 input
views on a single NVIDIA A100 GPU. The breakdown separates initial
reconstruction from feedback refinement. Evidence includes image feature
extraction, reprojection, and construction of patch queries and evidence
tokens. Refiner covers feedback aggregation and camera update prediction.
Rebuild recomputes the graph and Gaussian scene with refined cameras.
FPS measures average rendering speed after Gaussian reconstruction.
Backbone inference dominates initial reconstruction. By reusing backbone
features and predicted depth, feedback refinement takes less time than
initial reconstruction.

\begingroup
\setlength{\abovecaptionskip}{2pt}
\begin{table}[!ht]
  \centering
  \begin{minipage}[t]{0.39\linewidth}
    \vspace{0pt}
    \raggedright
    \captionof{table}{\protect\raggedright Generalization of camera refiner
    (PSNR$\uparrow$).}
    \label{tab:cross_decoder_refinement}
    \vspace{2pt}
    \centering
    \footnotesize
    \setlength{\tabcolsep}{3.2pt}
    \renewcommand{\arraystretch}{1.05}
    \begin{tabular}{@{}lccc@{}}
      \toprule
      Method & Posed & Before & After \\
      \midrule
      Ours$_{\mathrm{DA3}}$     & 28.79 & 26.79 & 28.50 \\
      \midrule
      MVP                         & 27.38 & 26.18 & 27.17 \\
      AdaptSplat                  & 28.39 & 26.84 & 28.12 \\
      ReSplat$_{\mathrm{re}}$   & 28.48 & 25.96 & 27.07 \\
      tttLRM                      & 27.51 & 26.76 & 27.31 \\
      \bottomrule
    \end{tabular}
  \end{minipage}
  \hfill
  \begin{minipage}[t]{0.55\linewidth}
    \vspace{0pt}
    \raggedright
    \captionof{table}{\protect\raggedright Runtime breakdown on DL3DV
    at 16~views.}
    \label{tab:runtime_breakdown}
    \vspace{2pt}
    \centering
    \scriptsize
    \setlength{\tabcolsep}{2.0pt}
    \renewcommand{\arraystretch}{1.04}
    \begin{tabular*}{\linewidth}{@{\extracolsep{\fill}}lcccccc@{}}
      \toprule
      & \multicolumn{6}{c}{Initial Gaussian construction (ms)} \\
      \cmidrule(lr){2-7}
      Resolution & Backbone & Depth & Graph & Attention & Gaussian & Total \\
      \midrule
      $480\!\times\!270$ & 368.3 & 60.6 & 21.1 & 37.1 & 83.4 & 570.5 \\
      $960\!\times\!540$ & 2050.6 & 241.4 & 71.0 & 142.2 & 308.9 & 2814.2 \\
      \bottomrule
    \end{tabular*}
    \vspace{3pt}
    \begin{tabular*}{\linewidth}{@{\extracolsep{\fill}}lcccccc@{}}
      & \multicolumn{5}{c}{Feedback refinement (ms)} & \\
      \cmidrule(lr){2-6}
      Resolution & Render & Evidence & Refiner & Rebuild & Total & FPS$\uparrow$ \\
      \midrule
      $480\!\times\!270$ & 85.1 & 175.9 & 14.4 & 140.4 & 415.8 & 197.40 \\
      $960\!\times\!540$ & 240.5 & 461.4 & 38.0 & 520.5 & 1260.3 & 69.43 \\
      \bottomrule
    \end{tabular*}
  \end{minipage}
\end{table}

\endgroup

\subsection{Ablation Studies}
\label{sec:ablations}

For Table~\ref{tab:framework_camera_ablation}, we train the NVS ablation models for 70K iterations and the camera
refiner ablation models for 20K iterations on DL3DV using 8 GPUs.
All ablations are evaluated at $480\!\times\!270$ with 16 input views.

\begingroup
\begin{table}[!ht]
  \centering
  \caption{Component ablations on DL3DV with 16 input views.
  (a) Gaussian reconstruction variants with GT source cameras. (b) Camera refiner variants use
  predicted poses and share the same frozen reconstruction model.}
  \label{tab:framework_camera_ablation}
  \scriptsize
  \setlength{\tabcolsep}{1.8pt}
  \renewcommand{\arraystretch}{1.08}
  \begin{minipage}[t]{0.455\linewidth}
    \vspace{0pt}
    \centering
    \textbf{(a) Gaussian Reconstruction}\par\vspace{2pt}
    \setlength{\tabcolsep}{1.0pt}
    \begin{tabular*}{\linewidth}{@{\extracolsep{\fill}}lrrr@{}}
      \toprule
      Setting & PSNR$\uparrow$ & SSIM$\uparrow$ & LPIPS$\downarrow$ \\
      \midrule
      w/o depth refinement & 25.68 & 0.840 & 0.146 \\
      w/o depth residual & 27.04 & 0.877 & 0.122 \\
      w/o token adaptation & 26.28 & 0.870 & 0.130 \\
      w/o RGGA & 26.35 & 0.870 & 0.131 \\
      Global + frame attention & 26.47 & 0.873 & 0.128 \\
      \midrule
      \textbf{Full} & 27.16 & 0.881 & 0.120 \\
      \bottomrule
    \end{tabular*}
  \end{minipage}
  \hfill
  \begin{minipage}[t]{0.525\linewidth}
    \vspace{0pt}
    \centering
    \textbf{(b) Camera Refiner}\par\vspace{2pt}
    \setlength{\tabcolsep}{0.9pt}
    \begin{tabular*}{\linewidth}{@{\extracolsep{\fill}}lrrrr@{}}
      \toprule
      Setting & PSNR$\uparrow$ & SSIM$\uparrow$ & LPIPS$\downarrow$ & AUC@5$\uparrow$ \\
      \midrule
      Initial cameras & 26.40 & 0.852 & 0.139 & 0.703 \\
      w/o rendering feedback & 26.49 & 0.854 & 0.139 & 0.708 \\
      w/o image feature & 26.50 & 0.853 & 0.138 & 0.707 \\
      w/o rendering residuals & 27.22 & 0.875 & 0.124 & 0.722 \\
      Extrinsics only & 26.98 & 0.870 & 0.127 & 0.724 \\
      w/o graph rebuilding & 27.20 & 0.875 & 0.123 & 0.725 \\
      \midrule
      \textbf{Full} & 27.28 & 0.877 & 0.122 & 0.725 \\
      \bottomrule
    \end{tabular*}
  \end{minipage}
\end{table}
\endgroup

\begingroup
\paragraph{Gaussian reconstruction.}
We ablate depth processing and token adaptation. ``w/o depth refinement''
uses frozen backbone depth $D^{\mathrm{geo}}$ and disables the Gaussian depth residual;
``w/o depth residual'' retains $D$ but removes this residual.
Figures~\hyperref[anchor:app_depth_adaptation]{\ref*{fig:app_depth_adaptation}}
and~\hyperref[anchor:app_depth_backbones]{\ref*{fig:app_depth_backbones}}
show depth predictions before and after fine-tuning.
``w/o token adaptation'' bypasses the adaptation module, while
``w/o RGGA'' removes reprojection-guided graph attention and retains
frame attention.
``Global + frame attention'' replaces graph attention with global
self-attention over all source patches while retaining frame attention.
Within our feature adaptation module, reprojection-guided attention
yields better reconstruction quality than global self-attention.
For unposed inputs, adding RGGA improves PSNR from 25.62 to 26.40 dB
before camera refinement and from 26.35 to 27.30 dB after refinement.

\paragraph{Camera refiner.}
We ablate rendering evidence, camera updates, and graph rebuilding.
For the three input ablations, we train separate refiners with the
corresponding inputs removed during both training and evaluation.
``w/o rendering feedback'' excludes rendering evidence and yields
reconstruction quality close to the initial result.
``w/o image feature'' removes ResNet features and their residuals while
retaining RGB evidence. The smaller improvement from refinement
highlights the importance of image features for interpreting rendering
feedback.
``w/o rendering residuals'' removes RGB and feature residuals but retains
the rendered appearance.
For ``Extrinsics only'', we train a separate refiner to update only
extrinsics, keeping the predicted intrinsics unchanged.
``w/o graph rebuilding'' uses the full refiner but reuses the initial
graph connectivity after camera refinement during evaluation.
\endgroup
\FloatBarrier

\subsection{Comparison with Test-Time Optimization}
\label{sec:tto_comparison}

We compare the accuracy and efficiency of our feed-forward camera
refiner with those of test-time optimization (TTO) across three
geometry backbones. TTO optimizes the source camera intrinsics and
extrinsics by minimizing a source-view rendering loss with the
Gaussians fixed. TTO-10 and TTO-20 use 10 and 20 iterations,
respectively, followed by a single scene reconstruction with the
updated cameras. We evaluate unposed NVS on 140 DL3DV scenes with
16 input views at $480\!\times\!270$. Table~\ref{tab:tto_comparison}
compares novel-view PSNR, pose AUC@$5^\circ$, and the time required
for camera correction and scene rebuilding.

\begin{table}[!ht]
  \centering
  \caption{Comparison with TTO. Each backbone column reports
  PSNR (dB) / AUC@$5^\circ$ (\%). Runtime is averaged across the
  three backbones on a single scene using an RTX 5090.}
  \label{tab:tto_comparison}
  \vspace{2pt}
\footnotesize
  \begin{tabular*}{\linewidth}{@{\extracolsep{\fill}}lcccc@{}}
    \toprule
    Method & DA3 & $\pi^3$ & VGGT & Time cost (s)$\downarrow$ \\
    \midrule
    w/o refiner & 26.40 / 70.33 & 26.08 / 87.09 & 24.08 / 69.70 & 0.00 \\
    TTO-10      & 26.65 / 70.83 & 26.38 / 88.17 & 24.25 / 69.76 & 29.34 \\
    TTO-20      & 26.66 / 70.98 & 26.42 / 88.64 & 24.28 / 69.81 & 58.51 \\
    Our refiner & \textbf{27.30 / 72.48}
                & \textbf{26.70 / 92.93}
                & \textbf{25.91 / 73.05} & 0.24 \\
    \bottomrule
  \end{tabular*}
\end{table}
\FloatBarrier

Across all three backbones, our feed-forward refiner achieves higher
PSNR and pose AUC@$5^\circ$ in less time than TTO.

\subsection{HiFiNVS with Different Backbone Sizes}
\label{sec:backbone_size}

To assess how well \method{} adapts to different backbone sizes, we
evaluate it with DA3-Large (DA3-L, 0.35B parameters)
and DA3-Giant (DA3-G, 1.10B parameters) \citep{lin2025da3}.
With DA3-L frozen, we fine-tune the depth and Gaussian heads for
20k iterations. Both models share the same frozen camera refiner.
Our faster variant, $\mathrm{refiner}_{\mathrm{fast}}$, applies the
refined cameras directly to the per-view Gaussians from the initial
reconstruction, avoiding a second round of graph construction and
Gaussian decoding.

\begin{table}[!ht]
  \centering
  \caption{Unposed NVS on 140 DL3DV scenes with 16 input views at
  $480\!\times\!270$. On an RTX 5090, total time is backbone inference +
  first reconstruction + second reconstruction with refinement.
  The first two terms give the time without refinement.
  Arrows indicate results before and after refinement.}
  \label{tab:backbone_size}
  \vspace{2pt}
\footnotesize
  \setlength{\tabcolsep}{2.5pt}
  \begin{tabular*}{\linewidth}{@{\extracolsep{\fill}}lccc@{}}
    \toprule
    Setting & Time (s)$\downarrow$ & PSNR (dB)$\uparrow$
    & AUC@$5^\circ$ (\%)$\uparrow$ \\
    \midrule
    DA3-L + refiner
    & $0.135+0.149+0.231=0.515$
    & $25.60\to26.50$ & $69.05\to72.37$ \\
    DA3-L + $\mathrm{refiner}_{\mathrm{fast}}$
    & $0.135+0.149+0.133=0.417$
    & $25.60\to26.43$ & $69.05\to72.37$ \\
    DA3-G + refiner
    & $0.342+0.149+0.231=0.722$
    & $26.40\to27.30$ & $70.33\to72.48$ \\
    \bottomrule
  \end{tabular*}
\end{table}
\FloatBarrier

DA3-L with refinement achieves comparable PSNR and higher pose
AUC@$5^\circ$ than DA3-G without refinement at similar end-to-end latency.
The fast variant retains most of the PSNR gain while reducing latency.
Camera refinement consistently improves rendering quality and pose accuracy
across backbone architectures (Table~\ref{tab:camera_refiner_16v}) and
model sizes (Table~\ref{tab:backbone_size}). These results establish \method{}
as a general framework for unposed NVS.

\section{Conclusion}
\label{sec:conclusion}

\noindent\textbf{Limitations.} Our method relies on the initial geometry
predicted by the frozen backbone. Errors in depth or camera estimates can
compromise both reprojection correspondences and rendering feedback, even
with a fine-tuned depth head and a single camera update.

We present \method{}, which exploits predicted geometry not only for
reconstruction but also to establish explicit cross-view constraints for
feature adaptation and camera refinement.
\method{} achieves state-of-the-art unposed NVS performance across the benchmarks.
Camera refinement improves both pose accuracy and NVS quality across
DA3, $\pi^3$, and VGGT.
These results support a general framework for high-fidelity feed-forward
NVS built on pretrained visual geometry backbones.

\par
\pagebreak
\raggedbottom
\setlength{\parskip}{6pt}

\let\section\HiFiOriginalSection
\let\subsection\HiFiOriginalSubsection
\let\paragraph\HiFiOriginalParagraph
\subsubsection*{Acknowledgments}
We thank the anonymous reviewers for their constructive feedback.
We also thank Hongyu Tao, Haoming Yu, Deyan Kong, Xiuchao Wu, and Jiamin Xu for
insightful discussions. We are grateful to Geely for collaborating with us
and providing computational resources.

Weiwei Xu is partially supported by the National Key Research and Development
Program of China (No.~2024YFE0216600) and the National Natural Science
Foundation of China (No.~62421003). This project is supported by Shanghai
TOPBOT Technology Ltd. Shuaiying Hou is partially supported by the Yongjiang
Innovation Project (No.~2025Z062) and the Postdoctoral Fellowship Program
of CPSF (No.~GZC20252516).

\subsection*{AI use statement}
We used LLMs to assist with developing evaluation scripts that integrate
official implementations for consistent comparison across methods, reviewing
experimental protocols and results, and editing the manuscript. The authors
reviewed all AI-assisted content and take responsibility for the final manuscript.

\subsection*{Reproducibility statement}
Section~\ref{sec:method} describes the model and training objectives, and
Section~\ref{sec:exp_setup} details the experimental settings.
Appendices~\ref{app:pipeline_details}, \ref{app:implementation_details},
and~\ref{app:evaluation_protocols} provide further details on the architecture,
training, image preprocessing, and evaluation protocols.
We plan to release model checkpoints and inference code publicly.

\addtolength{\bibsep}{-2.8pt}
\bibliography{iclr2027_conference}

\begin{thebibliography}{52}
\providecommand{\natexlab}[1]{#1}
\providecommand{\url}[1]{\texttt{#1}}
\expandafter\ifx\csname urlstyle\endcsname\relax
  \providecommand{\doi}[1]{doi: #1}\else
  \providecommand{\doi}{doi: \begingroup \urlstyle{rm}\Url}\fi

\bibitem[An et~al.(2026)An, Jung, Kim, Kim, Jeon, Han, Fukuda, Narihira, Ko,
  Kim, Hong, Mitsufuji, and Kim]{an2026c3g}
Honggyu An, Jaewoo Jung, Mungyeom Kim, Chaehyun Kim, Minkyeong Jeon, Jisang
  Han, Kazumi Fukuda, Takuya Narihira, Hyunah Ko, Junsu Kim, Sunghwan Hong,
  Yuki Mitsufuji, and Seungryong Kim.
\newblock Learning compact {3D} representations from feed-forward novel view
  synthesis.
\newblock In \emph{CVPR}, 2026.

\bibitem[Charatan et~al.(2024)Charatan, Li, Tagliasacchi, and
  Sitzmann]{charatan2024pixelsplat}
David Charatan, Sizhe~Lester Li, Andrea Tagliasacchi, and Vincent Sitzmann.
\newblock {pixelSplat}: {3D} gaussian splats from image pairs for scalable
  generalizable {3D} reconstruction.
\newblock In \emph{CVPR}, 2024.

\bibitem[Chen \& Lee(2023)Chen and Lee]{chen2023dbarf}
Yu~Chen and Gim~Hee Lee.
\newblock {DBARF}: Deep bundle-adjusting generalizable neural radiance fields.
\newblock In \emph{CVPR}, 2023.

\bibitem[Chen et~al.(2024)Chen, Xu, Zheng, Zhuang, Pollefeys, Geiger, Cham, and
  Cai]{chen2024mvsplat}
Yuedong Chen, Haofei Xu, Chuanxia Zheng, Bohan Zhuang, Marc Pollefeys, Andreas
  Geiger, Tat-Jen Cham, and Jianfei Cai.
\newblock {MVSplat}: Efficient {3D} gaussian splatting from sparse multi-view
  images.
\newblock In \emph{ECCV}, 2024.

\bibitem[Chen et~al.(2025)Chen, Tan, Zhang, Bi, Luan, Hong, Li, and
  Xu]{ziwen2024longlrm}
Ziwen Chen, Hao Tan, Kai Zhang, Sai Bi, Fujun Luan, Yicong Hong, Fuxin Li, and
  Zexiang Xu.
\newblock {Long-LRM}: Long-sequence large reconstruction model for
  wide-coverage gaussian splats.
\newblock In \emph{ICCV}, 2025.

\bibitem[Deng et~al.(2026)Deng, Peng, Zhang, Heal, Sun, Flynn, Marschner, and
  Chai]{deng2026selfi}
Youming Deng, Songyou Peng, Junyi Zhang, Kathryn Heal, Tiancheng Sun, John
  Flynn, Steve Marschner, and Lucy Chai.
\newblock {Selfi}: Self-improving reconstruction engine via {3D} geometric
  feature alignment.
\newblock In \emph{CVPR}, 2026.

\bibitem[He et~al.(2016)He, Zhang, Ren, and Sun]{he2016resnet}
Kaiming He, Xiangyu Zhang, Shaoqing Ren, and Jian Sun.
\newblock Deep residual learning for image recognition.
\newblock In \emph{CVPR}, 2016.

\bibitem[Hong et~al.(2025)Hong, Jung, Shin, Han, Yang, Luo, and
  Kim]{hong2025pf3plat}
Sunghwan Hong, Jaewoo Jung, Heeseong Shin, Jisang Han, Jiaolong Yang, Chong
  Luo, and Seungryong Kim.
\newblock {PF3plat}: Pose-free feed-forward {3D} gaussian splatting for novel
  view synthesis.
\newblock In \emph{ICML}, 2025.

\bibitem[Huang \& Mikolajczyk(2025)Huang and Mikolajczyk]{huang2025spfsplat}
Ranran Huang and Krystian Mikolajczyk.
\newblock No pose at all: Self-supervised pose-free {3D} gaussian splatting
  from sparse views.
\newblock In \emph{ICCV}, 2025.

\bibitem[Imtiaz et~al.(2025)Imtiaz, Chai, Heal, Luo, Park, Dy, and
  Flynn]{imtiaz2025lvt}
Tooba Imtiaz, Lucy Chai, Kathryn Heal, Xuan Luo, Jungyeon Park, Jennifer Dy,
  and John Flynn.
\newblock {LVT}: Large-scale scene reconstruction via local view transformers.
\newblock In \emph{SIGGRAPH Asia}, 2025.

\bibitem[Jeong et~al.(2027)Jeong, Lee, Kang, Yang, Sun, Nam, and
  Park]{jeong2026twoxplat}
Hwasik Jeong, Seungryong Lee, Gyeongjin Kang, Seungkwon Yang, Xiangyu Sun,
  Seungtae Nam, and Eunbyung Park.
\newblock {2Xplat}: Decoupling geometry and appearance modeling for
  feed-forward {3D} gaussian splatting.
\newblock In \emph{AAAI}, 2027.

\bibitem[Jiang et~al.(2025)Jiang, Mao, Xu, Lu, Ren, Jin, Xu, Yu, Pang, Zhao,
  Lin, and Dai]{jiang2025anysplat}
Lihan Jiang, Yucheng Mao, Linning Xu, Tao Lu, Kerui Ren, Yichen Jin, Xudong Xu,
  Mulin Yu, Jiangmiao Pang, Feng Zhao, Dahua Lin, and Bo~Dai.
\newblock {AnySplat}: Feed-forward {3D} gaussian splatting from unconstrained
  views.
\newblock \emph{ACM TOG}, 2025.

\bibitem[Kang et~al.(2025)Kang, Yoo, Park, Nam, Im, Shin, Kim, and
  Park]{kang2025selfsplat}
Gyeongjin Kang, Jisang Yoo, Jihyeon Park, Seungtae Nam, Hyeonsoo Im, Sangheon
  Shin, Sangpil Kim, and Eunbyung Park.
\newblock {SelfSplat}: Pose-free and {3D} prior-free generalizable {3D}
  gaussian splatting.
\newblock In \emph{CVPR}, 2025.

\bibitem[Kang et~al.(2026{\natexlab{a}})Kang, Nam, Yang, Sun, Khamis, Mohamed,
  and Park]{kang2026ilrm}
Gyeongjin Kang, Seungtae Nam, Seungkwon Yang, Xiangyu Sun, Sameh Khamis,
  Abdelrahman Mohamed, and Eunbyung Park.
\newblock {iLRM}: An iterative large {3D} reconstruction model.
\newblock In \emph{CVPR}, 2026{\natexlab{a}}.

\bibitem[Kang et~al.(2026{\natexlab{b}})Kang, Yang, Nam, Lee, Kim, and
  Park]{kang2025mvp}
Gyeongjin Kang, Seungkwon Yang, Seungtae Nam, Younggeun Lee, Jungwoo Kim, and
  Eunbyung Park.
\newblock Multi-view pyramid transformer: Look coarser to see broader.
\newblock In \emph{CVPR}, 2026{\natexlab{b}}.

\bibitem[Keetha et~al.(2026)Keetha, M{\"u}ller, Sch{\"o}nberger, Porzi, Zhang,
  Fischer, Knapitsch, Zauss, Weber, Antunes, Luiten, Lopez-Antequera,
  Rota~Bul{\`o}, Richardt, Ramanan, Scherer, and
  Kontschieder]{keetha2026mapanything}
Nikhil Keetha, Norman M{\"u}ller, Johannes Sch{\"o}nberger, Lorenzo Porzi,
  Yuchen Zhang, Tobias Fischer, Arno Knapitsch, Duncan Zauss, Ethan Weber,
  Nelson Antunes, Jonathon Luiten, Manuel Lopez-Antequera, Samuel
  Rota~Bul{\`o}, Christian Richardt, Deva Ramanan, Sebastian Scherer, and Peter
  Kontschieder.
\newblock {MapAnything}: Universal feed-forward metric {3D} reconstruction.
\newblock In \emph{3DV}, 2026.

\bibitem[Kerbl et~al.(2023)Kerbl, Kopanas, Leimk{\"u}hler, and
  Drettakis]{kerbl2023gaussians}
Bernhard Kerbl, Georgios Kopanas, Thomas Leimk{\"u}hler, and George Drettakis.
\newblock {3D} gaussian splatting for real-time radiance field rendering.
\newblock \emph{ACM TOG}, 2023.

\bibitem[Leroy et~al.(2024)Leroy, Cabon, and Revaud]{leroy2024mast3r}
Vincent Leroy, Yohann Cabon, and Jerome Revaud.
\newblock Grounding image matching in {3D} with {MASt3R}.
\newblock In \emph{ECCV}, 2024.

\bibitem[Li et~al.(2024)Li, Gao, Wu, Zhang, Dai, Zhao, Feng, Ding, Wang, and
  Han]{li2024ggrt}
Hao Li, Yuanyuan Gao, Chenming Wu, Dingwen Zhang, Yalun Dai, Chen Zhao,
  Haocheng Feng, Errui Ding, Jingdong Wang, and Junwei Han.
\newblock {GGRt}: Towards pose-free generalizable {3D} gaussian splatting in
  real-time.
\newblock In \emph{ECCV}, 2024.

\bibitem[Lin et~al.(2021{\natexlab{a}})Lin, Ma, Torralba, and
  Lucey]{lin2021barf}
Chen-Hsuan Lin, Wei-Chiu Ma, Antonio Torralba, and Simon Lucey.
\newblock {BARF}: Bundle-adjusting neural radiance fields.
\newblock In \emph{ICCV}, 2021{\natexlab{a}}.

\bibitem[Lin et~al.(2026)Lin, Chen, Liew, Chen, Li, Zhao, Peng, Guo, Zhou, Shi,
  Feng, and Kang]{lin2025da3}
Haotong Lin, Sili Chen, Jun~Hao Liew, Donny~Y. Chen, Zhenyu Li, Yang Zhao, Sida
  Peng, Hengkai Guo, Xiaowei Zhou, Guang Shi, Jiashi Feng, and Bingyi Kang.
\newblock {Depth Anything 3}: Recovering the visual space from any views.
\newblock In \emph{ICLR}, 2026.

\bibitem[Lin et~al.(2021{\natexlab{b}})Lin, Florence, Barron, Rodriguez, Isola,
  and Lin]{lin2021inerf}
Yen-Chen Lin, Pete Florence, Jonathan~T. Barron, Alberto Rodriguez, Phillip
  Isola, and Tsung-Yi Lin.
\newblock {iNeRF}: Inverting neural radiance fields for pose estimation.
\newblock In \emph{IROS}, 2021{\natexlab{b}}.

\bibitem[Ling et~al.(2024)Ling, Sheng, Tu, Zhao, Xin, Wan, Yu, Guo, Yu, Lu, Li,
  Sun, Ashok, Mukherjee, Kang, Kong, Hua, Zhang, Benes, and
  Bera]{ling2024dl3dv}
Lu~Ling, Yichen Sheng, Zhi Tu, Wentian Zhao, Cheng Xin, Kun Wan, Lantao Yu,
  Qianyu Guo, Zixun Yu, Yawen Lu, Xuanmao Li, Xingpeng Sun, Rohan Ashok,
  Aniruddha Mukherjee, Hao Kang, Xiangrui Kong, Gang Hua, Tianyi Zhang, Bedrich
  Benes, and Aniket Bera.
\newblock {DL3DV-10K}: A large-scale scene dataset for deep learning-based {3D}
  vision.
\newblock In \emph{CVPR}, 2024.

\bibitem[Liu et~al.(2025)Liu, Fan, Yu, Li, Lu, and Yuan]{liu2025monosplat}
Yifan Liu, Keyu Fan, Weihao Yu, Chenxin Li, Hao Lu, and Yixuan Yuan.
\newblock {MonoSplat}: Generalizable {3D} gaussian splatting from monocular
  depth foundation models.
\newblock In \emph{CVPR}, 2025.

\bibitem[Long et~al.(2026)Long, Wu, Jiang, Zhang, Ji, and Gu]{long2026idesplat}
Wei Long, Haifeng Wu, Shiyin Jiang, Jinhua Zhang, Xinchun Ji, and Shuhang Gu.
\newblock {IDESplat}: Iterative depth probability estimation for generalizable
  {3D} gaussian splatting.
\newblock In \emph{CVPR}, 2026.

\bibitem[Mildenhall et~al.(2020)Mildenhall, Srinivasan, Tancik, Barron,
  Ramamoorthi, and Ng]{mildenhall2020nerf}
Ben Mildenhall, Pratul~P. Srinivasan, Matthew Tancik, Jonathan~T. Barron, Ravi
  Ramamoorthi, and Ren Ng.
\newblock {NeRF}: Representing scenes as neural radiance fields for view
  synthesis.
\newblock In \emph{ECCV}, 2020.

\bibitem[Potje et~al.(2024)Potje, Cadar, Araujo, Martins, and
  Nascimento]{potje2024xfeat}
Guilherme Potje, Felipe Cadar, Andr\'e Araujo, Renato Martins, and Erickson~R.
  Nascimento.
\newblock {XFeat}: Accelerated features for lightweight image matching.
\newblock In \emph{CVPR}, 2024.

\bibitem[Ranftl et~al.(2021)Ranftl, Bochkovskiy, and Koltun]{ranftl2021vision}
Ren{\'e} Ranftl, Alexey Bochkovskiy, and Vladlen Koltun.
\newblock Vision transformers for dense prediction.
\newblock In \emph{ICCV}, 2021.

\bibitem[Ren et~al.(2026)Ren, Tyszkiewicz, Huang, and Gojcic]{ren2026tokengs}
Jiawei Ren, Michal~Jan Tyszkiewicz, Jiahui Huang, and Zan Gojcic.
\newblock {TokenGS}: Decoupling {3D} gaussian prediction from pixels with
  learnable tokens.
\newblock In \emph{CVPR}, 2026.

\bibitem[Riegler \& Koltun(2020)Riegler and Koltun]{riegler2020fvs}
Gernot Riegler and Vladlen Koltun.
\newblock Free view synthesis.
\newblock In \emph{ECCV}, 2020.

\bibitem[Smart et~al.(2024)Smart, Zheng, Laina, and
  Prisacariu]{smart2024splatt3r}
Brandon Smart, Chuanxia Zheng, Iro Laina, and Victor~Adrian Prisacariu.
\newblock {Splatt3R}: Zero-shot gaussian splatting from uncalibrated image
  pairs.
\newblock \emph{arXiv:2408.13912}, 2024.

\bibitem[Smart et~al.(2026)Smart, Zheng, Laina, and
  Prisacariu]{smart2026splatt3rfusion}
Brandon Smart, Chuanxia Zheng, Iro Laina, and Victor~Adrian Prisacariu.
\newblock Learning compact {3D} gaussians via feed-forward point fusion.
\newblock In \emph{3DV}, 2026.

\bibitem[Szymanowicz et~al.(2026)Szymanowicz, Chen, Wang, Rupprecht, and
  Vedaldi]{szymanowicz2026lagernvs}
Stanislaw Szymanowicz, Minghao Chen, Jianyuan Wang, Christian Rupprecht, and
  Andrea Vedaldi.
\newblock {LagerNVS}: Latent geometry for fully neural real-time novel view
  synthesis.
\newblock In \emph{CVPR}, 2026.

\bibitem[Tang et~al.(2025)Tang, Fan, Wang, Xu, Ranjan, Schwing, and
  Yan]{tang2025mvdust3r}
Zhenggang Tang, Yuchen Fan, Dilin Wang, Hongyu Xu, Rakesh Ranjan, Alexander
  Schwing, and Zhicheng Yan.
\newblock {MV-DUSt3R+}: Single-stage scene reconstruction from sparse views in
  2 seconds.
\newblock In \emph{CVPR}, 2025.

\bibitem[Wang et~al.(2026{\natexlab{a}})Wang, Tan, Wang, Chen, Liu, Sunkavalli,
  Bi, Liu, and Hu]{wang2026tttlrm}
Chen Wang, Hao Tan, Yifan Wang, Zhiqin Chen, Yuheng Liu, Kalyan Sunkavalli, Sai
  Bi, Lingjie Liu, and Yiwei Hu.
\newblock {tttLRM}: Test-time training for long context and autoregressive {3D}
  reconstruction.
\newblock In \emph{CVPR}, 2026{\natexlab{a}}.

\bibitem[Wang \& Agapito(2025)Wang and Agapito]{wang2025spann3r}
Hengyi Wang and Lourdes Agapito.
\newblock {3D} reconstruction with spatial memory.
\newblock In \emph{3DV}, 2025.

\bibitem[Wang et~al.(2025{\natexlab{a}})Wang, Chen, Karaev, Vedaldi, Rupprecht,
  and Novotny]{wang2025vggt}
Jianyuan Wang, Minghao Chen, Nikita Karaev, Andrea Vedaldi, Christian
  Rupprecht, and David Novotny.
\newblock {VGGT}: Visual geometry grounded transformer.
\newblock In \emph{CVPR}, 2025{\natexlab{a}}.

\bibitem[Wang et~al.(2025{\natexlab{b}})Wang, Zhang, Holynski, Efros, and
  Kanazawa]{wang2025cut3r}
Qianqian Wang, Yifei Zhang, Aleksander Holynski, Alexei~A. Efros, and Angjoo
  Kanazawa.
\newblock Continuous {3D} perception model with persistent state.
\newblock In \emph{CVPR}, 2025{\natexlab{b}}.

\bibitem[Wang et~al.(2024)Wang, Leroy, Cabon, Chidlovskii, and
  Revaud]{wang2024dust3r}
Shuzhe Wang, Vincent Leroy, Yohann Cabon, Boris Chidlovskii, and Jerome Revaud.
\newblock {DUSt3R}: Geometric {3D} vision made easy.
\newblock In \emph{CVPR}, 2024.

\bibitem[Wang et~al.(2026{\natexlab{b}})Wang, Zhou, Zhu, Chang, Zhou, Li, Chen,
  Pang, Shen, and He]{wang2025pi3}
Yifan Wang, Jianjun Zhou, Haoyi Zhu, Wenzheng Chang, Yang Zhou, Zizun Li, Junyi
  Chen, Jiangmiao Pang, Chunhua Shen, and Tong He.
\newblock {${\pi}^3$}: Permutation-equivariant visual geometry learning.
\newblock In \emph{ICLR}, 2026{\natexlab{b}}.

\bibitem[Xing et~al.(2026)Xing, Wang, and Shi]{xing2026adaptsplat}
Mingwei Xing, Xinliang Wang, and Yifeng Shi.
\newblock {AdaptSplat}: Adapting vision foundation models for feed-forward {3D}
  gaussian splatting.
\newblock \emph{arXiv:2605.10239}, 2026.

\bibitem[Xu et~al.(2025{\natexlab{a}})Xu, Peng, Wang, Blum, Barath, Geiger, and
  Pollefeys]{xu2025depthsplat}
Haofei Xu, Songyou Peng, Fangjinhua Wang, Hermann Blum, Daniel Barath, Andreas
  Geiger, and Marc Pollefeys.
\newblock {DepthSplat}: Connecting gaussian splatting and depth.
\newblock In \emph{CVPR}, 2025{\natexlab{a}}.

\bibitem[Xu et~al.(2026)Xu, Barath, Geiger, and Pollefeys]{xu2025resplat}
Haofei Xu, Daniel Barath, Andreas Geiger, and Marc Pollefeys.
\newblock {ReSplat}: Learning recurrent gaussian splatting.
\newblock In \emph{ECCV}, 2026.

\bibitem[Xu et~al.(2025{\natexlab{b}})Xu, Gao, and Shan]{xu2025freesplatter}
Jiale Xu, Shenghua Gao, and Ying Shan.
\newblock {FreeSplatter}: Pose-free gaussian splatting for sparse-view {3D}
  reconstruction.
\newblock In \emph{ICCV}, 2025{\natexlab{b}}.

\bibitem[Yang et~al.(2025)Yang, Sax, Liang, Henaff, Tang, Cao, Chai, Meier, and
  Feiszli]{yang2025fast3r}
Jianing Yang, Alexander Sax, Kevin~J. Liang, Mikael Henaff, Hao Tang, Ang Cao,
  Joyce Chai, Franziska Meier, and Matt Feiszli.
\newblock {Fast3R}: Towards {3D} reconstruction of 1000+ images in one forward
  pass.
\newblock In \emph{CVPR}, 2025.

\bibitem[Ye et~al.(2025)Ye, Liu, Xu, Li, Pollefeys, Yang, and
  Peng]{ye2025noposplat}
Botao Ye, Sifei Liu, Haofei Xu, Xueting Li, Marc Pollefeys, Ming-Hsuan Yang,
  and Songyou Peng.
\newblock No pose, no problem: Surprisingly simple {3D} gaussian splats from
  sparse unposed images.
\newblock In \emph{ICLR}, 2025.

\bibitem[Ye et~al.(2026)Ye, Chen, Xu, Barath, and Pollefeys]{ye2026yonosplat}
Botao Ye, Boqi Chen, Haofei Xu, Daniel Barath, and Marc Pollefeys.
\newblock {YoNoSplat}: You only need one model for feedforward {3D} gaussian
  splatting.
\newblock In \emph{ICLR}, 2026.

\bibitem[Yeshwanth et~al.(2023)Yeshwanth, Liu, Nie{\ss}ner, and
  Dai]{yeshwanth2023scannetpp}
Chandan Yeshwanth, Yueh-Cheng Liu, Matthias Nie{\ss}ner, and Angela Dai.
\newblock {ScanNet++}: A high-fidelity dataset of {3D} indoor scenes.
\newblock In \emph{ICCV}, 2023.

\bibitem[Zhang et~al.(2024)Zhang, Bi, Tan, Xiangli, Zhao, Sunkavalli, and
  Xu]{zhang2024gslrm}
Kai Zhang, Sai Bi, Hao Tan, Yuanbo Xiangli, Nanxuan Zhao, Kalyan Sunkavalli,
  and Zexiang Xu.
\newblock {GS-LRM}: Large reconstruction model for {3D} gaussian splatting.
\newblock In \emph{ECCV}, 2024.

\bibitem[Zhang et~al.(2018)Zhang, Isola, Efros, Shechtman, and
  Wang]{zhang2018lpips}
Richard Zhang, Phillip Isola, Alexei~A. Efros, Eli Shechtman, and Oliver Wang.
\newblock The unreasonable effectiveness of deep features as a perceptual
  metric.
\newblock In \emph{CVPR}, 2018.

\bibitem[Zhang et~al.(2025)Zhang, Wang, Xu, Xue, Rupprecht, Zhou, Shen, and
  Wetzstein]{zhang2025flare}
Shangzhan Zhang, Jianyuan Wang, Yinghao Xu, Nan Xue, Christian Rupprecht,
  Xiaowei Zhou, Yujun Shen, and Gordon Wetzstein.
\newblock {FLARE}: Feed-forward geometry, appearance and camera estimation from
  uncalibrated sparse views.
\newblock In \emph{CVPR}, 2025.

\bibitem[Zhao et~al.(2026)Zhao, Tan, Wang, Bi, Zhang, Sunkavalli, Tulsiani, and
  Jiang]{zhao2026erayzer}
Qitao Zhao, Hao Tan, Qianqian Wang, Sai Bi, Kai Zhang, Kalyan Sunkavalli,
  Shubham Tulsiani, and Hanwen Jiang.
\newblock {E-RayZer}: Self-supervised {3D} reconstruction as spatial visual
  pre-training.
\newblock In \emph{CVPR}, 2026.

\end{thebibliography}
\bibliographystyle{iclr2027_conference}

\clearpage
\setlength{\textfloatsep}{5pt plus 2pt minus 2pt}
\setlength{\floatsep}{5pt plus 2pt minus 2pt}
\setlength{\intextsep}{5pt plus 2pt minus 2pt}
\setlength{\abovecaptionskip}{5pt}
\appendix
\setlength{\parskip}{7pt}
\section{Architecture Details}
\label{app:pipeline_details}

We detail the depth head, Gaussian head, and camera refiner in execution
order, using the notation of Section~\ref{sec:method}. The Gaussian head
comprises feature adaptation and Gaussian decoding.

\subsection{Depth Head}
\label{app:depth_head}

The depth head inherits the pretrained weights of the corresponding
backbone's depth head and is fine tuned while the backbone remains frozen.
From the backbone features, it predicts depth maps $D$ for graph
construction and Gaussian center placement, together with dense features
that condition the Gaussian decoder.
For $\pi^3$, projected decoder features are combined with the native point
head outputs to provide 32 channels for Gaussian decoding. These features
also predict a log-depth residual that adjusts the native depth prediction
to obtain $D$.

\subsection{Reprojection Graph and Feature Adaptation}
\label{app:rg_attention}

\paragraph{Patch graph.}
On the backbone token grid with patch stride 14, we unproject a
$7\!\times\!7$ grid of samples per patch using $D$ and reproject them
into the other source views. We discard projections outside the image or
with relative depth error above $10\%$, and reject invalid or inconsistent
normals estimated from depth (negative cosine similarity). Each remaining sample
votes for the patch containing its projection. We retain up to 48 neighbors
with the most votes, requiring at least five votes per neighbor. Depth and
cameras are detached during graph construction.

\paragraph{Feature adaptation.}
Following DA3's DPT decoding design, we adapt four intermediate feature
levels from each backbone. We extract features from layers 19, 27, 33,
and 39 of DA3-G and layers 11, 15, 19, and 23 of DA3-L. For VGGT, we
use aggregation stages 4, 11, 17, and 23. For $\pi^3$, we concatenate
each local block output at indices 8, 16, 26, and 34 with the following
global block output. All indices start from 0. For DA3-L, VGGT, and $\pi^3$,
separate linear projections map each feature level from 2048 to 3072
dimensions to match the Gaussian head initialized from our DA3-G model.
At each patch, the four
features are separately projected to 512 dimensions, concatenated, and
fused by an MLP into a token of dimension 1024. We apply 2 pairs of graph attention and frame attention, implemented as Transformer convolution
and standard Transformer blocks, respectively, with 8 attention heads.
Finally, each original feature is concatenated with the updated token and
linearly projected back to 3072 dimensions for Gaussian decoding.

\subsection{Gaussian Decoder}
\label{app:gaussian_decoder}

\paragraph{Feature fusion and prediction.}
The DPT decoder produces dense features with 128 channels. An RGB encoder
with 3 convolutional layers and GELU activations produces image features
of the same dimension, which are added to the DPT output. We concatenate
the resulting features with detached depth features with 32 channels from
the depth head described in Section~\ref{app:depth_head}. Two convolutional layers
separated by ReLU map the fused features from 160 channels through 32 hidden
channels to the Gaussian parameters.

\paragraph{Gaussian parameters.}
A scaled tanh bounds the log-depth residual, and no offset is predicted in
the image plane. The scale outputs are mapped to positive values and scaled
by the pixel footprint and corrected depth. Quaternions are normalized and
converted to scene coordinates. Color and opacity use SH degrees 1 and 2
during rendering, respectively, with sigmoid activation for opacity.

\subsection{Render-Aware Camera Refiner}
\label{app:camera_refiner_details}

\paragraph{Image features.}
We extract features from the stem and first 2 residual stages of the frozen
ResNet-18~\citep{he2016resnet}, yielding 64, 64, and 128 channels at strides
2, 4, and 8. Source images and their renders share the same encoder.

\paragraph{Feedback token construction.}
At each sampled location, $\operatorname{Enc}$ projects appearance,
ray geometry, and 2D sinusoidal positional encodings to 64 dimensions
and sums the results. Ray geometry consists of the camera center,
unit ray direction, and their cross product. The binary validity flag
is separately projected to 64 dimensions and added to this sum.

Invalid sample vectors are zeroed, and each vector is concatenated
with its validity flag. The 49 resulting vectors are flattened in
the source patch's sampling order and passed through a two-layer MLP
with GELU and input/output layer normalization, producing a
256-dimensional token. Evidence tokens receive an additional
layer normalization.

Source patch queries reuse the RGB, feature, ray, and position
projections and the MLP. They use source appearance without residuals
and skip the validity projection. All concatenated validity flags
are set to one.

\paragraph{Camera prediction and updates.}
The refiner first combines rendering feedback with source patch queries
to produce patch feedback tokens. Each patch query first attends to its
corresponding evidence tokens. Self-attention then combines the updated
queries within each source view. We perform these two steps twice,
using 256-dimensional tokens and 8 attention heads.

Camera tokens then summarize the patch feedback within each view and
exchange information across views. Each token is initialized by adding
a shared learned embedding to an MLP encoding of the current camera.
The MLP maps a 9-dimensional vector comprising the camera center,
camera-to-world rotation quaternion, and vertical and horizontal fields
of view to 256 dimensions using two linear layers and GELU.
Each camera token reads its view's patch feedback tokens through two
cross-attention blocks. A single global self-attention block then
updates the camera tokens across views.

The camera decoder predicts per-view extrinsic residuals and a shared
intrinsic residual from these camera tokens. The extrinsic head operates
on each token, while the intrinsic head uses the mean token combined
with an encoding of the initial log focal lengths and image-normalized
principal point. Each extrinsic residual defines a rotation and
translation update applied by left multiplication to the current
world-to-camera transform. The rotation angle is bounded by $10^{\circ}$
and the translation magnitude by $10\%$ of the median pairwise camera
baseline. Intrinsic updates are bounded by $0.15$ in log focal length
and $4\%$ of the corresponding image dimension for principal point
coordinates.

\setlength{\parskip}{9pt}
\section{Training Details}
\label{app:implementation_details}

\subsection{Backbone and Camera Settings}
\label{app:camera_routing}

During Gaussian head and depth head training, the backbone takes only
source images as input. We estimate a Sim(3) transformation from corresponding GT
and predicted source poses and apply it to both GT source and target
poses, placing them in the coordinate system and scale of the backbone
predictions.

When training with GT source poses, the aligned source poses are used
for graph construction and Gaussian reconstruction, and the aligned
target poses are used for rendering supervision. Source and target
views share intrinsics derived from the GT source intrinsics.

In the unposed setting, reconstruction uses predicted source poses,
and target poses are initialized from the aligned GT poses.
Both source and target views use shared intrinsics derived from
the predicted source intrinsics.

With predicted source cameras, the aligned GT target poses may not
precisely match the reconstructed scene. To reduce the effect of this
mismatch on reconstruction learning, we apply matching-based target
pose alignment (MatchBA) before computing the rendering loss.
We use MatchBA instead of EPA during training because it does not
require iterative backpropagation through the renderer.

MatchBA refines each target pose through two iterations of rendering,
matching, and pose estimation. At each iteration, we render RGB and
depth at the current pose and match the rendered image to the target
image using XFeat~\citep{potje2024xfeat}. Rendered depth lifts the matched
rendering pixels into 3D points, establishing 3D--2D correspondences
with the target image. PnP with RANSAC estimates the updated pose,
followed by reprojection refinement on inlier matches.
The Gaussian scene and camera intrinsics remain fixed during alignment.
The refined target poses are detached before computing the rendering loss.

\subsection{Depth and Gaussian Head Training}
\label{app:reconstruction_training}

We train the depth and Gaussian heads on DL3DV with the backbone frozen.
For DA3-G, training uses 16 A800 GPUs and comprises 70K iterations at
$448\!\times\!256$ followed by 30K iterations at $960\!\times\!540$.
Batch sizes are 8/4/2 for 8/16/32 source views at low resolution and 2/1
for 8/16 source views at high resolution. Each example contains 8 target
views for rendering supervision. For VGGT and $\pi^3$, we initialize the
Gaussian head from our DA3-G model and the depth head from the corresponding
backbone. We fine tune both heads for 50K iterations while keeping the
selected backbone frozen.

The rendering loss combines MSE and LPIPS with weights of 1 and 0.02.
The base depth weight is $\lambda_d=10^{-4}$, and the regularization
weights are $\lambda_{\delta}=5\!\times\!10^{-4}$ and
$\lambda_{\alpha}=10^{-3}$. The Huber thresholds are $\beta=0.03$ for
log-depth supervision and 0.1 for Gaussian log-depth residual regularization
$\mathcal R_{\delta}$. The opacity regularizer $\mathcal R_{\alpha}$
penalizes the mean opacity evaluated along random viewing directions.
At high resolution, MSE is computed over the full image, while
LPIPS uses corresponding random crops of $448\!\times\!448$ pixels.

We use AdamW with a peak learning rate of $10^{-4}$,
$(\beta_1,\beta_2)=(0.9,0.95)$, weight decay 0.01, and bfloat16 activations. The gradient norm is clipped at 10.

\subsection{Camera Refiner Training}
\label{app:camera_training}

We freeze the reconstruction model and train the camera refiner for 20K
iterations per stage. The camera refiner is first trained with DA3-G at
480p using 8, 16, or 32 source views. Its weights initialize the refiners
for VGGT and $\pi^3$, as well as the DA3-G refiner at 960p. Training at 960p uses 8 or
16 source views.

\paragraph{Training cameras.}
We construct training cameras by perturbing aligned GT cameras with errors
derived from backbone predictions. For all source camera pairs, we compare
relative rotations and scale-normalized baselines between the predicted
and aligned GT cameras. We first fit rotation perturbations for each view, then camera center
perturbations after accounting for the fitted rotations. Both fits use
least squares with equal weights for all pairs and constrain the
perturbations to sum to zero across views. These perturbations
and the shared intrinsic discrepancy are applied to the aligned GT cameras
to obtain the training inputs. The refiner uses rendering feedback under
these cameras and is supervised against the aligned GT cameras.

\paragraph{Optimization.}
The refiner is trained with camera supervision only, using aligned GT
cameras as targets. In the objective of Section~\ref{sec:training},
the pose loss combines the geodesic angle between refined and GT rotations
with a Huber penalty on camera center errors, weighted by 2 and 1, respectively.
Camera center errors are normalized by the median pairwise baseline of the
aligned GT source and target cameras, with a Huber threshold of 0.005.
The intrinsics loss has weight $\lambda_K=0.25$ and applies Huber penalties
to errors in log focal lengths and principal point coordinates normalized by
image dimensions.

We use AdamW with cosine learning-rate decay. The peak learning rate
is $2\!\times\!10^{-4}$ for initial training with DA3-G and
$5\!\times\!10^{-5}$ for adaptation to other backbones or 960p,
with a $5\%$ warmup during adaptation. Other AdamW settings follow
Section~\ref{app:reconstruction_training}. Activations use bfloat16;
camera geometry and losses use float32.

\setlength{\parskip}{6pt}
\section{Evaluation Details}
\label{app:evaluation_protocols}

\subsection{Official Models and Evaluation Settings}

Table~\ref{tab:app_checkpoint_ranges} summarizes the evaluated baselines and additional related methods.

\begingroup
\setlength{\LTpre}{0pt}
\setlength{\LTpost}{3pt}
\footnotesize
\makeatletter
\let\HiFiLTmakecaption\LT@makecaption
\long\def\LT@makecaption#1#2#3{%
  \HiFiLTmakecaption{#1}{\normalsize #2}{\normalsize #3}}
\makeatother
\hypersetup{hidelinks}
\setlength{\tabcolsep}{4pt}
\renewcommand{\arraystretch}{1.00}
\setlength{\LTcapwidth}{\linewidth}
\begin{longtable}{@{\extracolsep{\fill}}llc@{}}
\caption{Baseline releases and configurations. Slashes in the last column separate checkpoints.}\label{tab:app_checkpoint_ranges}\\
\toprule
Method & Reported resolution & Training source views \\
\midrule
\endfirsthead
\toprule
Method & Reported resolution & Training source views \\
\midrule
\endhead
\bottomrule
\endfoot
\multicolumn{3}{@{}l}{\textit{Evaluated baselines}}\\
3DGS~\citep{kerbl2023gaussians} & Variable & Variable \\
DepthSplat~\citep{xu2025depthsplat} & $448\times256$ & 2--6 \\
Long-LRM~\citep{ziwen2024longlrm} & $960\times540$ & 32 \\
AnySplat~\citep{jiang2025anysplat} & 448 (long side) & 2--24 \\
iLRM-wide~\citep{kang2026ilrm} & $960\times540$ & 16 / 32 \\
ReSplat~\citep{xu2025resplat} & $448\times256$ & 8 / 16 / 32 \\
 & $960\times512$ & 8 \\
 & $960\times540$ & 16 \\
DA3 GS head~\citep{lin2025da3} & Multi-resolution & Not specified \\
MVP~\citep{kang2025mvp} & $960\times540$ & 16, 32, 64, 128 \\
IDESplat~\citep{long2026idesplat} & $448\times256$ & 2--6 \\
tttLRM~\citep{wang2026tttlrm} & $960\times536$ & 16--64 \\
LagerNVS~\citep{szymanowicz2026lagernvs} & 512 (long side) & 1--10 \\
2Xplat~\citep{jeong2026twoxplat} & $960\times540$ & 16, 32 \\
TokenGS~\citep{ren2026tokengs} & $448\times256$ & 2 / 4 / 6 \\
AdaptSplat~\citep{xing2026adaptsplat} & $960\times540$ & 16--128 \\
\midrule
\multicolumn{3}{@{}l}{\textit{Additional related methods}}\\
NoPoSplat~\citep{ye2025noposplat} & $256\times256$; $512\times512$ & 2 / 3 \\
YoNoSplat~\citep{ye2026yonosplat} & $224\times224$ & 2--32 \\
Selfi~\citep{deng2026selfi} & $518\times294$ & 6 \\
E-RayZer~\citep{zhao2026erayzer} & $256\times256$ & 5 \\
\end{longtable}
\endgroup

ReSplat$_{\mathrm{re}}$ uses 4 recurrent updates at 448p and
4/2/2 updates for 8/16/32 views at 960p. ReSplat releases five separate checkpoints across these settings.
For 2Xplat, we use the original high-resolution checkpoint and retain its use
of both source and target RGB images for camera estimation. The appearance
head predicts Gaussians from source images conditioned on the resulting
source camera estimates.

\subsection{Evaluation Protocol}
\label{app:unposed_evaluation}

\paragraph{Image preprocessing.}
For evaluation at $448\times256$, images are resized to $480\times270$
and center-cropped to $448\times256$. ScanNet++ images are undistorted,
cropped to the valid region, and resized to $1024\times768$, then
resized and center-cropped to $960\times540$.

For \method{}, images are resized to $448\times252$ or $952\times532$
for inference and rendering, ensuring dimensions divisible by 14.
Rendered RGB images are resized back to the respective evaluation
resolutions of $448\times256$ or $960\times540$ using bicubic
interpolation. Camera intrinsics are adjusted for all input resizing
and cropping.

\paragraph{Pose AUC.}
Following the DA3 implementation~\citep{lin2025da3}, we compute angular
errors in relative rotation and translation direction against GT poses
for all source camera pairs, accounting for sign ambiguity in
translation direction. Each pair's pose error is the larger of the
two errors. For each threshold
$\tau\in\{3^\circ,5^\circ,15^\circ\}$, we bin these errors over
$[0,\tau]$ at $1^\circ$ intervals and normalize the counts by the
total number of pairs in the scene. AUC is the mean of the cumulative
bin values, and the reported scores are averaged over scenes.

\paragraph{Evaluation-time pose alignment.}
For unposed evaluation, we apply EPA to all methods except LagerNVS,
optimizing target camera rotations and translations while keeping
the reconstructed scene and camera intrinsics fixed. EPA minimizes
the MSE between rendered and target RGB images using Adam for
100 iterations with a learning rate of $10^{-4}$. This evaluation
procedure is separate from our learned camera  refinement.

For \method{}, target poses are initialized by transforming GT target
cameras into the reconstruction coordinate system using a Sim(3)
fitted between GT and initially predicted source cameras.
We evaluate the final target poses and perform alignment separately
for each reconstructed scene, including before and after camera refinement in Table~\ref{tab:camera_refiner_16v} and Table~\ref{tab:backbone_camera_refine_compact}.

\FloatBarrier
\section{Additional Quantitative Results}
\label{app:additional_results}

\subsection{Full Results across Backbones}

Table~\ref{tab:backbone_camera_refine_compact} reports the full reconstruction
and camera refinement results across backbones with 8, 16, and 32 input views.

\begin{table}[!htbp]
  \centering
  \caption{Reconstruction and camera refinement across backbones on DL3DV at
  $480\!\times\!270$. NVS reports PSNR$\uparrow$/LPIPS$\downarrow$;
  Pose reports AUC@3/5/15$\uparrow$.}
  \label{tab:backbone_camera_refine_compact}
  \setlength{\tabcolsep}{1.8pt}
  \renewcommand{\arraystretch}{1.16}
  \resizebox{\linewidth}{!}{%
  \begin{tabular}{@{}llccc@{\hspace{4pt}}ccc@{\hspace{4pt}}ccc@{}}
    \toprule
    \multirow{2}{*}{Source cameras} & \multirow{2}{*}{Metric}
      & \multicolumn{3}{c}{HiFiNVS (VGGT)}
      & \multicolumn{3}{c}{HiFiNVS ($\pi^3$)}
      & \multicolumn{3}{c}{HiFiNVS (DA3)} \\
    \cmidrule(lr){3-5}\cmidrule(lr){6-8}\cmidrule(l){9-11}
      & & 8V & 16V & 32V & 8V & 16V & 32V & 8V & 16V & 32V \\
    \midrule
    Posed (GT) & NVS
      & 26.256/0.131 & 26.669/0.127 & 27.127/0.118
      & 26.265/0.135 & 26.902/0.126 & 27.327/0.117
      & 27.013/0.120 & 27.550/0.115 & 28.101/0.105 \\
    \midrule
    \multirow{2}{*}{Backbone} & NVS
      & 24.445/0.177 & 24.090/0.192 & 24.029/0.196
      & 25.528/0.155 & 26.055/0.147 & 26.217/0.144
      & 26.300/0.135 & 26.401/0.139 & 26.304/0.145 \\
      & Pose
      & 0.61/0.74/0.91 & 0.55/0.70/0.90 & 0.52/0.67/0.88
      & 0.80/0.87/0.96 & 0.80/0.87/0.95 & 0.81/0.87/0.95
      & 0.72/0.80/0.93 & 0.59/0.70/0.89 & 0.56/0.68/0.88 \\
    \midrule
    \rowcolor{gray!10}
      & NVS
      & 25.888/0.142 & 25.914/0.148 & 26.000/0.146
      & 25.985/0.145 & 26.702/0.133 & 26.967/0.127
      & 26.964/0.123 & 27.299/0.122 & 27.603/0.117 \\
    \rowcolor{gray!10}
    \multirow{-2}{*}{Refined} & Pose
      & 0.68/0.79/0.93 & 0.60/0.73/0.91 & 0.56/0.69/0.89
      & 0.90/0.94/0.98 & 0.89/0.93/0.98 & 0.88/0.92/0.97
      & 0.75/0.82/0.94 & 0.63/0.72/0.90 & 0.60/0.71/0.89 \\
    \bottomrule
  \end{tabular}
  }
\end{table}

\FloatBarrier
\subsection{Additional Unposed NVS Results}
\label{app:refinement_benchmarks}

Table~\ref{tab:app_refinement_benchmarks} supplements
Tables~\ref{tab:high_resolution_nvs} and~\ref{tab:dl3dv_448_nvs}
with results before camera refinement.
Camera refinement substantially improves NVS quality on DL3DV, while
also yielding consistent gains on Tanks \& Temples and ScanNet++ in
cross-dataset evaluation.

\par\medskip
\noindent\begin{minipage}{\linewidth}
  \centering
  \captionof{table}{Unposed NVS before and after source-camera refinement
  (PSNR$\uparrow$/SSIM$\uparrow$/LPIPS$\downarrow$).}
  \label{tab:app_refinement_benchmarks}
  \par\smallskip
  \begingroup
  \setlength{\tabcolsep}{3.5pt}
  \renewcommand{\arraystretch}{1.18}
  \resizebox{\linewidth}{!}{%
  \begin{tabular}{@{}lccc@{\hspace{10pt}}ccc@{}}
    \toprule
    \multicolumn{7}{c}{$960\times540$, unposed NVS} \\
    \midrule
    \multirow{2}{*}{Method}
      & \multicolumn{3}{c}{DL3DV}
      & \multicolumn{3}{c}{ScanNet++} \\
    \cmidrule(lr){2-4}\cmidrule(l){5-7}
      & 8V & 16V & 32V & 8V & 16V & 32V \\
    \midrule
    2Xplat
      & 25.18/0.830/0.194 & 25.89/0.840/0.186 & 26.60/0.861/0.175
      & 24.50/0.839/0.223 & 26.95/0.884/0.189 & 27.11/0.888/0.182 \\
    Ours$_{\mathrm{DA3}}$-Before
      & 26.78/0.854/0.170 & 26.79/0.845/0.176 & 26.29/0.832/0.191
      & 25.17/0.864/0.201 & 26.05/0.875/0.194 & 25.44/0.851/0.209 \\
    Ours$_{\mathrm{DA3}}$
      & 28.17/0.891/0.141 & 28.50/0.890/0.140 & 28.58/0.895/0.138
      & 26.54/0.896/0.180 & 27.76/0.909/0.170 & 28.16/0.908/0.165 \\
    \midrule
    \multicolumn{7}{c}{$448\times256$, unposed NVS} \\
    \midrule
    \multirow{2}{*}{Method}
      & \multicolumn{3}{c}{DL3DV}
      & \multicolumn{3}{c}{Tanks \& Temples} \\
    \cmidrule(lr){2-4}\cmidrule(l){5-7}
      & 8V & 16V & 32V & 8V & 16V & 32V \\
    \midrule
    Ours$_{\mathrm{DA3}}$-Before
      & 26.11/0.853/0.135 & 26.12/0.846/0.139 & 26.11/0.847/0.142
      & 19.25/0.667/0.272 & 18.84/0.655/0.293 & 19.53/0.657/0.296 \\
    Ours$_{\mathrm{DA3}}$
      & 26.85/0.874/0.121 & 27.17/0.875/0.119 & 27.48/0.887/0.113
      & 19.31/0.671/0.269 & 18.89/0.664/0.288 & 19.91/0.689/0.273 \\
    \bottomrule
  \end{tabular}%
  }
  \endgroup
\end{minipage}

\FloatBarrier
\subsection{Additional Metrics for Camera Refiner Transfer}
\label{app:cross_method_metrics}

Table~\ref{tab:app_cross_method_metrics} supplements
Table~\ref{tab:cross_decoder_refinement} with SSIM and LPIPS from the same
DL3DV evaluation. All three metrics improve after camera refinement for
each evaluated method.

\par\medskip
\noindent\begin{minipage}{\linewidth}
  \centering
  \captionof{table}{Camera refiner transfer on DL3DV at $960\!\times\!540$ with 16 views.}
  \label{tab:app_cross_method_metrics}
  \small
  \setlength{\tabcolsep}{6pt}
  \begin{tabular}{@{}lrrrrrr@{}}
    \toprule
    & \multicolumn{3}{c}{Before} & \multicolumn{3}{c}{After} \\
    \cmidrule(lr){2-4}\cmidrule(l){5-7}
    Method & PSNR$\uparrow$ & SSIM$\uparrow$ & LPIPS$\downarrow$
           & PSNR$\uparrow$ & SSIM$\uparrow$ & LPIPS$\downarrow$ \\
    \midrule
    Ours$_{\mathrm{DA3}}$ & 26.79 & 0.845 & 0.176 & 28.50 & 0.890 & 0.140 \\
    MVP & 26.18 & 0.844 & 0.186 & 27.17 & 0.874 & 0.161 \\
    AdaptSplat & 26.84 & 0.846 & 0.175 & 28.12 & 0.878 & 0.149 \\
    ReSplat$_{\mathrm{re}}$ & 25.96 & 0.832 & 0.236 & 27.07 & 0.866 & 0.207 \\
    tttLRM & 26.76 & 0.859 & 0.186 & 27.31 & 0.880 & 0.173 \\
    \bottomrule
  \end{tabular}
\end{minipage}

\raggedbottom
\section{Qualitative Results}
\label{app:qualitative_results}

Additional qualitative results are provided in the demo video.

\subsection{Full Image NVS Comparisons}
\label{app:full_image_nvs}

\noindent\begin{minipage}{\linewidth}
\phantomsection\label{anchor:app_full_nvs_960p}%
\begingroup
\raggedright
\noindent\begin{minipage}{\linewidth}
{\small (a) DL3DV, 8 Input Views}\par\vspace{2pt}
\setlength{\tabcolsep}{0pt}
\begin{tabular}{@{}c@{\hspace{0.008\linewidth}}c@{\hspace{0.008\linewidth}}c@{}}
\includegraphics[width=0.328\linewidth]{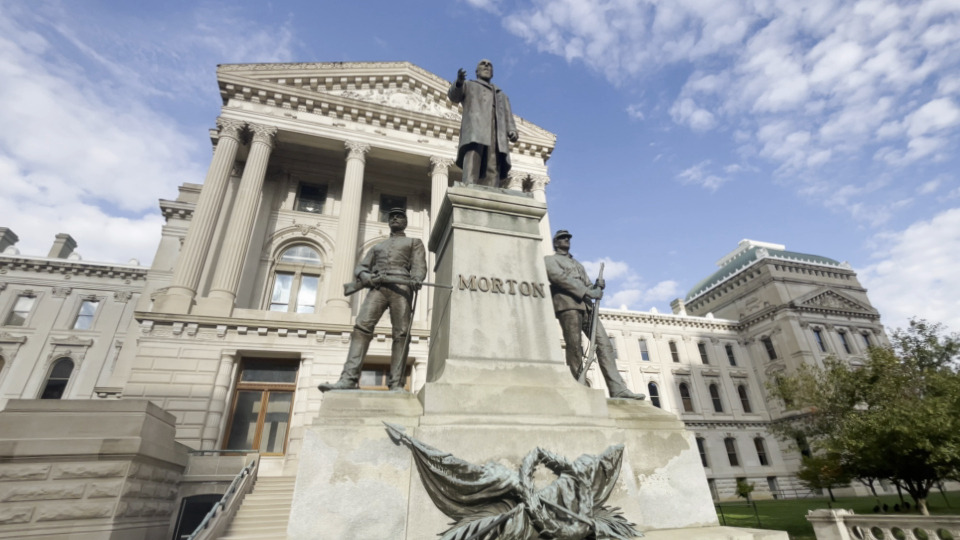} & \includegraphics[width=0.328\linewidth]{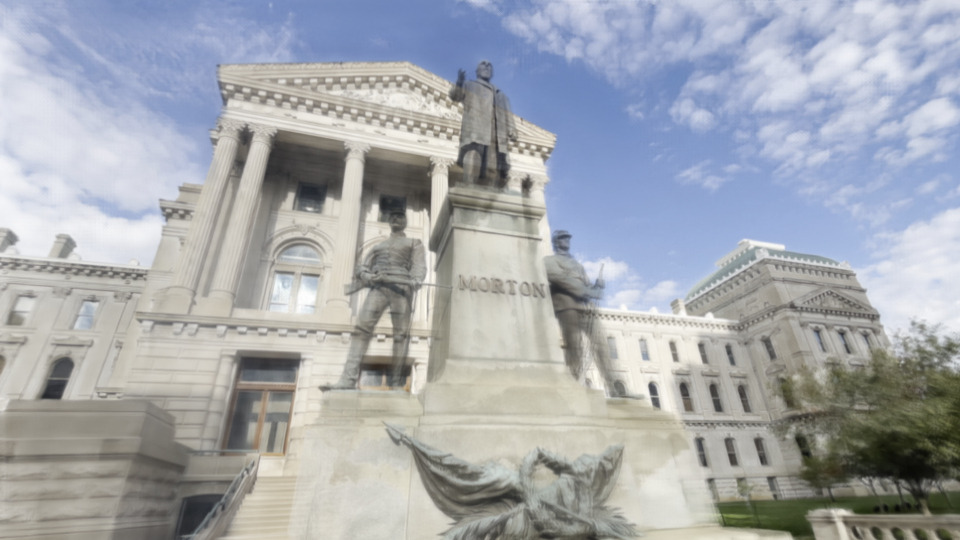} & \includegraphics[width=0.328\linewidth]{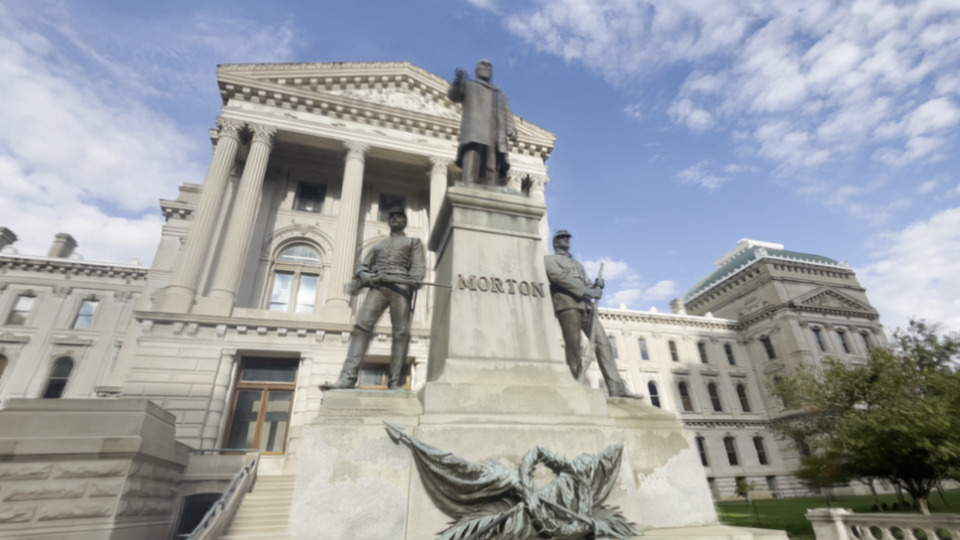} \\[1pt]
{\fontsize{7}{8}\selectfont GT} & {\fontsize{7}{8}\selectfont AdaptSplat, Posed} & {\fontsize{7}{8}\selectfont MVP, Posed} \\
\end{tabular}
\end{minipage}
\par\smallskip
\noindent\begin{minipage}{\linewidth}
\begin{tabular}{@{}c@{\hspace{0.008\linewidth}}c@{\hspace{0.008\linewidth}}c@{}}
\includegraphics[width=0.328\linewidth]{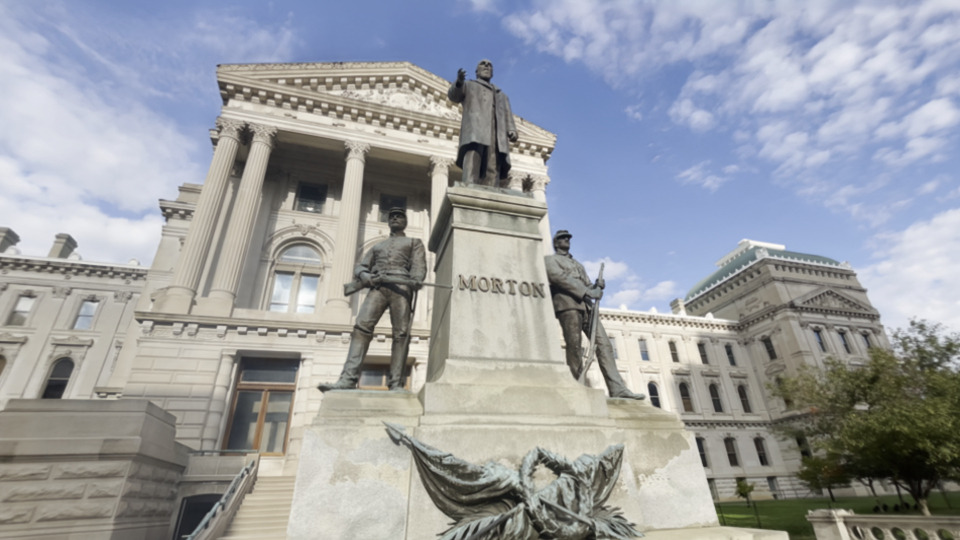} & \includegraphics[width=0.328\linewidth]{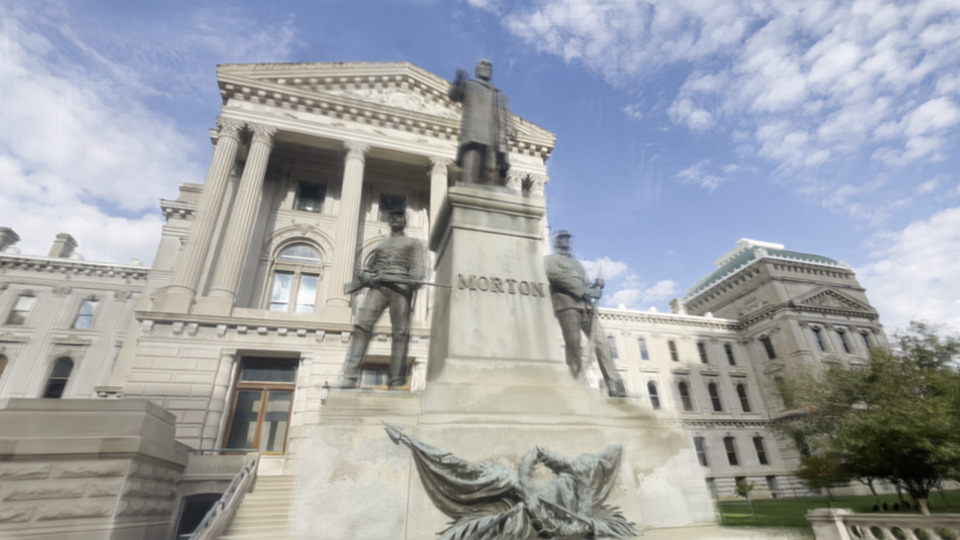} & \includegraphics[width=0.328\linewidth]{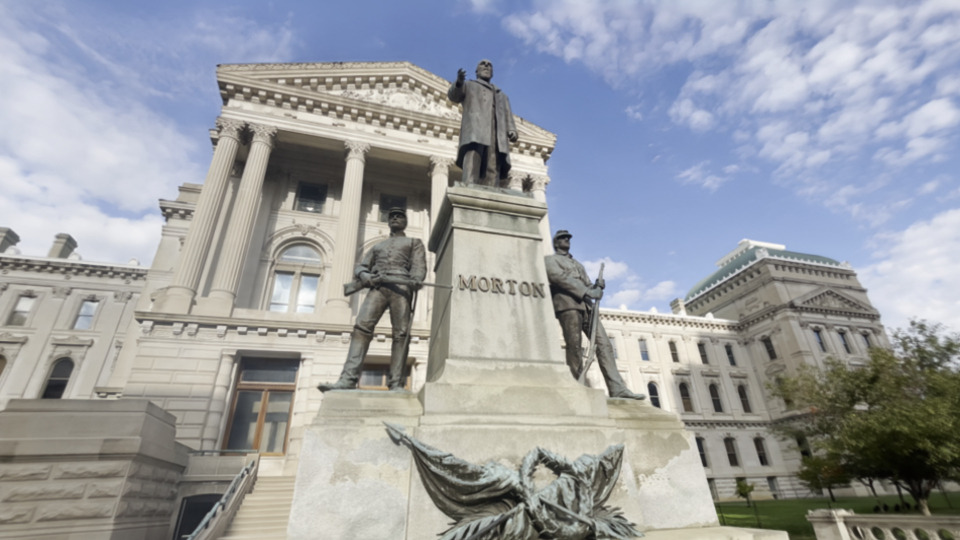} \\[1pt]
{\fontsize{7}{8}\selectfont Ours, Posed} & {\fontsize{7}{8}\selectfont 2Xplat, Unposed} & {\fontsize{7}{8}\selectfont Ours, Unposed, with Refined Camera} \\
\end{tabular}
\end{minipage}\par
\endgroup

\end{minipage}
\par\smallskip

\noindent\begin{minipage}{\linewidth}
\begingroup
\raggedright
\noindent\begin{minipage}{\linewidth}
{\small (b) ScanNet++, 16 Input Views}\par\vspace{2pt}
\setlength{\tabcolsep}{0pt}
\begin{tabular}{@{}c@{\hspace{0.008\linewidth}}c@{\hspace{0.008\linewidth}}c@{}}
\includegraphics[width=0.328\linewidth]{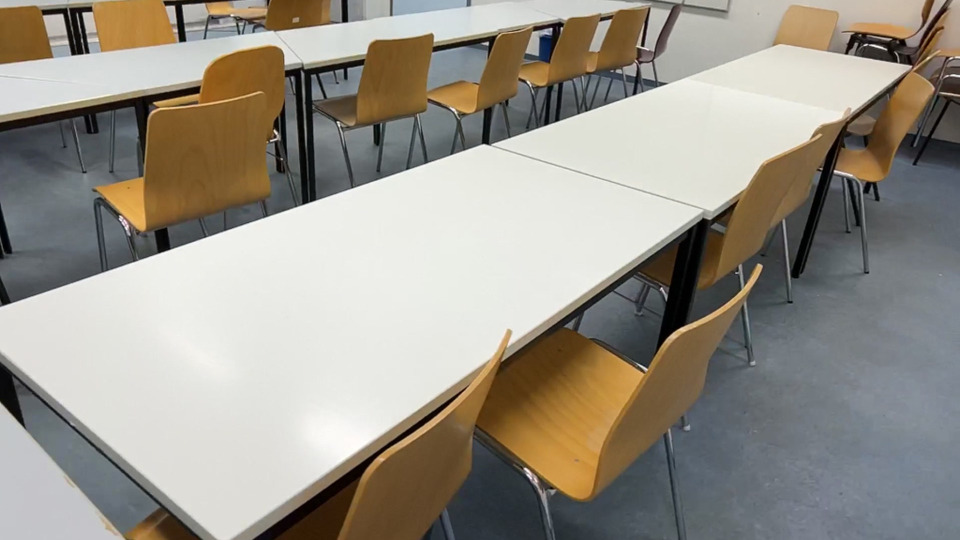} & \includegraphics[width=0.328\linewidth]{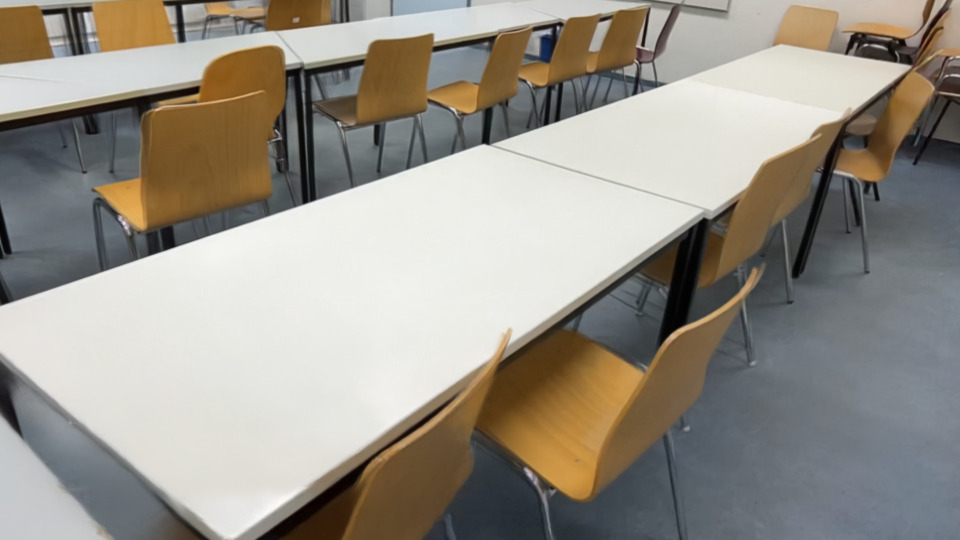} & \includegraphics[width=0.328\linewidth]{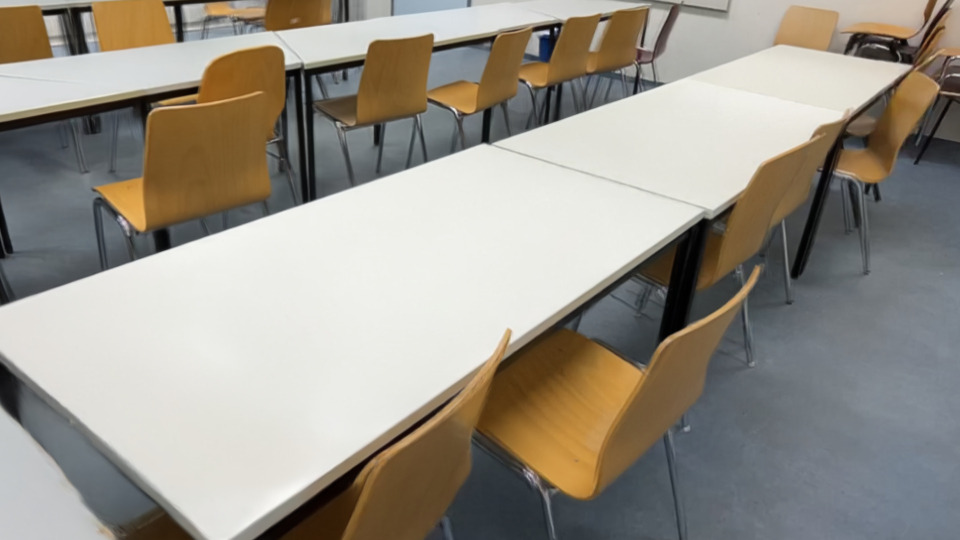} \\[1pt]
{\fontsize{7}{8}\selectfont GT} & {\fontsize{7}{8}\selectfont AdaptSplat, Posed} & {\fontsize{7}{8}\selectfont MVP, Posed} \\
\end{tabular}
\end{minipage}
\par\smallskip
\noindent\begin{minipage}{\linewidth}
\begin{tabular}{@{}c@{\hspace{0.008\linewidth}}c@{\hspace{0.008\linewidth}}c@{}}
\includegraphics[width=0.328\linewidth]{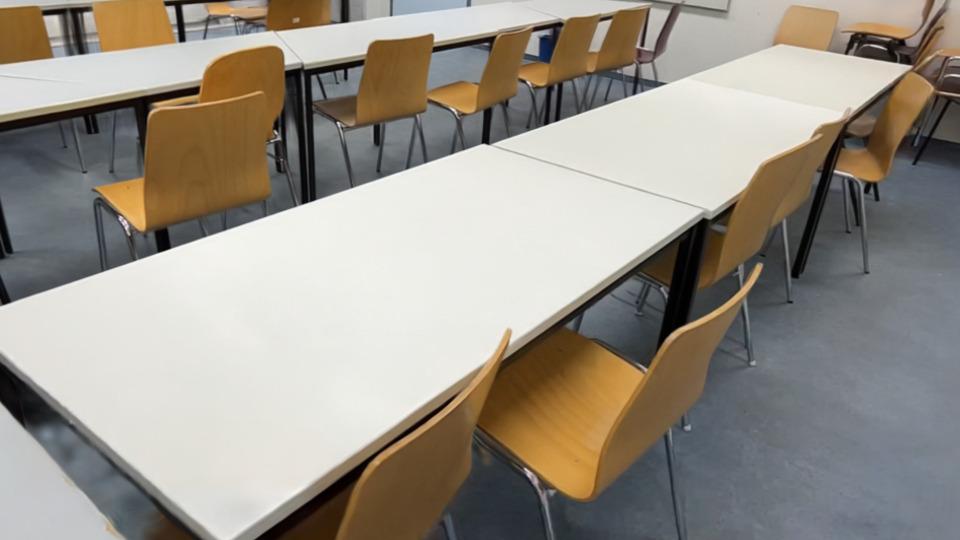} & \includegraphics[width=0.328\linewidth]{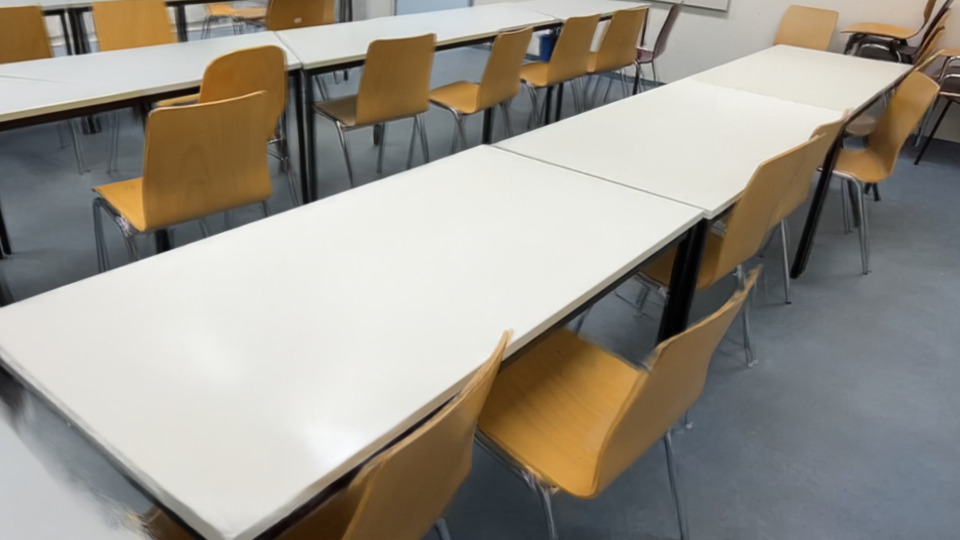} & \includegraphics[width=0.328\linewidth]{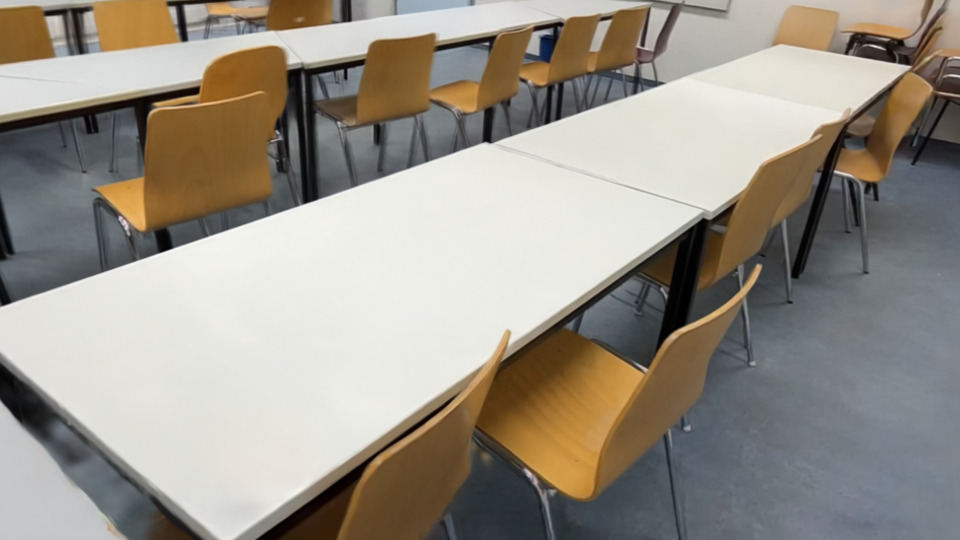} \\[1pt]
{\fontsize{7}{8}\selectfont Ours, Posed} & {\fontsize{7}{8}\selectfont 2Xplat, Unposed} & {\fontsize{7}{8}\selectfont Ours, Unposed, with Refined Camera} \\
\end{tabular}
\end{minipage}\par
\endgroup

\end{minipage}
\par\smallskip

\noindent\begin{minipage}{\linewidth}
\begingroup
\raggedright
\noindent\begin{minipage}{\linewidth}
{\small (c) DL3DV, 32 Input Views}\par\vspace{2pt}
\setlength{\tabcolsep}{0pt}
\begin{tabular}{@{}c@{\hspace{0.008\linewidth}}c@{\hspace{0.008\linewidth}}c@{}}
\includegraphics[width=0.328\linewidth]{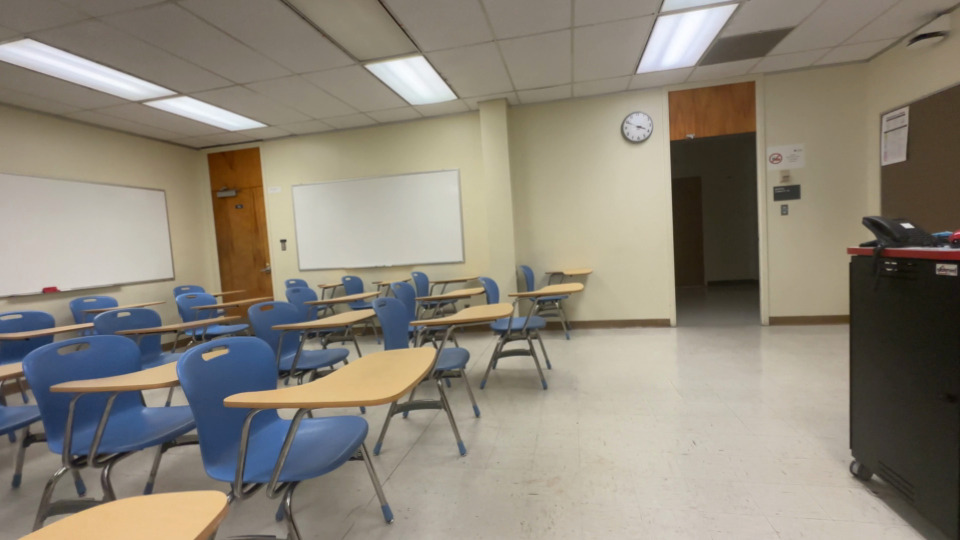} & \includegraphics[width=0.328\linewidth]{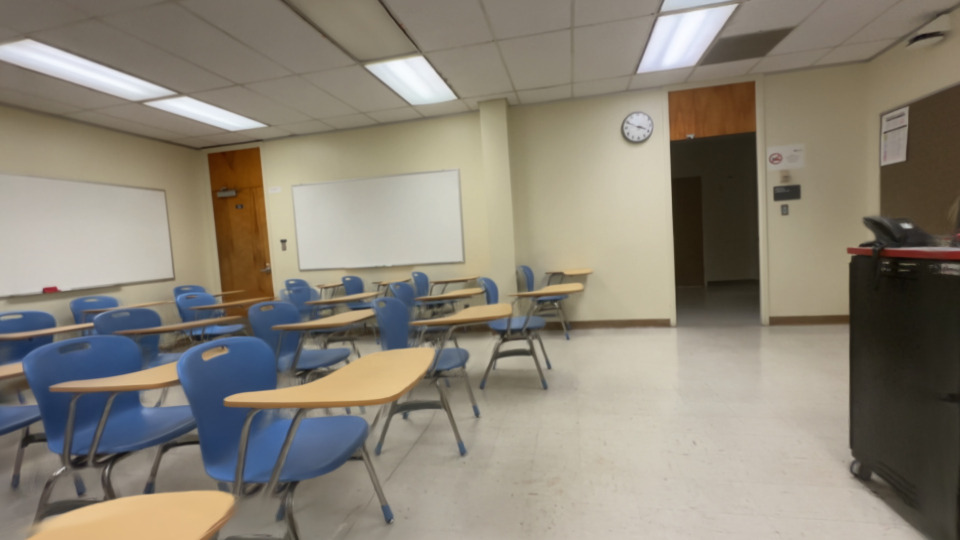} & \includegraphics[width=0.328\linewidth]{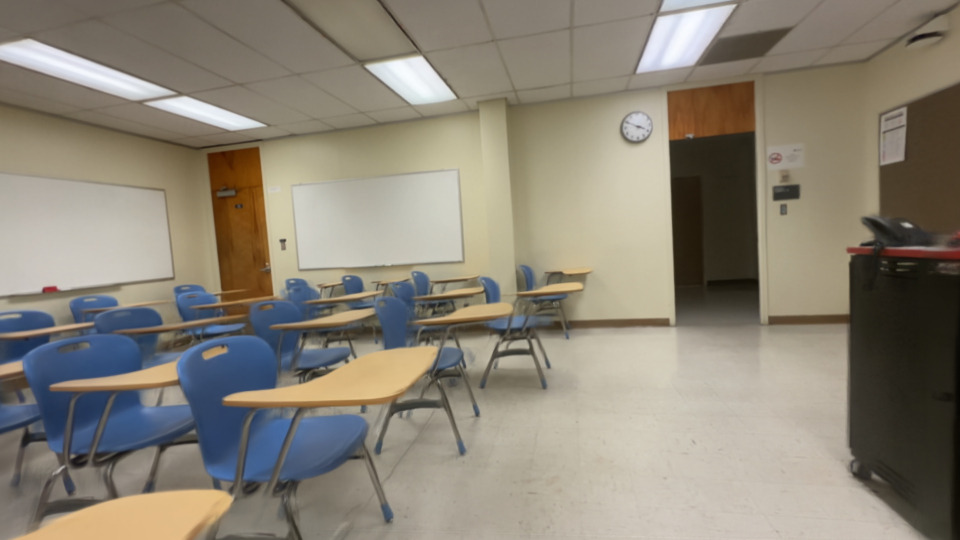} \\[1pt]
{\fontsize{7}{8}\selectfont GT} & {\fontsize{7}{8}\selectfont AdaptSplat, Posed} & {\fontsize{7}{8}\selectfont MVP, Posed} \\
\end{tabular}
\end{minipage}
\par\smallskip
\noindent\begin{minipage}{\linewidth}
\begin{tabular}{@{}c@{\hspace{0.008\linewidth}}c@{\hspace{0.008\linewidth}}c@{}}
\includegraphics[width=0.328\linewidth]{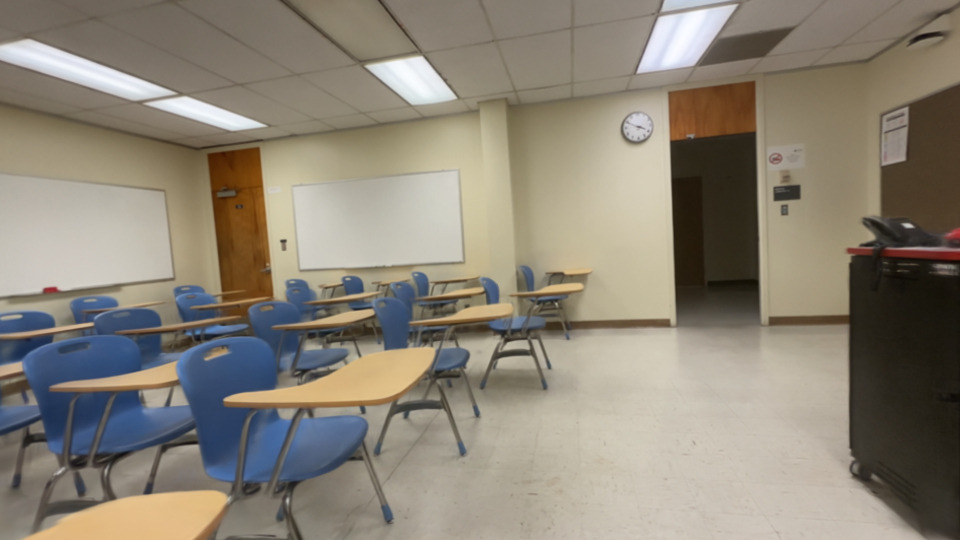} & \includegraphics[width=0.328\linewidth]{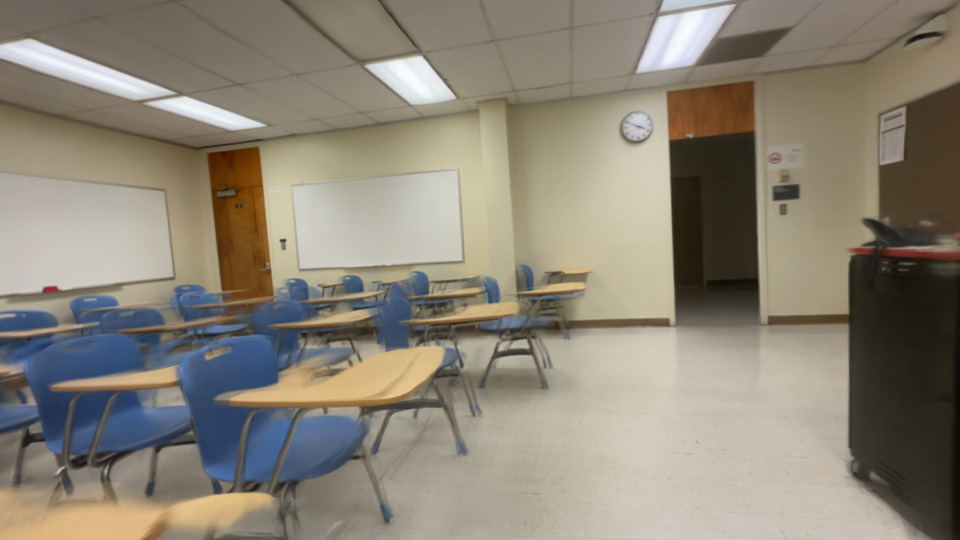} & \includegraphics[width=0.328\linewidth]{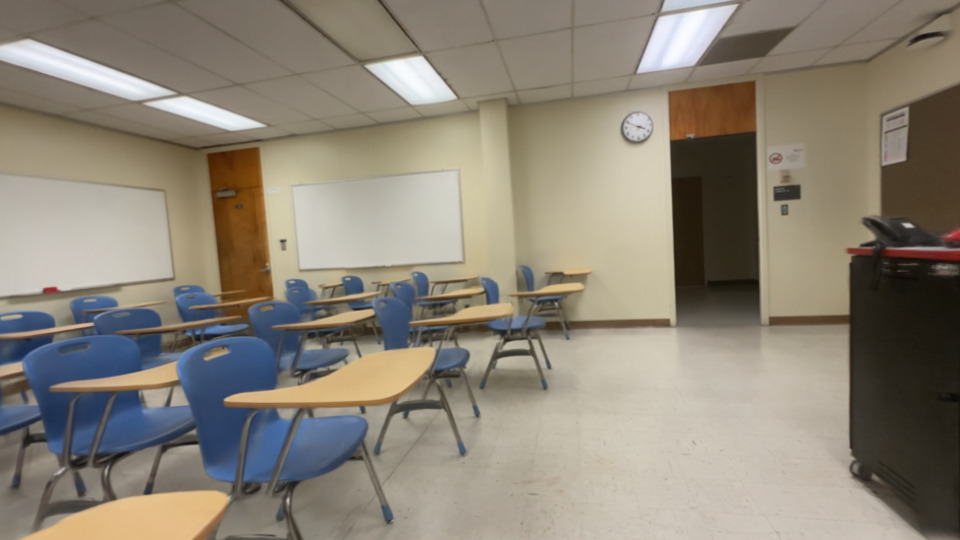} \\[1pt]
{\fontsize{7}{8}\selectfont Ours, Posed} & {\fontsize{7}{8}\selectfont 2Xplat, Unposed} & {\fontsize{7}{8}\selectfont Ours, Unposed, with Refined Camera} \\
\end{tabular}
  \captionof{figure}{Full images corresponding to the $960\!\times\!540$ qualitative
  examples in Figure~\ref{fig:qualitative_960p}.}
  \label{fig:app_full_nvs_960p}
\end{minipage}\par
\endgroup

\end{minipage}
\par\smallskip

\noindent\begin{minipage}{\linewidth}
\begingroup
\raggedright
\noindent\begin{minipage}{\linewidth}
{\small (a) DL3DV, 8 Input Views}\par\vspace{2pt}
\setlength{\tabcolsep}{0pt}
\begin{tabular}{@{}c@{\hspace{0.008\linewidth}}c@{\hspace{0.008\linewidth}}c@{}}
\includegraphics[width=0.328\linewidth]{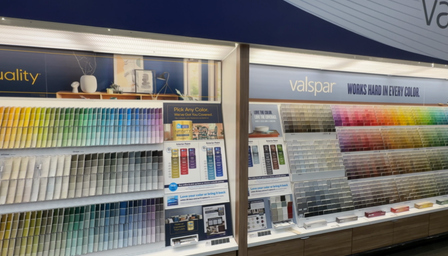} & \includegraphics[width=0.328\linewidth]{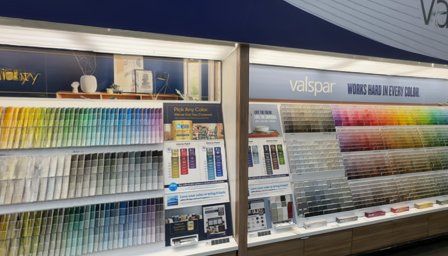} & \includegraphics[width=0.328\linewidth]{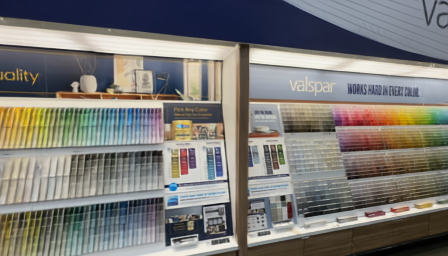} \\[1pt]
{\fontsize{7}{8}\selectfont GT} & {\fontsize{7}{8}\selectfont 3DGS$_{\mathrm{7k}}$, Posed} & {\fontsize{7}{8}\selectfont ReSplat$_{\mathrm{init}}$, Posed} \\
\end{tabular}
\end{minipage}
\par\smallskip
\noindent\begin{minipage}{\linewidth}
\begin{tabular}{@{}c@{\hspace{0.008\linewidth}}c@{\hspace{0.008\linewidth}}c@{}}
\includegraphics[width=0.328\linewidth]{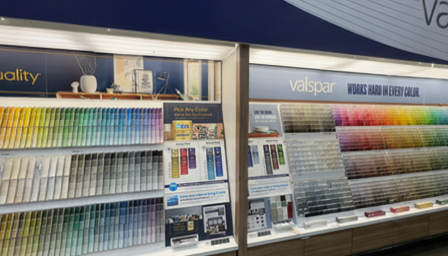} & \includegraphics[width=0.328\linewidth]{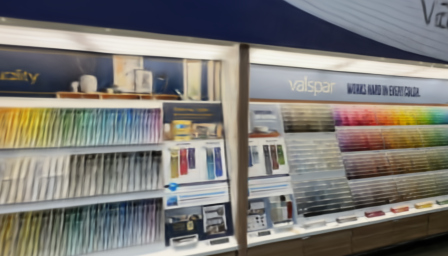} & \includegraphics[width=0.328\linewidth]{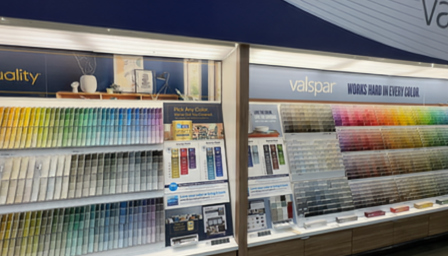} \\[1pt]
{\fontsize{7}{8}\selectfont Ours, Posed} & {\fontsize{7}{8}\selectfont TokenGS, Posed} & {\fontsize{7}{8}\selectfont Ours, Unposed, with Refined Camera} \\
\end{tabular}
\end{minipage}\par
\endgroup

\end{minipage}
\par\smallskip

\noindent\begin{minipage}{\linewidth}
\begingroup
\raggedright
\noindent\begin{minipage}{\linewidth}
{\small (b) Tanks \& Temples, 16 Input Views}\par\vspace{2pt}
\setlength{\tabcolsep}{0pt}
\begin{tabular}{@{}c@{\hspace{0.008\linewidth}}c@{\hspace{0.008\linewidth}}c@{}}
\includegraphics[width=0.328\linewidth]{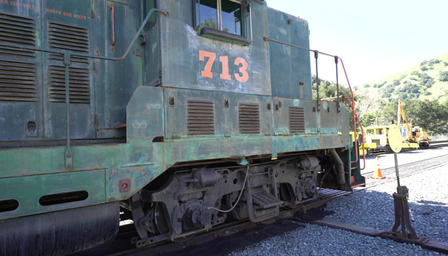} & \includegraphics[width=0.328\linewidth]{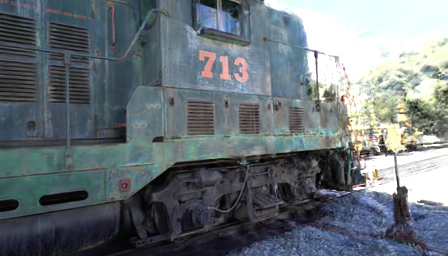} & \includegraphics[width=0.328\linewidth]{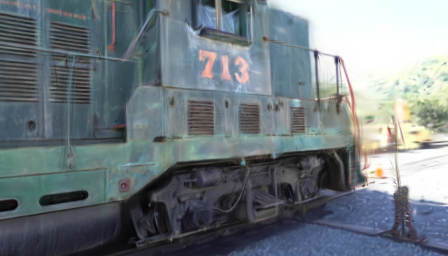} \\[1pt]
{\fontsize{7}{8}\selectfont GT} & {\fontsize{7}{8}\selectfont 3DGS$_{\mathrm{7k}}$, Posed} & {\fontsize{7}{8}\selectfont ReSplat$_{\mathrm{init}}$, Posed} \\
\end{tabular}
\end{minipage}
\par\smallskip
\noindent\begin{minipage}{\linewidth}
\begin{tabular}{@{}c@{\hspace{0.008\linewidth}}c@{\hspace{0.008\linewidth}}c@{}}
\includegraphics[width=0.328\linewidth]{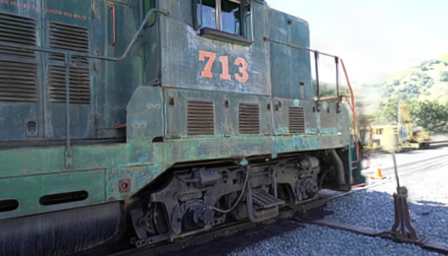} & \includegraphics[width=0.328\linewidth]{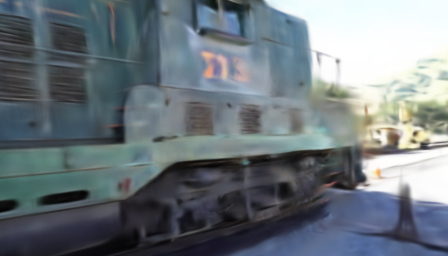} & \includegraphics[width=0.328\linewidth]{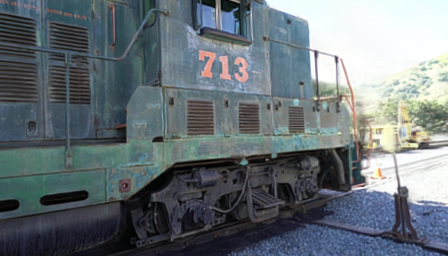} \\[1pt]
{\fontsize{7}{8}\selectfont Ours, Posed} & {\fontsize{7}{8}\selectfont TokenGS, Posed} & {\fontsize{7}{8}\selectfont Ours, Unposed, with Refined Camera} \\
\end{tabular}
\end{minipage}\par
\endgroup

\end{minipage}
\par\smallskip

\noindent\begin{minipage}{\linewidth}
\begingroup
\raggedright
\noindent\begin{minipage}{\linewidth}
{\small (c) DL3DV, 32 Input Views}\par\vspace{2pt}
\setlength{\tabcolsep}{0pt}
\begin{tabular}{@{}c@{\hspace{0.008\linewidth}}c@{\hspace{0.008\linewidth}}c@{}}
\includegraphics[width=0.328\linewidth]{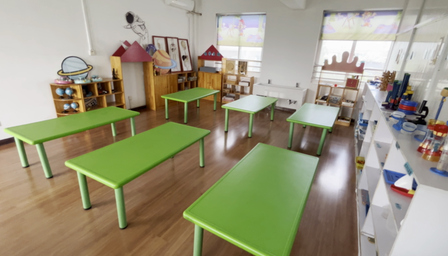} & \includegraphics[width=0.328\linewidth]{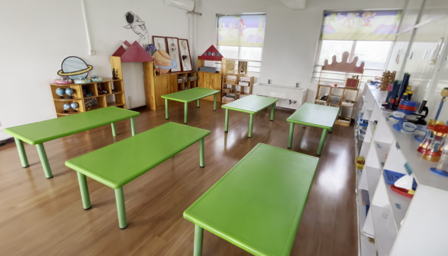} & \includegraphics[width=0.328\linewidth]{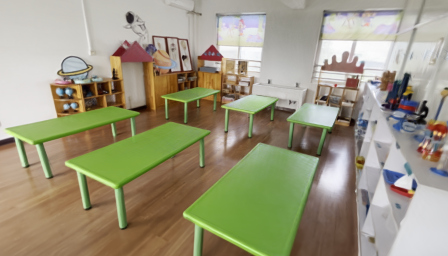} \\[1pt]
{\fontsize{7}{8}\selectfont GT} & {\fontsize{7}{8}\selectfont 3DGS$_{\mathrm{7k}}$, Posed} & {\fontsize{7}{8}\selectfont ReSplat$_{\mathrm{init}}$, Posed} \\
\end{tabular}
\end{minipage}
\par\smallskip
\noindent\begin{minipage}{\linewidth}
\begin{tabular}{@{}c@{\hspace{0.008\linewidth}}c@{\hspace{0.008\linewidth}}c@{}}
\includegraphics[width=0.328\linewidth]{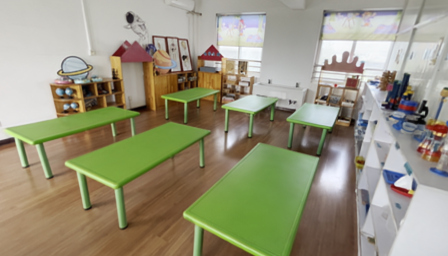} & \includegraphics[width=0.328\linewidth]{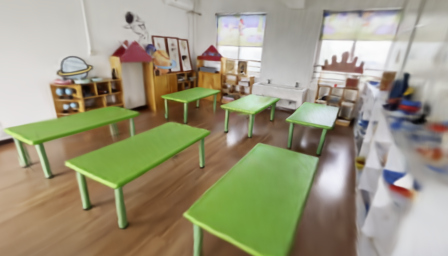} & \includegraphics[width=0.328\linewidth]{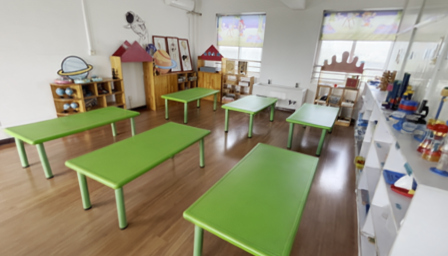} \\[1pt]
{\fontsize{7}{8}\selectfont Ours, Posed} & {\fontsize{7}{8}\selectfont TokenGS, Posed} & {\fontsize{7}{8}\selectfont Ours, Unposed, with Refined Camera} \\
\end{tabular}
  \captionof{figure}{Full images corresponding to the $448\!\times\!256$ qualitative
  examples in Figure~\ref{fig:qualitative_448p}.}
  \label{fig:app_full_nvs_448p}
\end{minipage}\par
\endgroup

\end{minipage}
\par\smallskip

\subsection{Reprojection Graph}

We visualize the reprojection graph for two scenes, each with eight input
views. Four spatially separated query patches are selected in the reference
view, and their neighbors in the graph are marked with matching colors in
the other views.

A query patch may span a depth discontinuity, so its sampled points can lie
on surfaces at different depths. When reprojected into another view, these
points can fall into spatially separated patches, connecting the query
patch to multiple patches in that view. Markers are enlarged for visibility
and do not indicate patch extent.

\noindent\begin{minipage}{\linewidth}
  \centering
  \makebox[\linewidth][l]{\hspace{0.00304\linewidth}\makebox[0.24316\linewidth]{\fontsize{7}{8}\selectfont Reference view}}\par\vspace{1pt}
  \includegraphics[width=\linewidth]{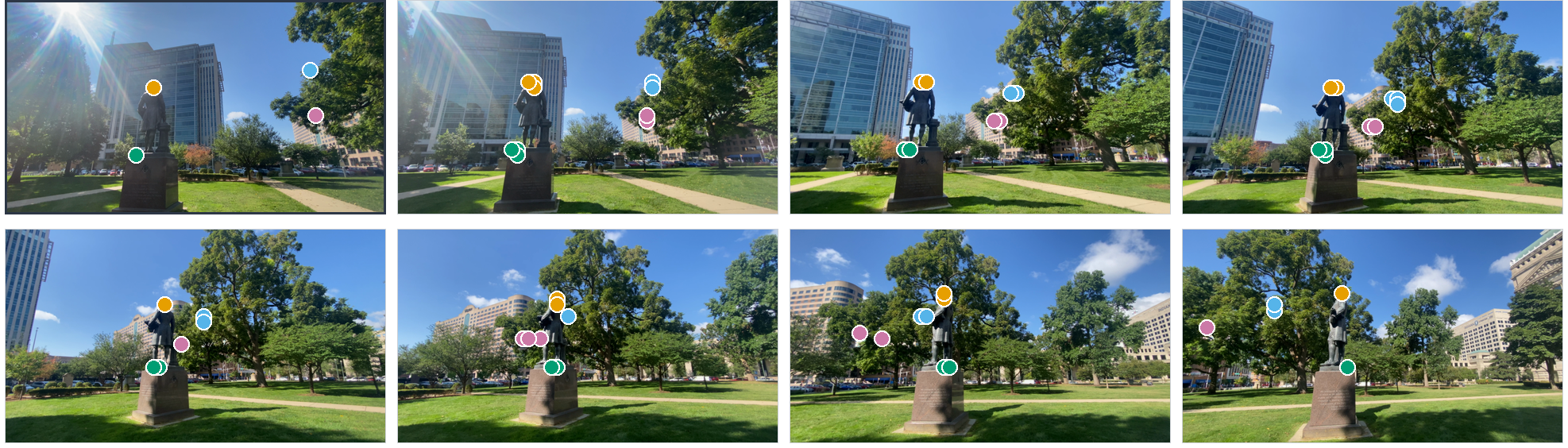}
\end{minipage}
\par\medskip
\noindent\begin{minipage}{\linewidth}
  \centering
  \makebox[\linewidth][l]{\hspace{0.00304\linewidth}\makebox[0.24316\linewidth]{\fontsize{7}{8}\selectfont Reference view}}\par\vspace{1pt}
  \includegraphics[width=\linewidth]{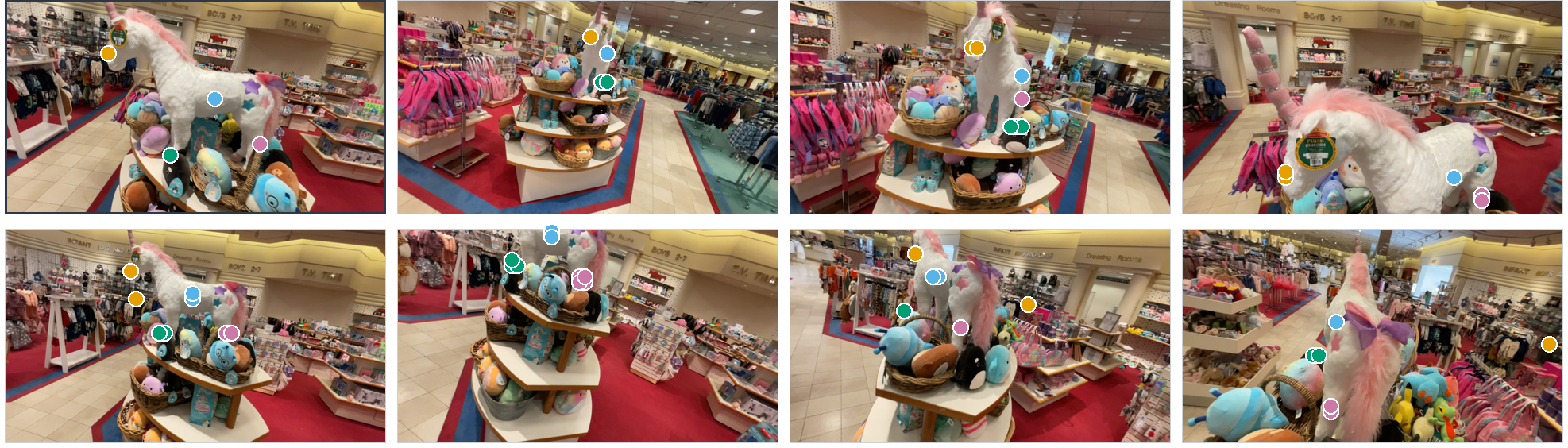}
  \captionof{figure}{Reprojection graph visualization on two scenes.
  Colors identify four query patches in the reference view and their
  connected patches in the other input views. For visibility, the circular
  markers are slightly larger than the corresponding patches and may
  therefore overlap.}
  \label{fig:app_reprojection_graph}
\end{minipage}
\par\medskip

\subsection{Depth Adaptation}

Figure~\ref{fig:app_depth_adaptation} shows that fine-tuning sharpens
thin structures and makes the depth separation between foreground objects
and distant backgrounds more distinct. Preserving these depth boundaries
is important for novel view synthesis, as errors in the depths used to
position Gaussians can alter their projections and occlusion relationships
in other views.

\noindent\begin{minipage}{\linewidth}
\phantomsection\label{anchor:app_depth_adaptation}%
\centering
\setlength{\tabcolsep}{0pt}
\begin{tabular}{@{}c@{\hspace{0.01\linewidth}}c@{\hspace{0.01\linewidth}}c@{}}
\small Input RGB & \small Backbone Depth $D^{\mathrm{geo}}$ & \small Fine-tuned Depth $D$ \\[4pt]
\includegraphics[width=0.326\linewidth]{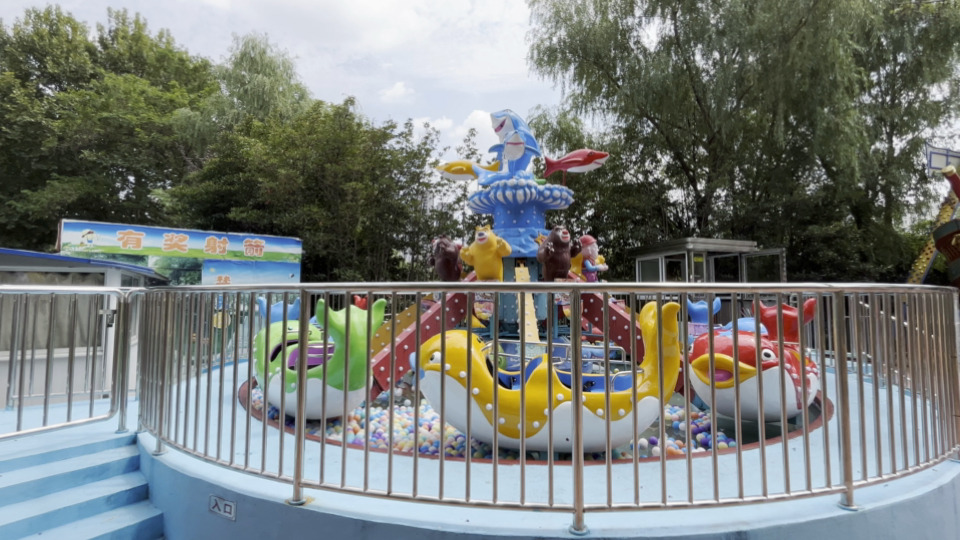} &
\includegraphics[width=0.326\linewidth]{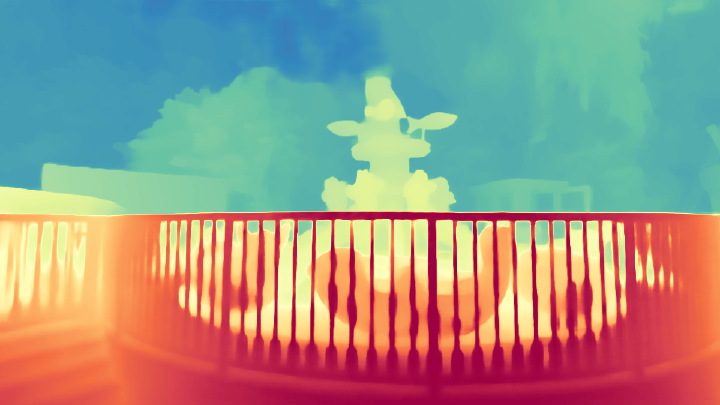} &
\includegraphics[width=0.326\linewidth]{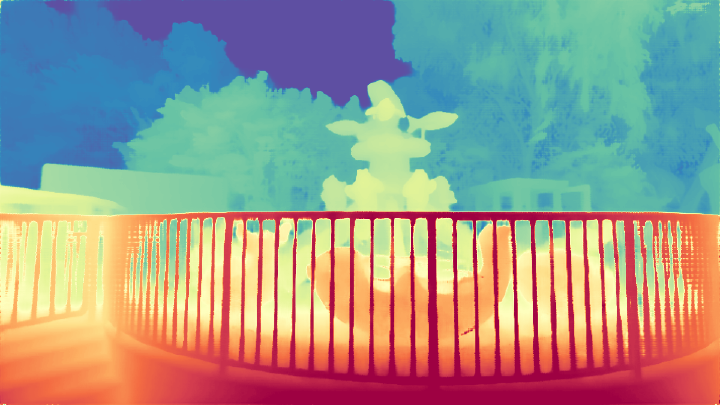} \\
\end{tabular}
\end{minipage}
\par
\noindent\begin{minipage}{\linewidth}
\centering
\setlength{\tabcolsep}{0pt}
\begin{tabular}{@{}c@{\hspace{0.01\linewidth}}c@{\hspace{0.01\linewidth}}c@{}}
\includegraphics[width=0.326\linewidth]{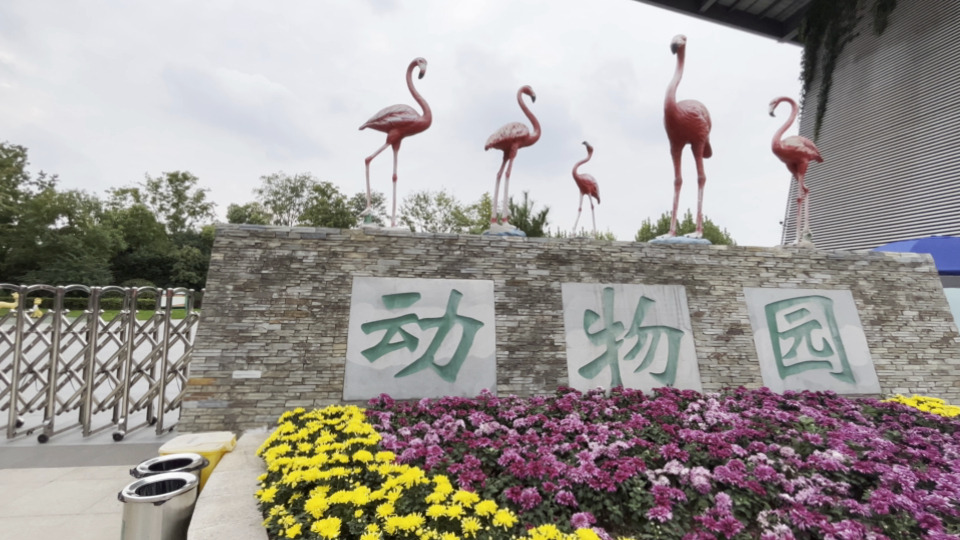} &
\includegraphics[width=0.326\linewidth]{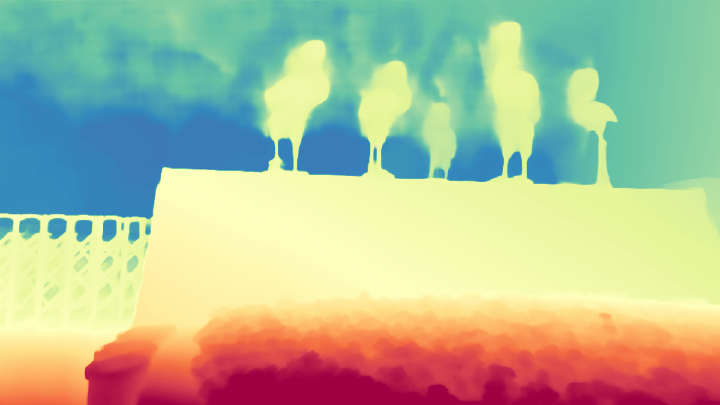} &
\includegraphics[width=0.326\linewidth]{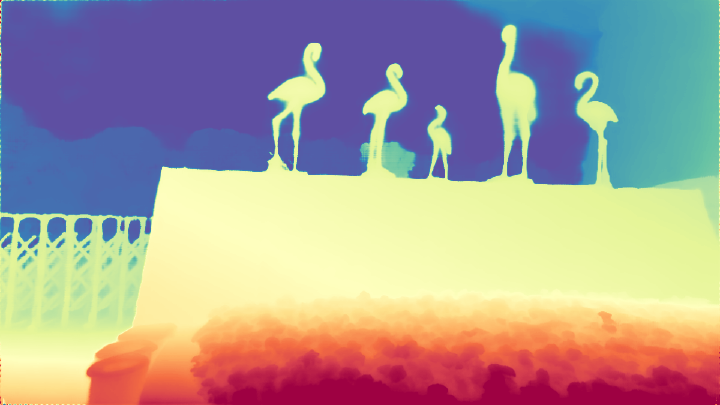} \\
\end{tabular}
\end{minipage}
\par
\noindent\begin{minipage}{\linewidth}
\centering
\setlength{\tabcolsep}{0pt}
\begin{tabular}{@{}c@{\hspace{0.01\linewidth}}c@{\hspace{0.01\linewidth}}c@{}}
\includegraphics[width=0.326\linewidth]{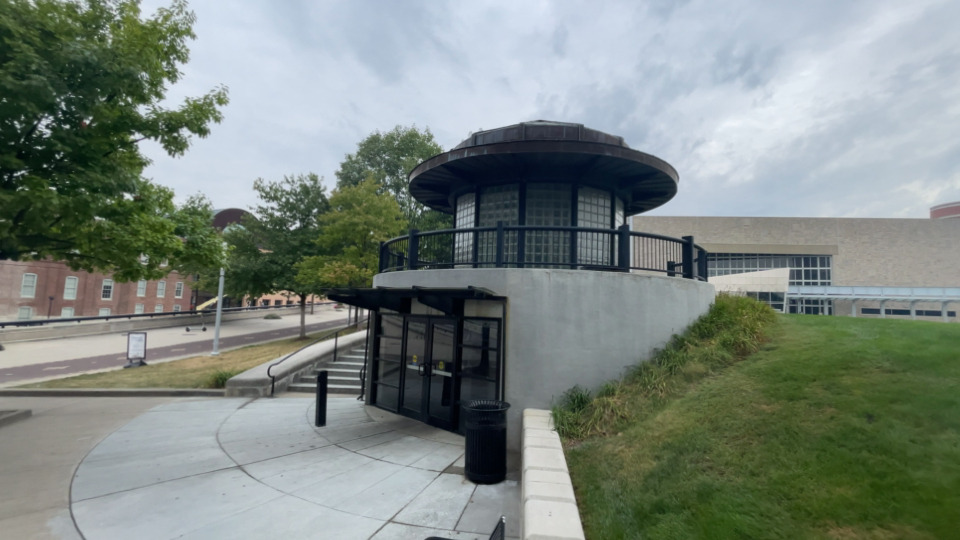} &
\includegraphics[width=0.326\linewidth]{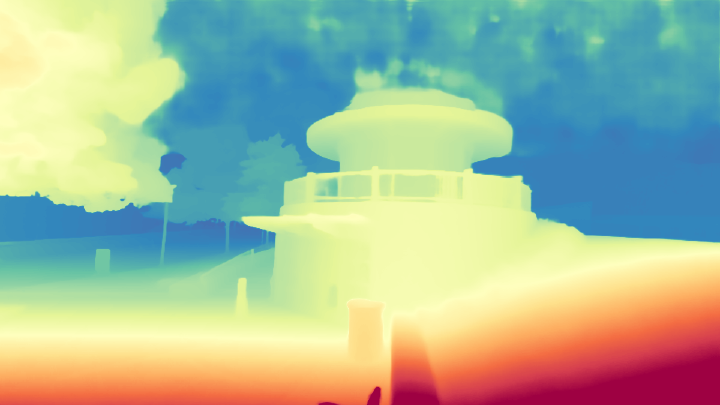} &
\includegraphics[width=0.326\linewidth]{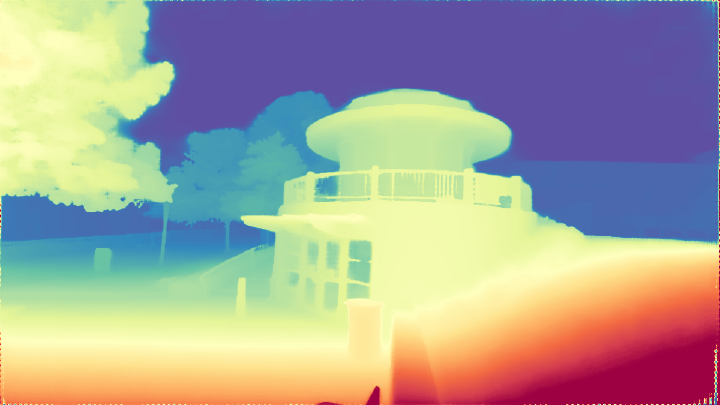} \\
\end{tabular}
\end{minipage}
\par
\noindent\begin{minipage}{\linewidth}
\centering
\setlength{\tabcolsep}{0pt}
\begin{tabular}{@{}c@{\hspace{0.01\linewidth}}c@{\hspace{0.01\linewidth}}c@{}}
\includegraphics[width=0.326\linewidth]{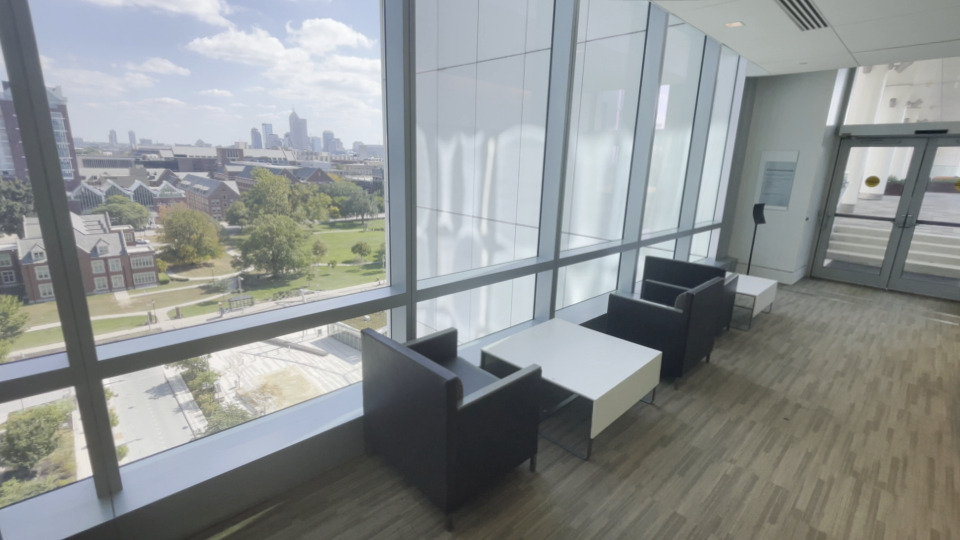} &
\includegraphics[width=0.326\linewidth]{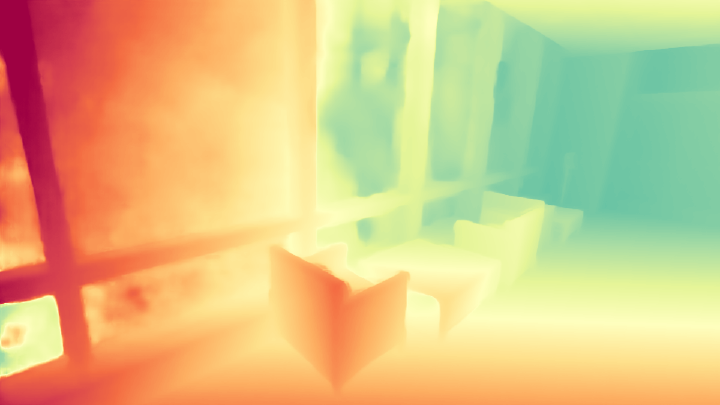} &
\includegraphics[width=0.326\linewidth]{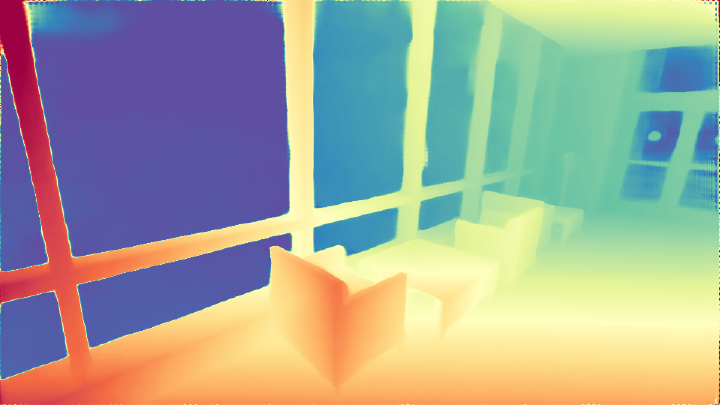} \\
\end{tabular}
\end{minipage}
\par
\noindent\begin{minipage}{\linewidth}
\centering
\setlength{\tabcolsep}{0pt}
\begin{tabular}{@{}c@{\hspace{0.01\linewidth}}c@{\hspace{0.01\linewidth}}c@{}}
\includegraphics[width=0.326\linewidth]{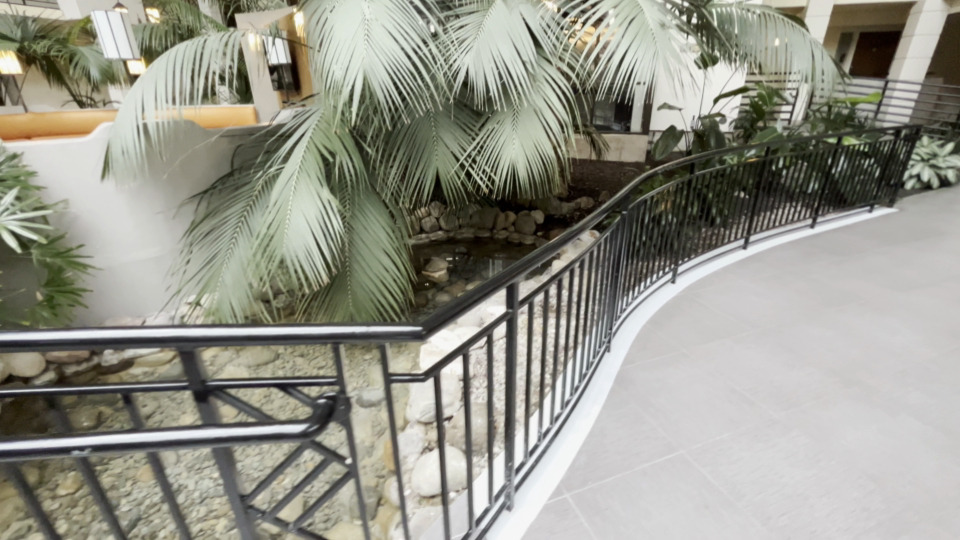} &
\includegraphics[width=0.326\linewidth]{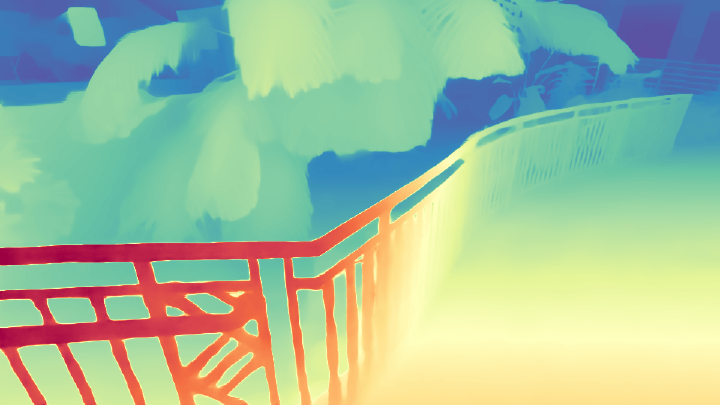} &
\includegraphics[width=0.326\linewidth]{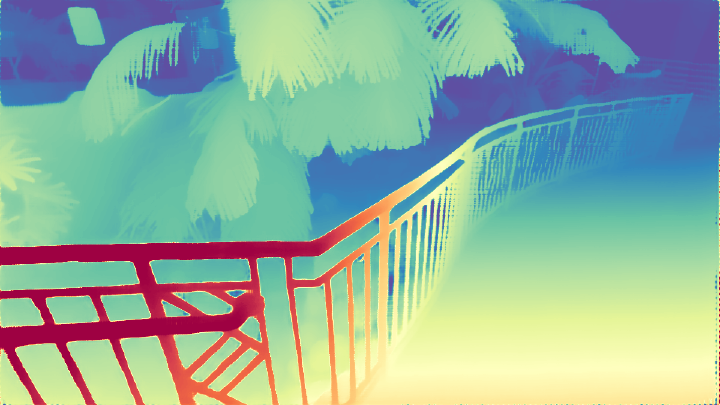} \\
\end{tabular}
\captionof{figure}{Depth predictions before and after fine-tuning.
Each row shows an input image, frozen backbone depth $D^{\mathrm{geo}}$,
and fine-tuned depth $D$. Both depth predictions are visualized using
identical inverse-depth normalization bounds and the same colormap
within each scene.}
\label{fig:app_depth_adaptation}
\end{minipage}
\par\medskip

\phantomsection\label{anchor:app_depth_backbones}%
Figure~\ref{fig:app_depth_backbones} provides additional examples of depth
adaptation with VGGT, $\pi^3$, and DA3 at 480p.

\noindent\includegraphics[width=\linewidth]{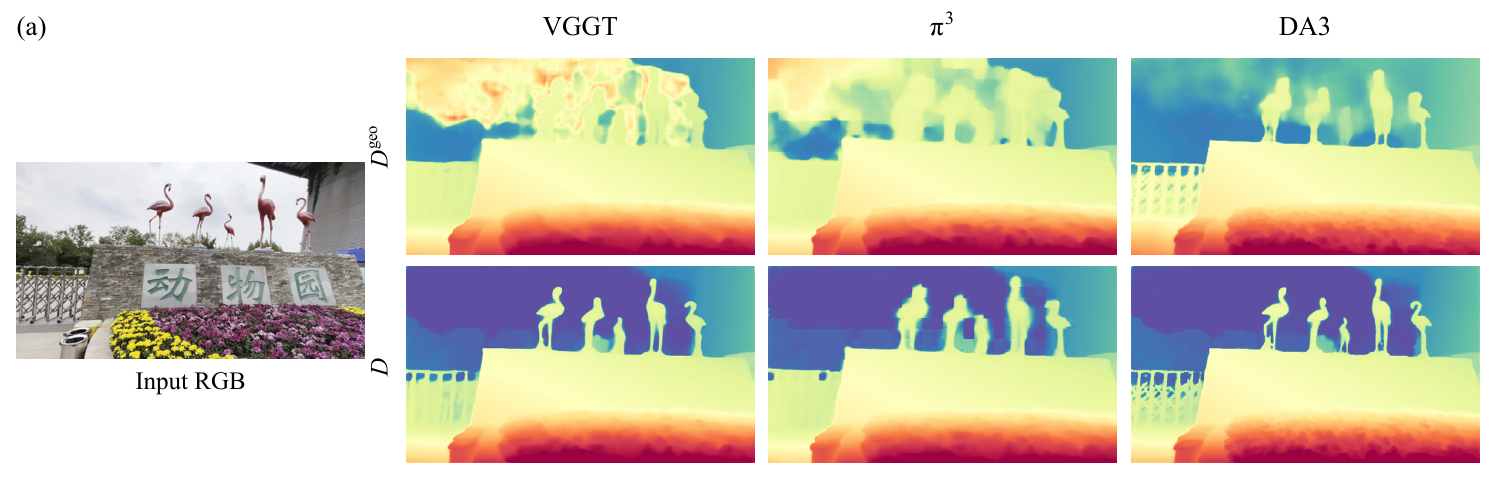}
\par\smallskip
\noindent\includegraphics[width=\linewidth]{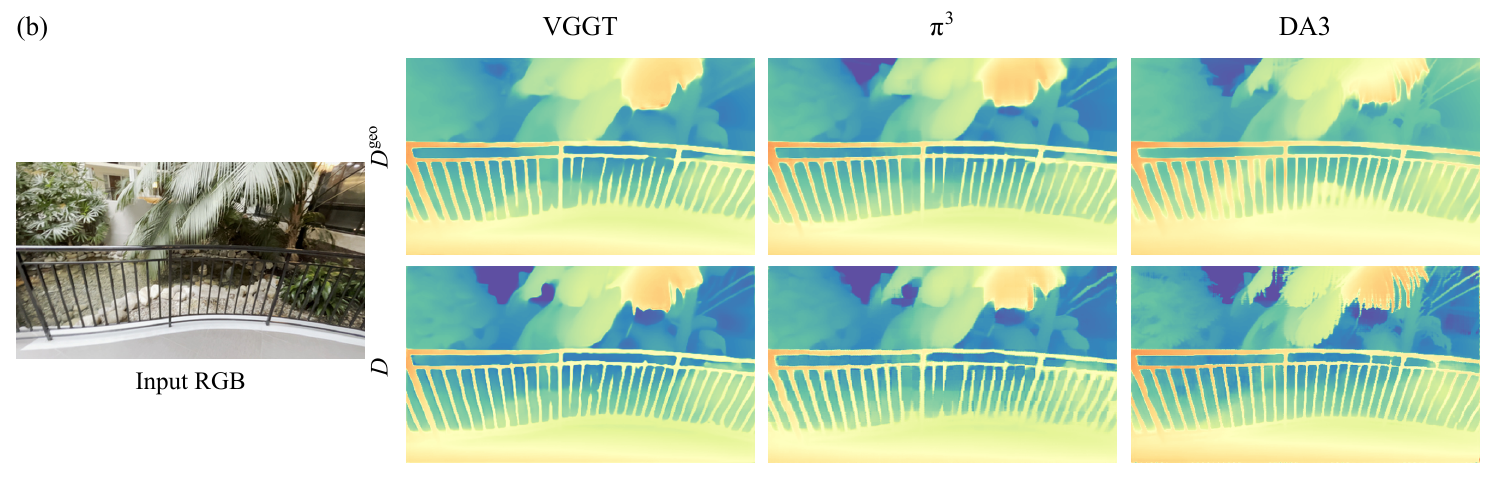}
\par\smallskip
\noindent\includegraphics[width=\linewidth]{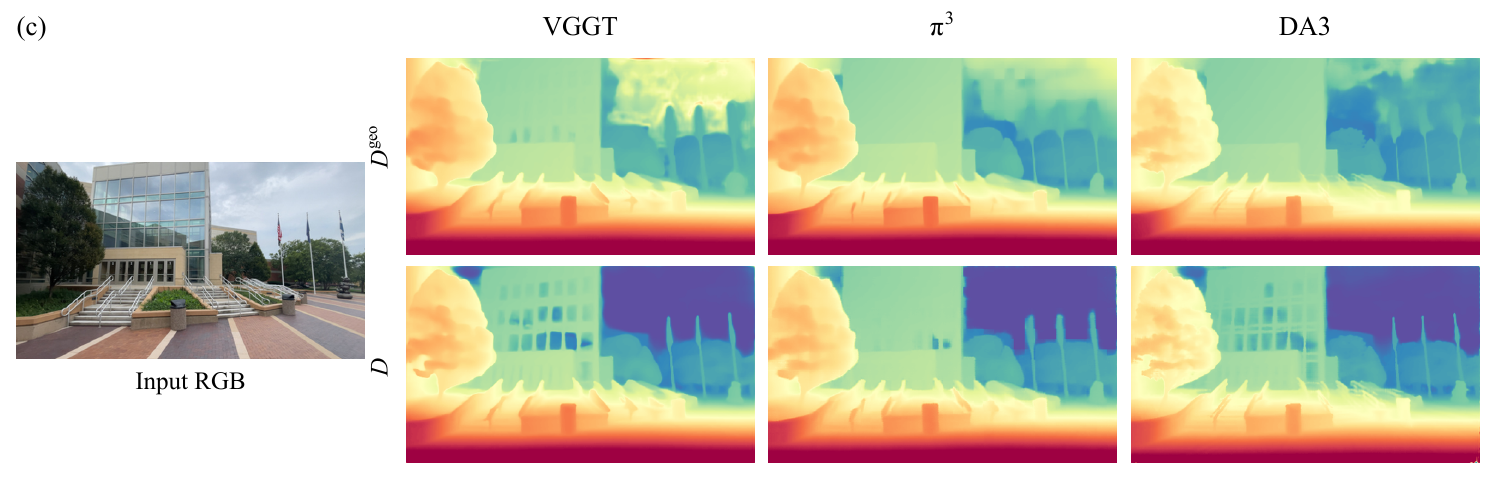}
\par\smallskip
\noindent\begin{minipage}{\linewidth}
\centering
\includegraphics[width=\linewidth]{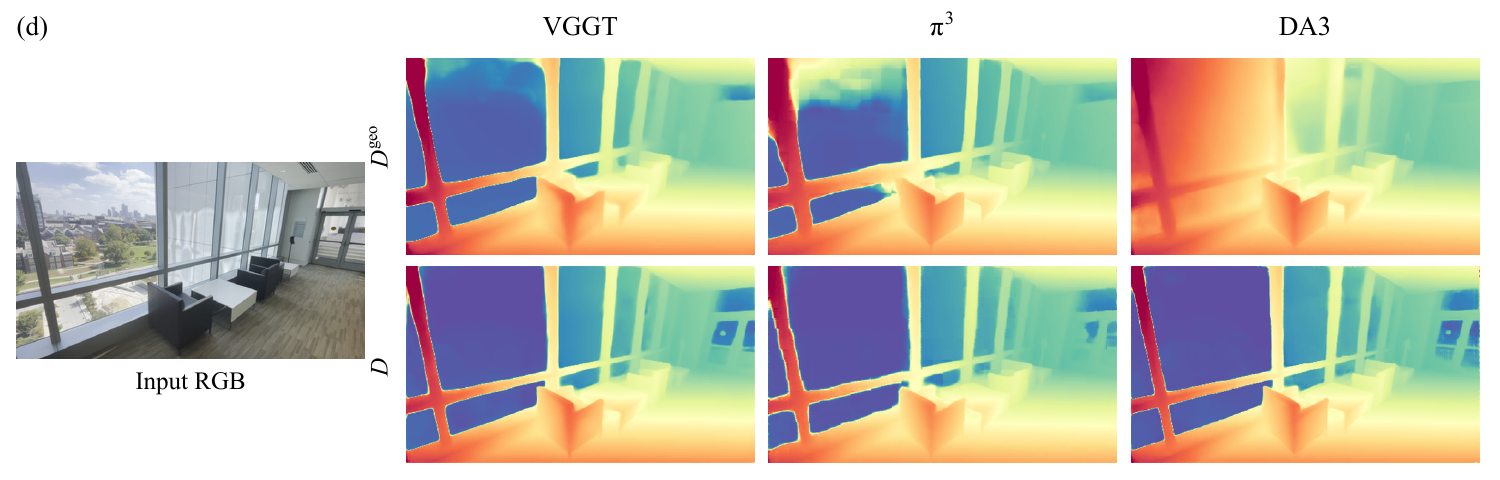}
\captionof{figure}{Depth adaptation across three backbones at 480p.
Each example shows the input image and frozen backbone depth
$D^{\mathrm{geo}}$ (top) and fine-tuned depth $D$ (bottom) for each backbone.
Visualization follows the normalization protocol described above.}
\label{fig:app_depth_backbones}
\end{minipage}
\par\medskip

\subsection{Camera Refinement}

Figure~\ref{fig:app_camera_transfer} compares novel views before and
after camera refinement for our model, ReSplat$_{\mathrm{re}}$,
AdaptSplat, and MVP. Following
Section~\ref{sec:camera_refinement_generalization}, the same frozen
refiner updates source cameras using rendering feedback from each
method's own reconstruction. Each method then reconstructs the scene
with the refined cameras. In these examples, refinement reduces
blur and ghosting around object boundaries and fine structures.

\noindent\begin{minipage}{\linewidth}
\begingroup
\edef\camimgwidth{\the\dimexpr(0.984\linewidth-6mm)/3\relax}
\setlength{\tabcolsep}{0pt}
\noindent\begin{minipage}{\linewidth}
{\small (a)}\par\vspace{2pt}
\begin{tabular}{@{}c@{\hspace{2mm}}c@{\hspace{0.008\linewidth}}c@{\hspace{0.008\linewidth}}c@{}}
\makebox[4mm]{} & \raisebox{-0.5\height}{\includegraphics[width=\camimgwidth]{\detokenize{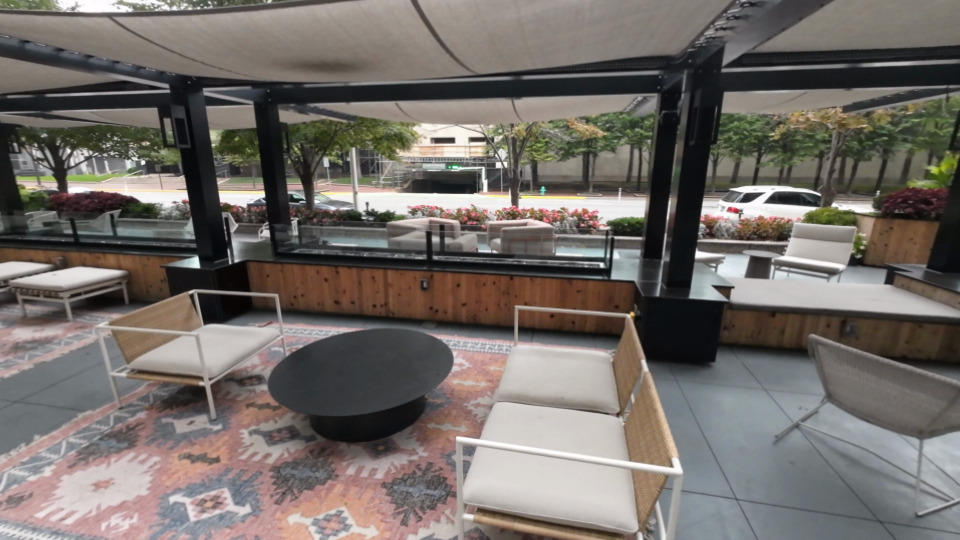}}} & \raisebox{-0.5\height}{\includegraphics[width=\camimgwidth]{\detokenize{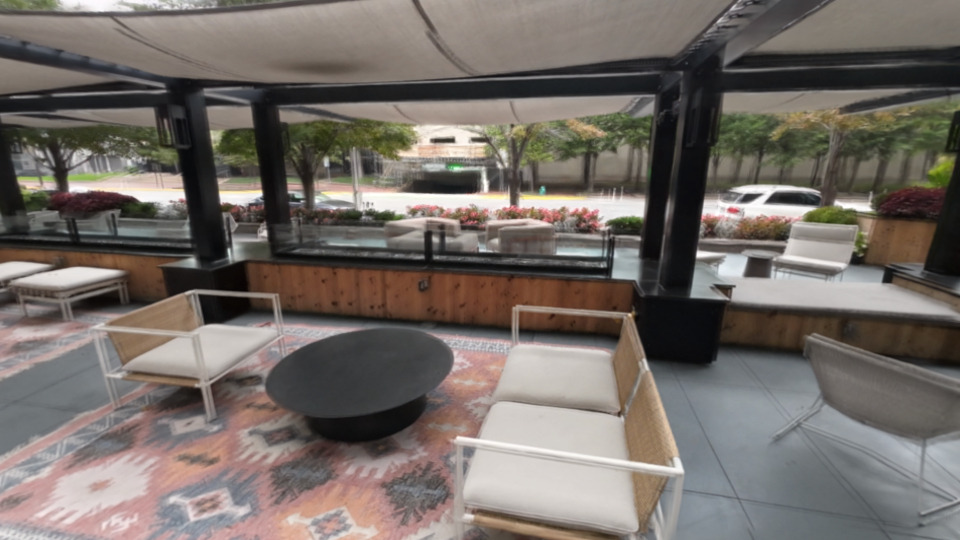}}} & \raisebox{-0.5\height}{\includegraphics[width=\camimgwidth]{\detokenize{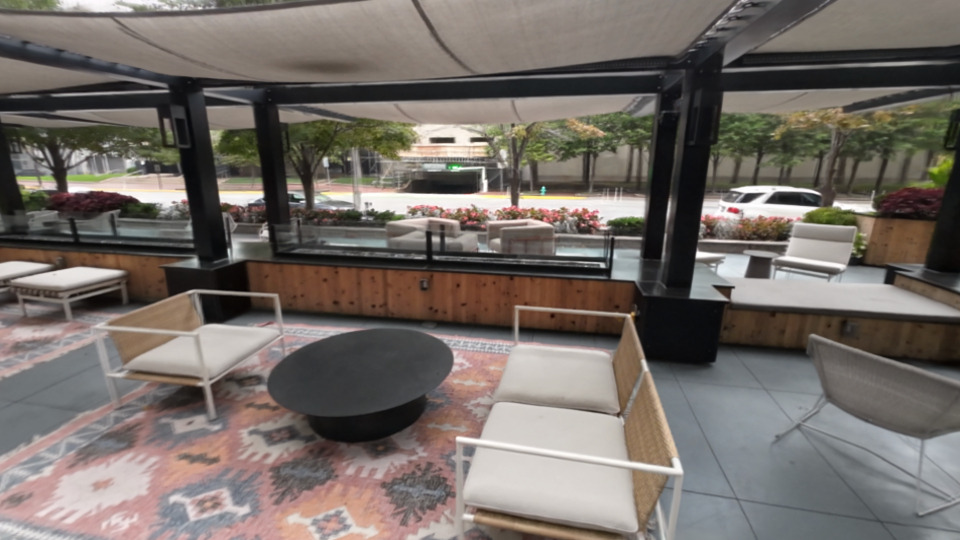}}} \\[1pt]
& \small GT & \small Ours Before & \small Ours After \\
\end{tabular}
\end{minipage}
\par\smallskip
\noindent\begin{minipage}{\linewidth}
\begin{tabular}{@{}c@{\hspace{2mm}}c@{\hspace{0.008\linewidth}}c@{\hspace{0.008\linewidth}}c@{}}
\makebox[4mm][c]{\raisebox{-0.5\height}{\rotatebox{90}{\small Before}}} & \raisebox{-0.5\height}{\includegraphics[width=\camimgwidth]{\detokenize{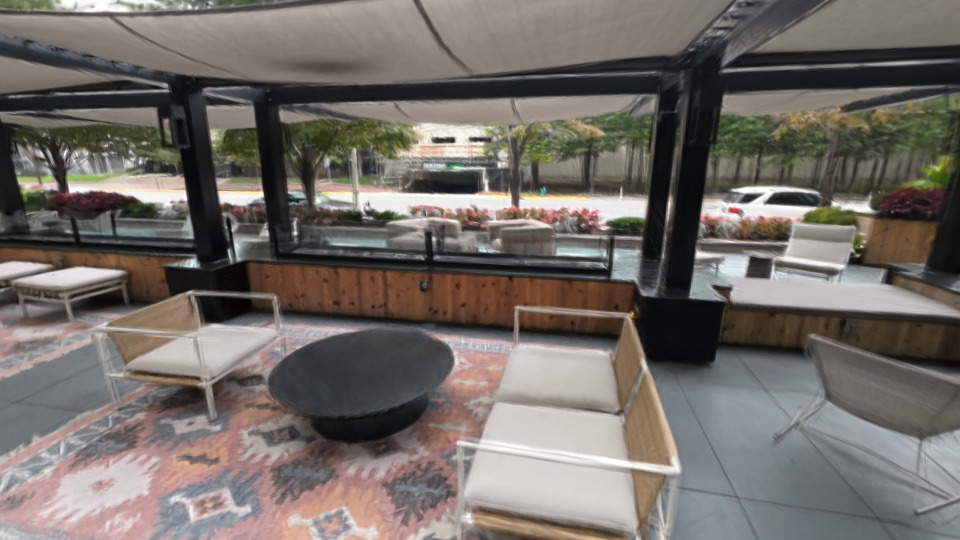}}} & \raisebox{-0.5\height}{\includegraphics[width=\camimgwidth]{\detokenize{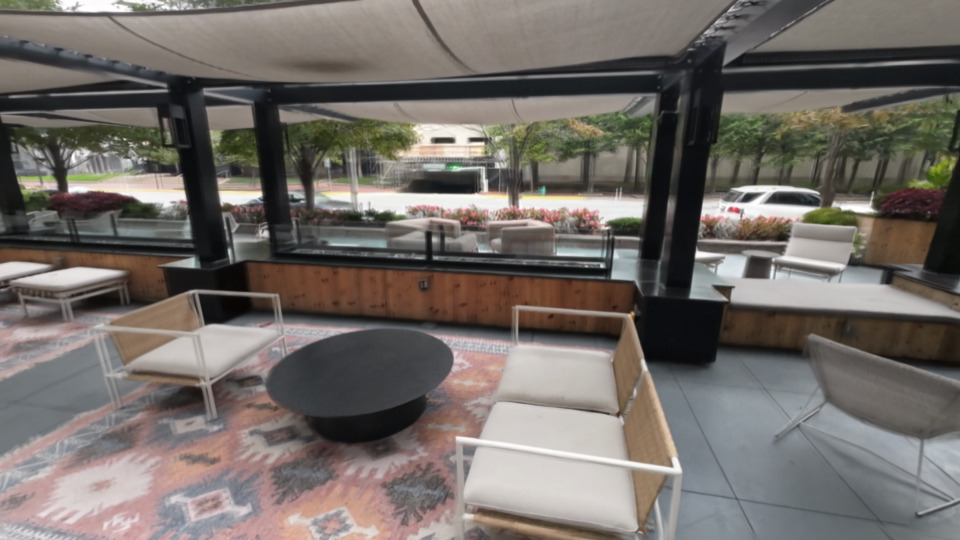}}} & \raisebox{-0.5\height}{\includegraphics[width=\camimgwidth]{\detokenize{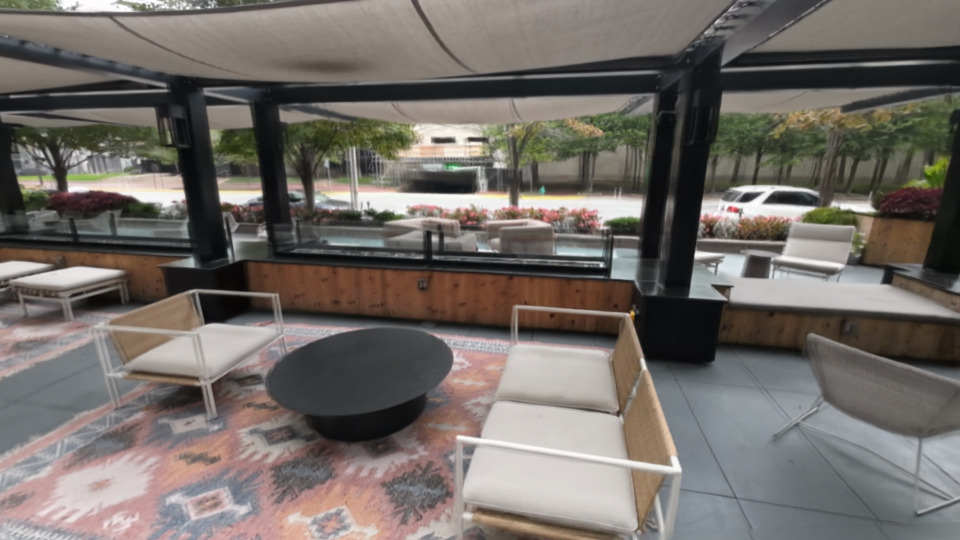}}} \\ \noalign{\vskip 2pt}
\makebox[4mm][c]{\raisebox{-0.5\height}{\rotatebox{90}{\small After}}} & \raisebox{-0.5\height}{\includegraphics[width=\camimgwidth]{\detokenize{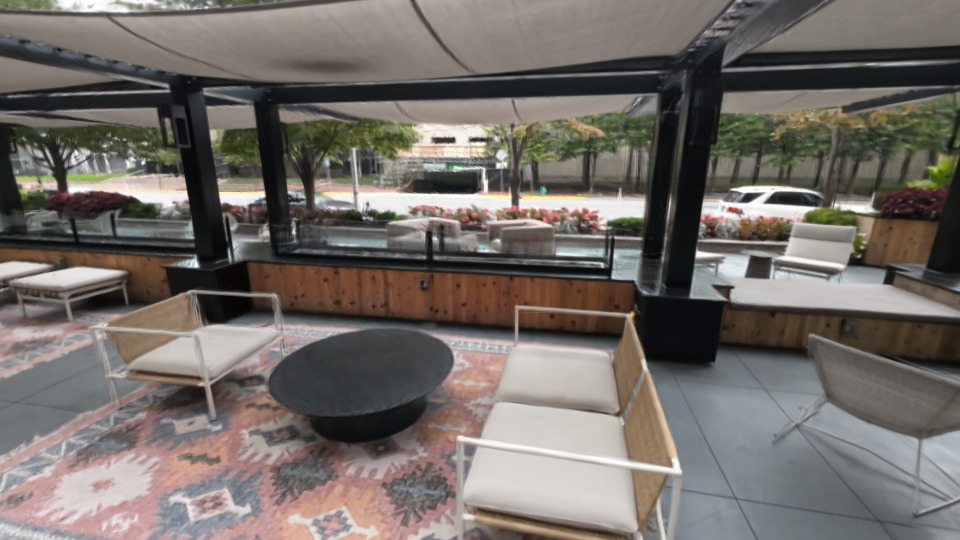}}} & \raisebox{-0.5\height}{\includegraphics[width=\camimgwidth]{\detokenize{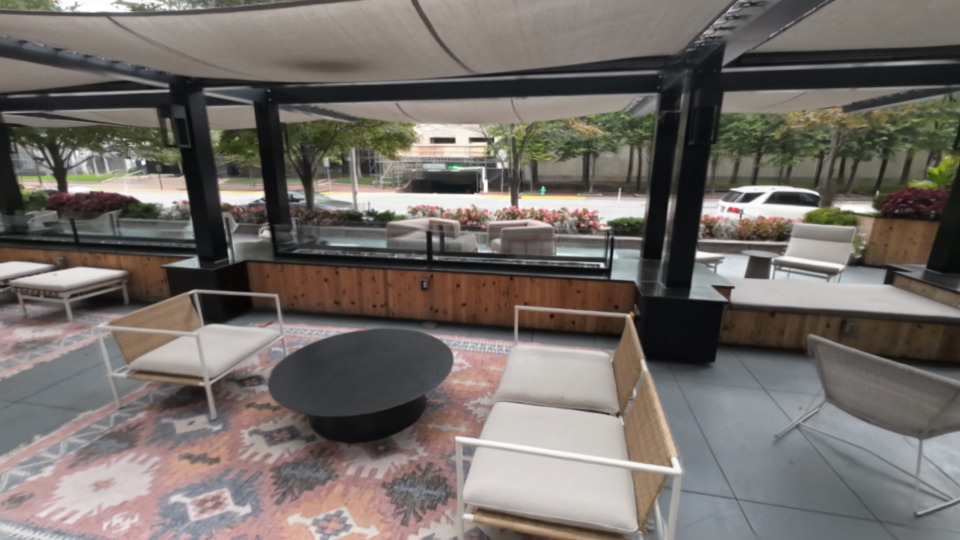}}} & \raisebox{-0.5\height}{\includegraphics[width=\camimgwidth]{\detokenize{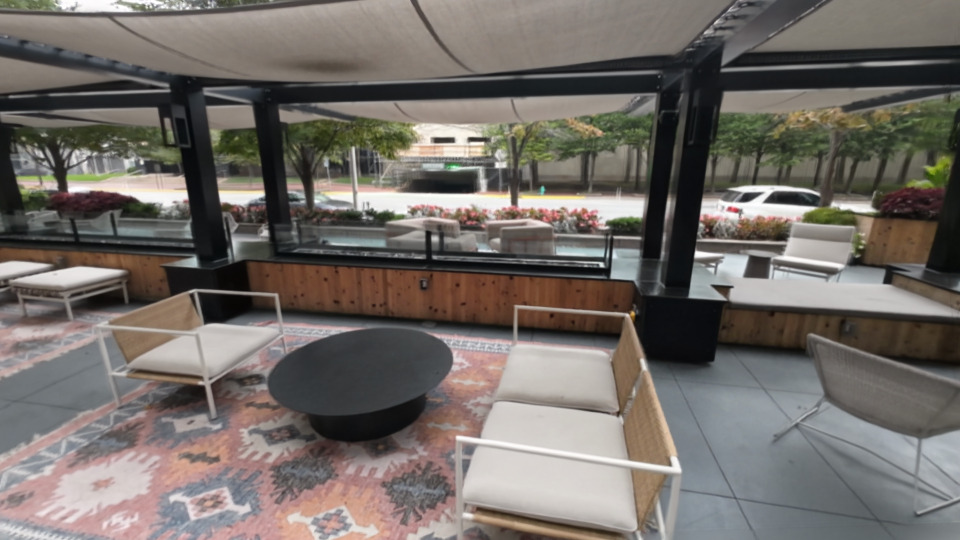}}} \\[1pt]
& \small ReSplat$_{\mathrm{re}}$ & \small AdaptSplat & \small MVP \\
\end{tabular}
\end{minipage}\par
\endgroup

\end{minipage}
\par\smallskip
\noindent\begin{minipage}{\linewidth}
\begingroup
\edef\camimgwidth{\the\dimexpr(0.984\linewidth-6mm)/3\relax}
\setlength{\tabcolsep}{0pt}
\noindent\begin{minipage}{\linewidth}
{\small (b)}\par\vspace{2pt}
\begin{tabular}{@{}c@{\hspace{2mm}}c@{\hspace{0.008\linewidth}}c@{\hspace{0.008\linewidth}}c@{}}
\makebox[4mm]{} & \raisebox{-0.5\height}{\includegraphics[width=\camimgwidth]{\detokenize{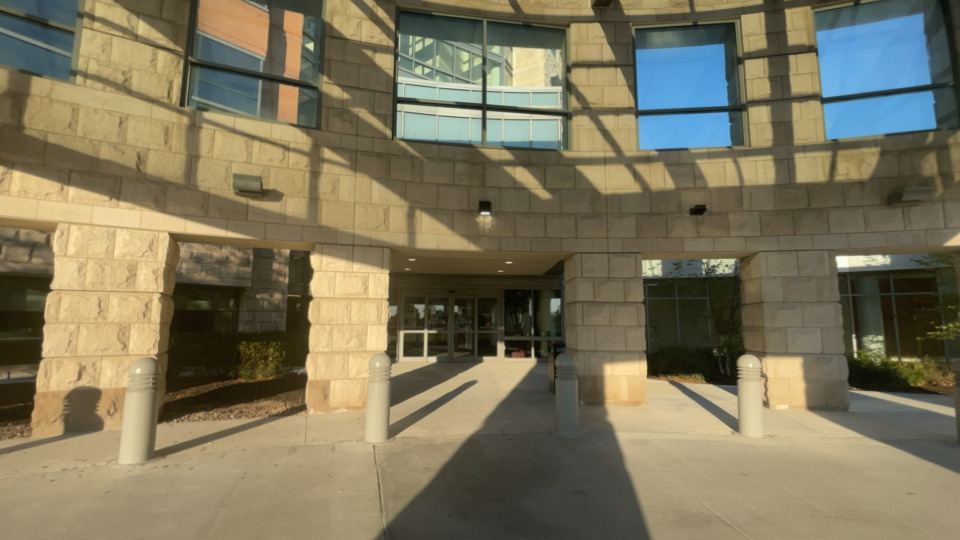}}} & \raisebox{-0.5\height}{\includegraphics[width=\camimgwidth]{\detokenize{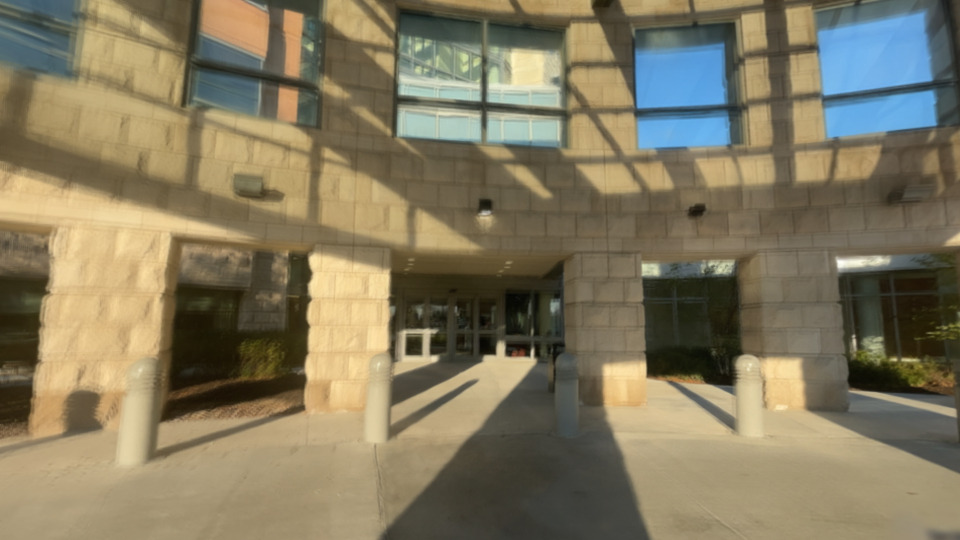}}} & \raisebox{-0.5\height}{\includegraphics[width=\camimgwidth]{\detokenize{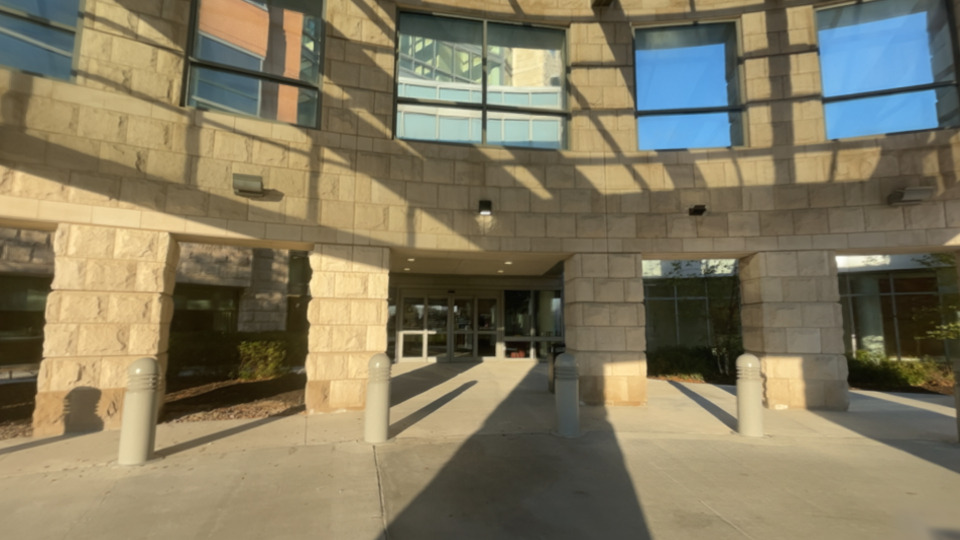}}} \\[1pt]
& \small GT & \small Ours Before & \small Ours After \\
\end{tabular}
\end{minipage}
\par\smallskip
\noindent\begin{minipage}{\linewidth}
\begin{tabular}{@{}c@{\hspace{2mm}}c@{\hspace{0.008\linewidth}}c@{\hspace{0.008\linewidth}}c@{}}
\makebox[4mm][c]{\raisebox{-0.5\height}{\rotatebox{90}{\small Before}}} & \raisebox{-0.5\height}{\includegraphics[width=\camimgwidth]{\detokenize{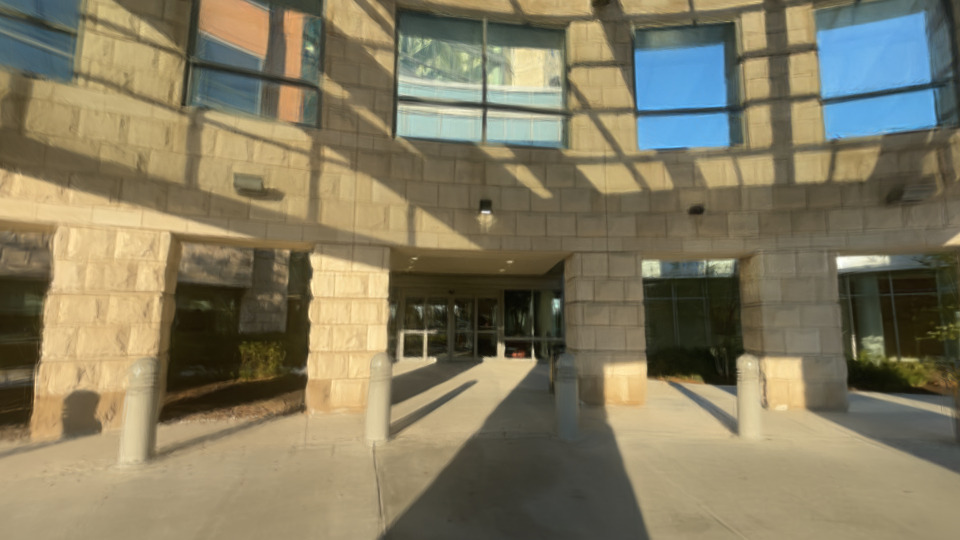}}} & \raisebox{-0.5\height}{\includegraphics[width=\camimgwidth]{\detokenize{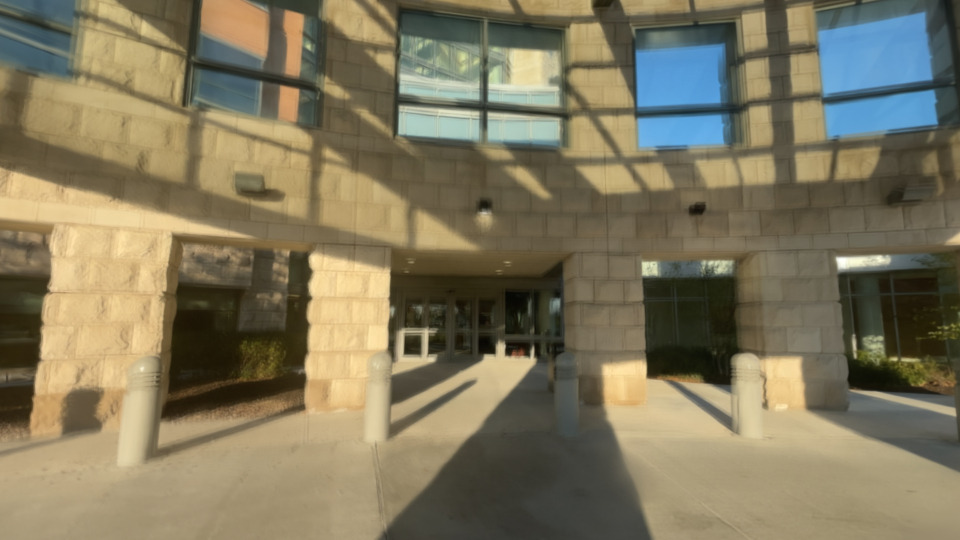}}} & \raisebox{-0.5\height}{\includegraphics[width=\camimgwidth]{\detokenize{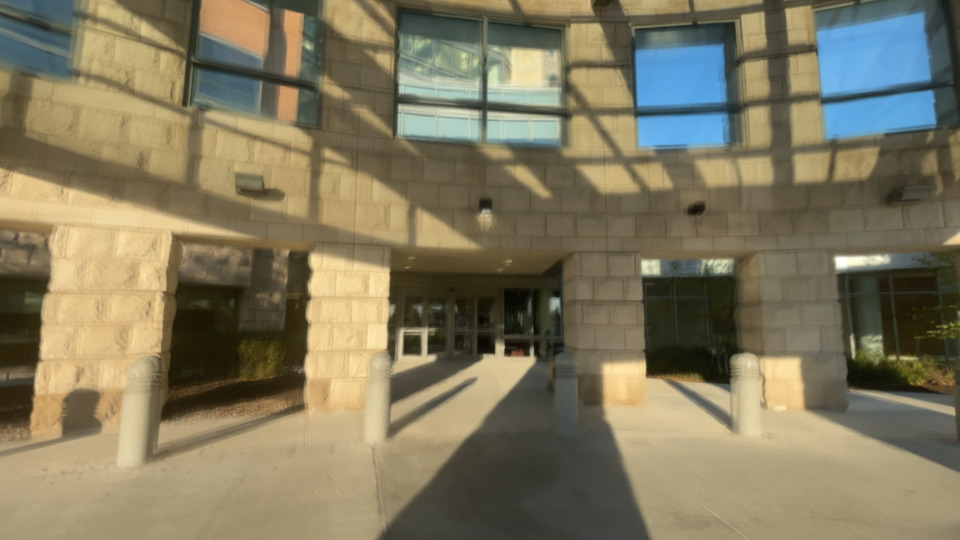}}} \\ \noalign{\vskip 2pt}
\makebox[4mm][c]{\raisebox{-0.5\height}{\rotatebox{90}{\small After}}} & \raisebox{-0.5\height}{\includegraphics[width=\camimgwidth]{\detokenize{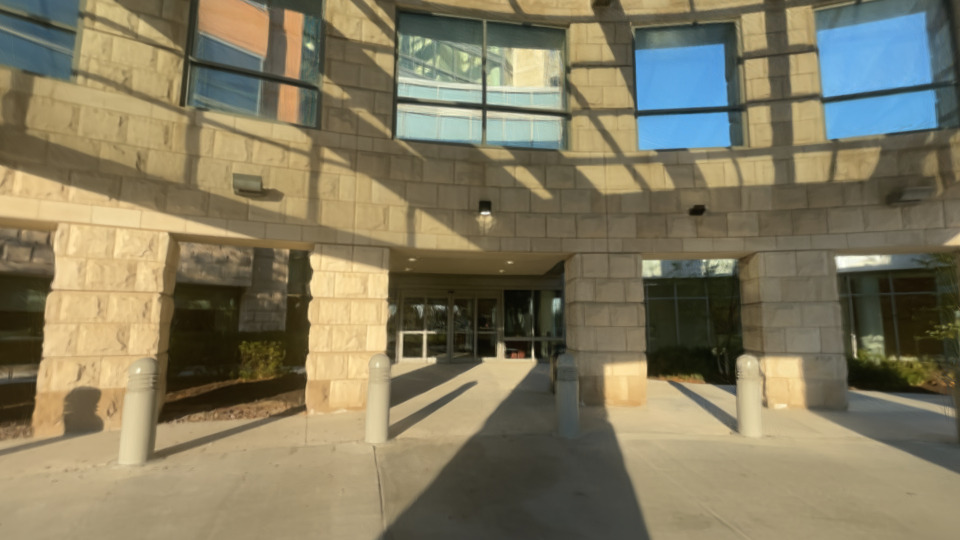}}} & \raisebox{-0.5\height}{\includegraphics[width=\camimgwidth]{\detokenize{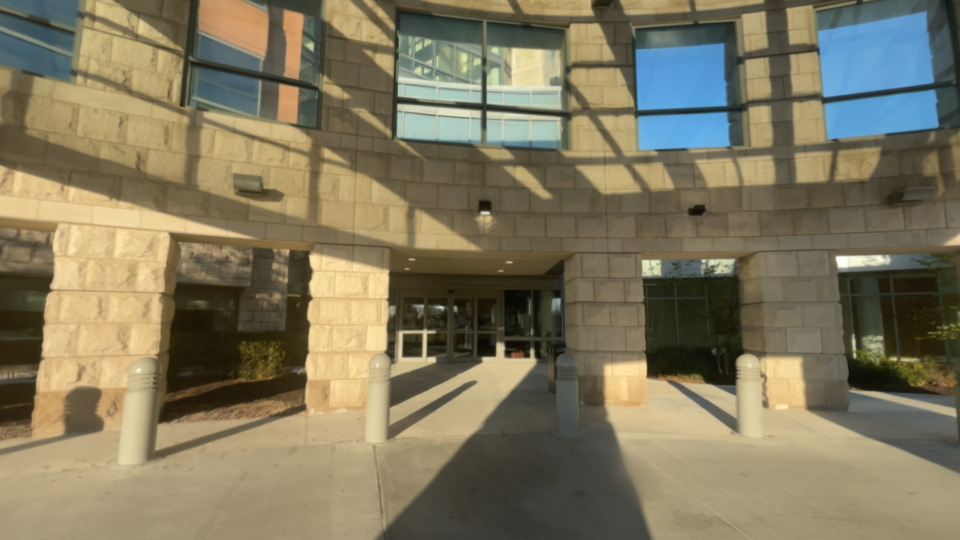}}} & \raisebox{-0.5\height}{\includegraphics[width=\camimgwidth]{\detokenize{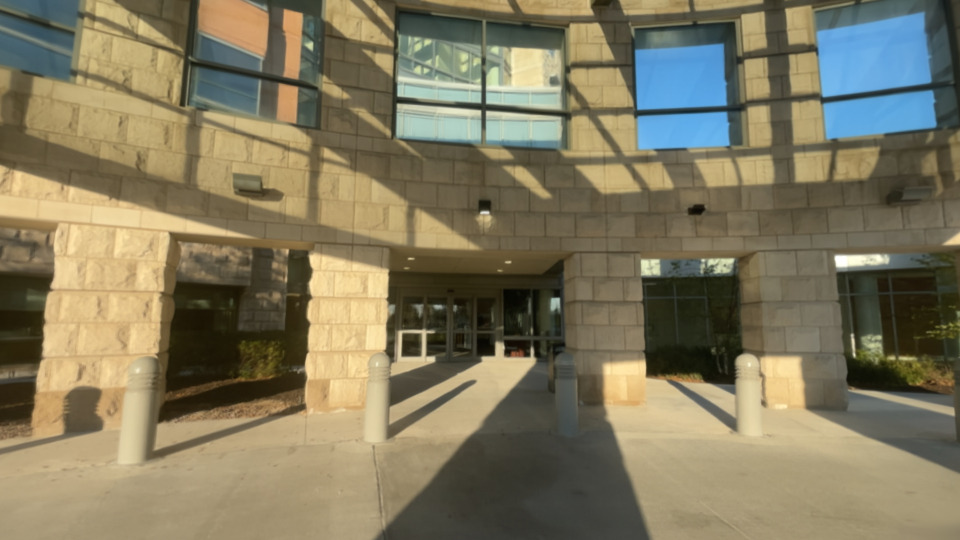}}} \\[1pt]
& \small ReSplat$_{\mathrm{re}}$ & \small AdaptSplat & \small MVP \\
\end{tabular}
\end{minipage}\par
\endgroup

\end{minipage}
\par\smallskip
\noindent\begin{minipage}{\linewidth}
\begingroup
\edef\camimgwidth{\the\dimexpr(0.984\linewidth-6mm)/3\relax}
\setlength{\tabcolsep}{0pt}
\noindent\begin{minipage}{\linewidth}
{\small (c)}\par\vspace{2pt}
\begin{tabular}{@{}c@{\hspace{2mm}}c@{\hspace{0.008\linewidth}}c@{\hspace{0.008\linewidth}}c@{}}
\makebox[4mm]{} & \raisebox{-0.5\height}{\includegraphics[width=\camimgwidth]{\detokenize{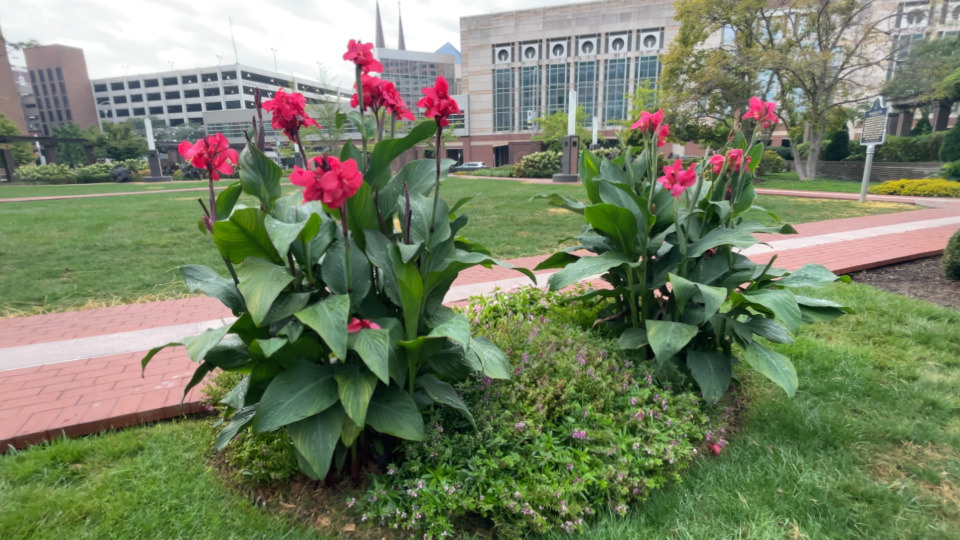}}} & \raisebox{-0.5\height}{\includegraphics[width=\camimgwidth]{\detokenize{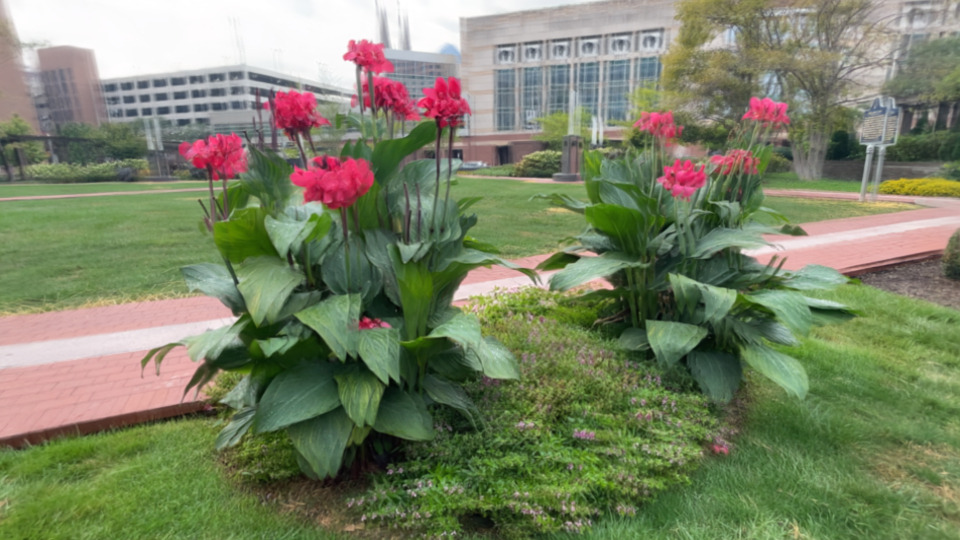}}} & \raisebox{-0.5\height}{\includegraphics[width=\camimgwidth]{\detokenize{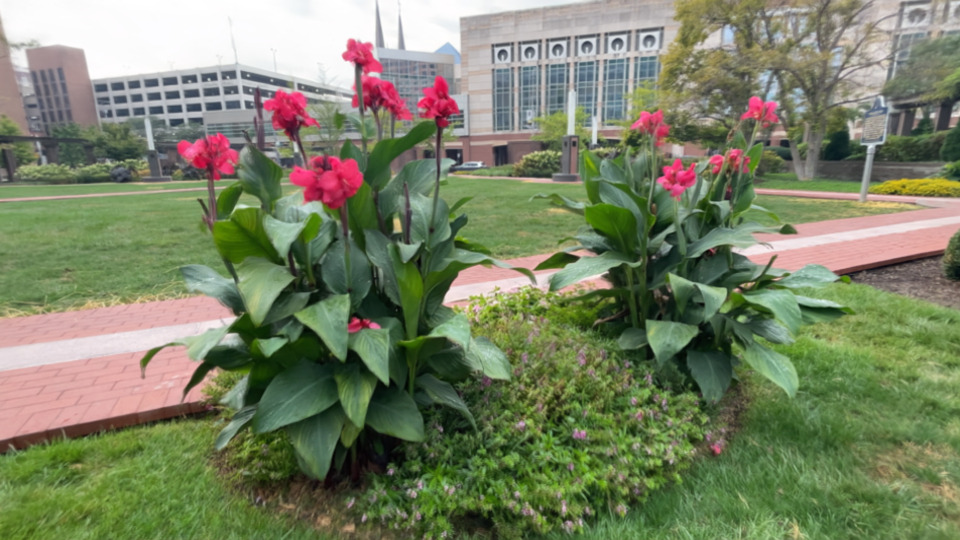}}} \\[1pt]
& \small GT & \small Ours Before & \small Ours After \\
\end{tabular}
\end{minipage}
\par\smallskip
\noindent\begin{minipage}{\linewidth}
\begin{tabular}{@{}c@{\hspace{2mm}}c@{\hspace{0.008\linewidth}}c@{\hspace{0.008\linewidth}}c@{}}
\makebox[4mm][c]{\raisebox{-0.5\height}{\rotatebox{90}{\small Before}}} & \raisebox{-0.5\height}{\includegraphics[width=\camimgwidth]{\detokenize{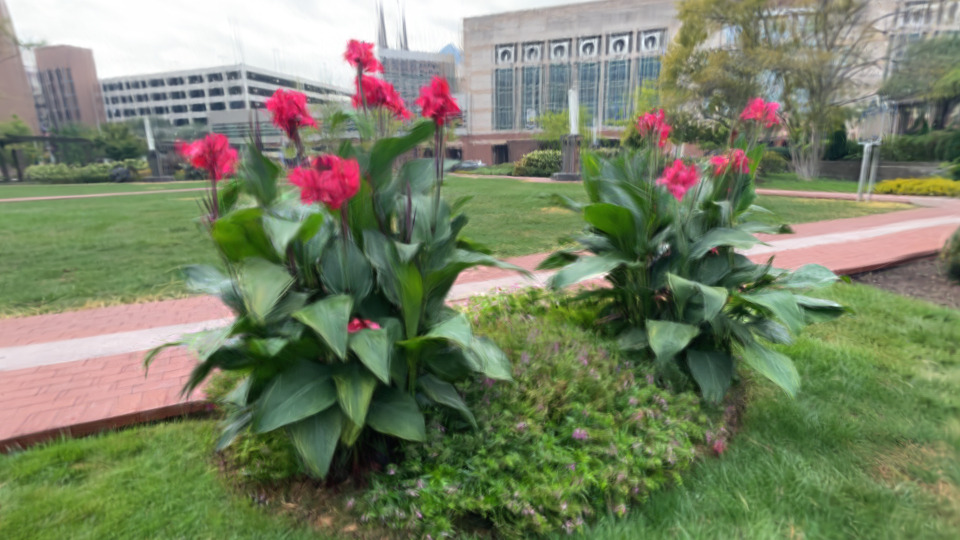}}} & \raisebox{-0.5\height}{\includegraphics[width=\camimgwidth]{\detokenize{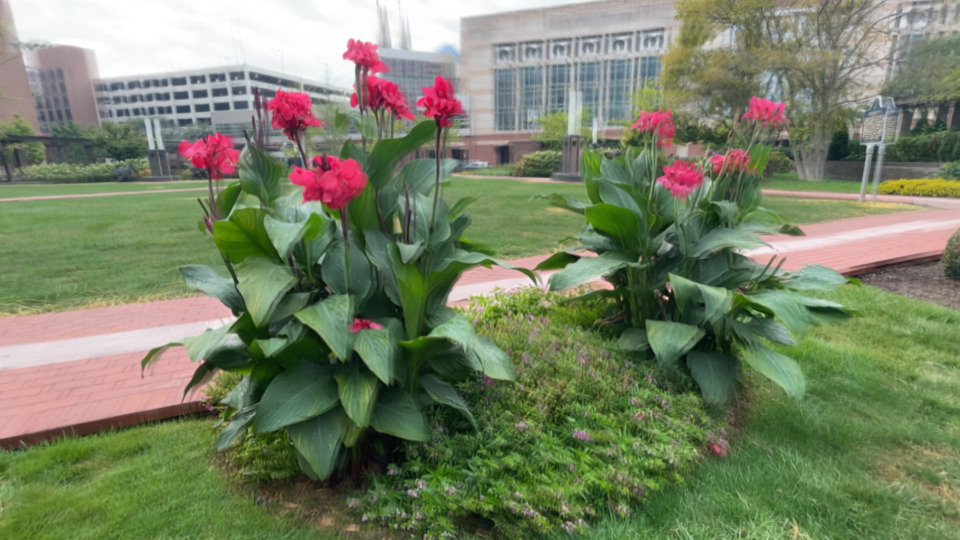}}} & \raisebox{-0.5\height}{\includegraphics[width=\camimgwidth]{\detokenize{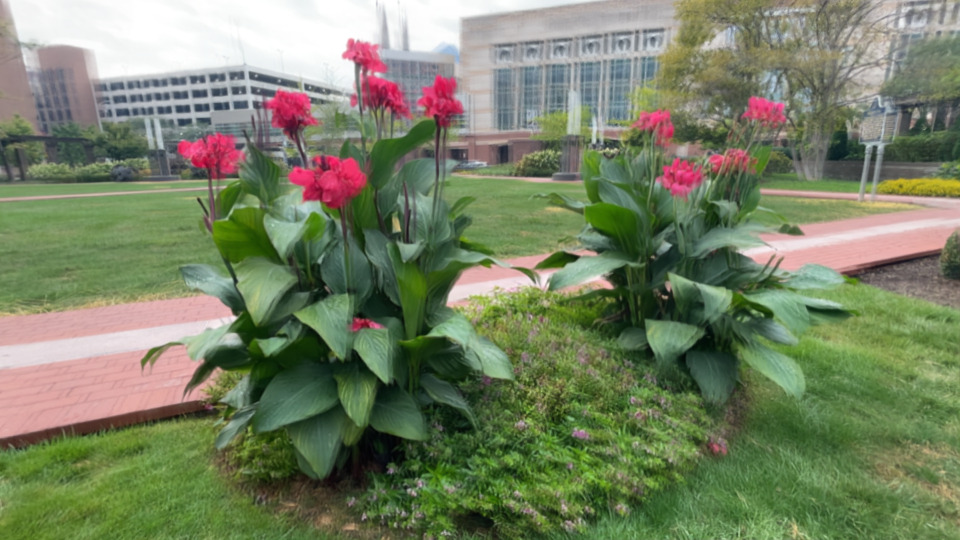}}} \\ \noalign{\vskip 2pt}
\makebox[4mm][c]{\raisebox{-0.5\height}{\rotatebox{90}{\small After}}} & \raisebox{-0.5\height}{\includegraphics[width=\camimgwidth]{\detokenize{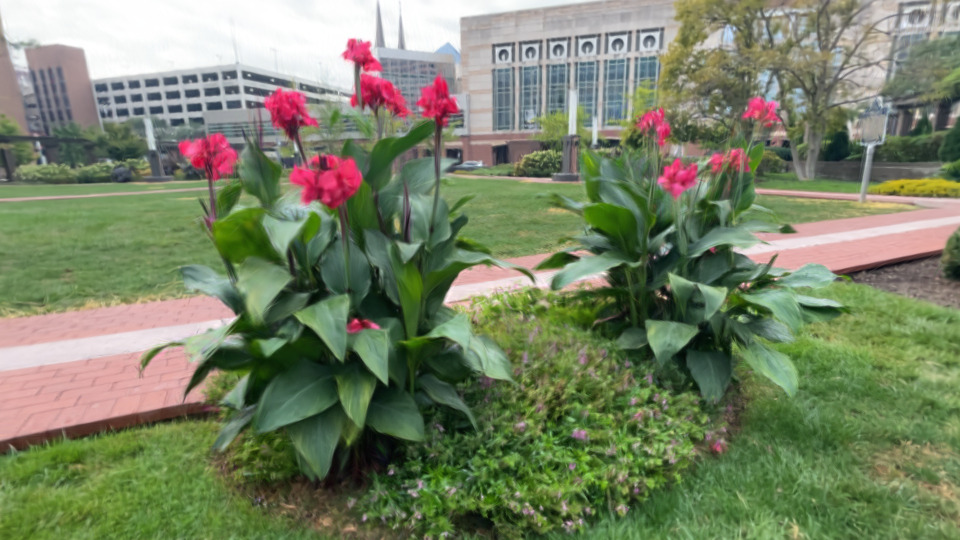}}} & \raisebox{-0.5\height}{\includegraphics[width=\camimgwidth]{\detokenize{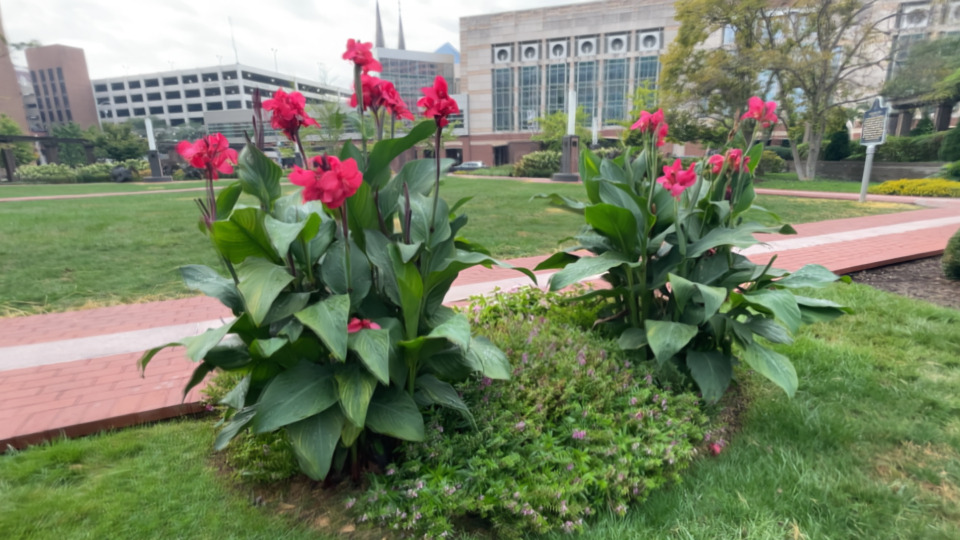}}} & \raisebox{-0.5\height}{\includegraphics[width=\camimgwidth]{\detokenize{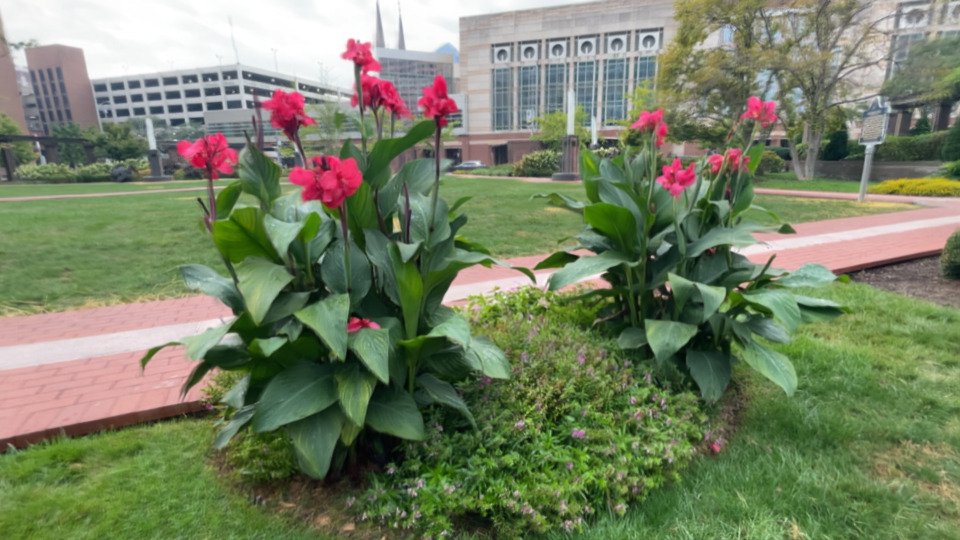}}} \\[1pt]
& \small ReSplat$_{\mathrm{re}}$ & \small AdaptSplat & \small MVP \\
\end{tabular}
\captionof{figure}{Camera refinement on three DL3DV scenes at
$960\!\times\!540$ with 16 input views. Before and After use initial cameras and cameras refined by our refiner
from each method's own rendering feedback, respectively. GT shows the target image.}
\label{fig:app_camera_transfer}
\end{minipage}\par
\endgroup

\end{minipage}
\par\medskip

\end{document}